\documentclass{article}
\usepackage[main,preprint]{public}
\usepackage{times}
\usepackage[T1]{fontenc}
\usepackage{amsmath,amssymb,amsthm}
\usepackage{graphicx,booktabs,array,multirow,xcolor}
\usepackage{longtable,xspace,placeins}
\usepackage{microtype}
\usepackage{algorithm,algorithmic}
\usepackage{caption}
\usepackage{xurl}
\usepackage[hidelinks]{hyperref}
\renewcommand{\topfraction}{0.96}

\makeatletter
\renewcommand*\l@section{\@dottedtocline{1}{0em}{1.5em}}
\makeatother
\newsavebox{\printtablebox}
\newcommand{\printtablefit}{%
  \ifdim\wd\printtablebox>\linewidth
  \resizebox{\linewidth}{!}{\usebox{\printtablebox}}%
  \else\usebox{\printtablebox}\fi}
\newcommand{\fixedwidthcolumn}{\newcolumntype{x}[1]{>{\centering\arraybackslash}p{##1pt}}}
\fixedwidthcolumn
\newlength\savewidth
\newcommand{\shline}{\noalign{\global\savewidth\arrayrulewidth
  \global\arrayrulewidth 1pt}\hline\noalign{\global\arrayrulewidth\savewidth}}
\providecommand{\tablesize}{\small}
\newcommand{\tablestyle}[2]{\setlength{\tabcolsep}{#1}%
  \renewcommand{\arraystretch}{#2}\centering\tablesize}

\newcommand{\ordinaryrows}{\tablestyle{4pt}{1.05}}
\newcommand{\fractionrows}{\tablestyle{4pt}{1.1}}
\newcommand{\figuredescription}[1]{\pdfliteral direct{/Figure << /Alt (#1) >> BDC}}
\newcommand{\finishdescription}{\pdfliteral direct{EMC}}

\newtheorem{theorem}{Theorem}[section]
\newtheorem{proposition}[theorem]{Proposition}
\newtheorem{lemma}[theorem]{Lemma}
\newtheorem{corollary}[theorem]{Corollary}
\theoremstyle{definition}
\newtheorem{assumption}{Assumption}

\DeclareMathOperator{\co}{conv}
\newcommand{\E}{\mathbb E}
\newcommand{\prob}{\mathbb P}
\newcommand{\ind}{\mathbf{{\nOne}}}
\newcommand{\post}{\ensuremath{^\dagger}}
\def\groupcount#1#2\endcount{#1,#2}

\newcommand{\nZero}{0}
\newcommand{\nOne}{1}
\newcommand{\nTwo}{2}
\newcommand{\nLicence}{4.0}

\newcommand{\nStationSeed}{20261213}
\newcommand{\nDays}{73}
\newcommand{\nMillimetre}{1}
\newcommand{\nSouth}{25}
\newcommand{\nNorth}{47}
\newcommand{\nWest}{100}
\newcommand{\nEast}{70}
\newcommand{\nGrid}{0.25}
\newcommand{\nHours}{24}

\newcommand{\nScale}{100}
\newcommand{\nMarketSeed}{20261210}
\newcommand{\nBettors}{10}
\newcommand{\nMinDays}{3}
\newcommand{\nPageSize}{1,000}
\newcommand{\nWeightGrid}{4096}
\newcommand{\nScaleGrid}{64}
\newcommand{\nLowerScale}{1/4}
\newcommand{\nFiveEighths}{5/8}
\newcommand{\nThreeQuarters}{3/4}
\newcommand{\nSevenEighths}{7/8}
\newcommand{\nTopLevel}{15/16}

\newcommand{\nHalf}{1/2}
\newcommand{\nPrecision}{12}

\newcommand{\nCases}{888}
\newcommand{\nEarlier}{288}
\newcommand{\nRandom}{600}
\newcommand{\nPass}{888}
\newcommand{\nNeed}{431}
\newcommand{\nSpare}{457}

\newcommand{\nFamily}{7}
\newcommand{\nHigh}{484}
\newcommand{\nPaired}{259}
\newcommand{\nThird}{441}

\newcommand{\nPaths}{256}

\newcommand{\nTopK}{8}
\newcommand{\nGroupAA}{0}

\newcommand{\nGroupAC}{119}
\newcommand{\nGroupAD}{0}

\newcommand{\nGroupBA}{1}

\newcommand{\nGroupBC}{159}
\newcommand{\nGroupBD}{0}

\newcommand{\nGroupCA}{2}

\newcommand{\nGroupCC}{126}
\newcommand{\nGroupCD}{0}

\newcommand{\nGroupDA}{3}

\newcommand{\nGroupDC}{23}
\newcommand{\nGroupDD}{134}

\newcommand{\nGroupEA}{4}

\newcommand{\nGroupEC}{3}
\newcommand{\nGroupED}{109}

\newcommand{\nGroupFA}{5}

\newcommand{\nGroupFC}{1}
\newcommand{\nGroupFD}{68}

\newcommand{\nGroupGA}{6}

\newcommand{\nGroupGC}{0}
\newcommand{\nGroupGD}{59}

\newcommand{\nGroupHA}{7}

\newcommand{\nGroupHC}{0}
\newcommand{\nGroupHD}{48}

\newcommand{\nGroupIA}{8}

\newcommand{\nGroupIC}{0}
\newcommand{\nGroupID}{39}

\newcommand{\nUnresolvedAA}{18}

\newcommand{\nUnresolvedAC}{3/4}

\newcommand{\nUnresolvedBA}{83}

\newcommand{\nUnresolvedBC}{1/2}

\newcommand{\nUnresolvedCA}{119}

\newcommand{\nUnresolvedCC}{1/2}

\newcommand{\nUnresolvedDA}{163}

\newcommand{\nUnresolvedDC}{1/2}

\newcommand{\nUnresolvedEA}{166}

\newcommand{\nUnresolvedEC}{5/8}

\newcommand{\nUnresolvedFA}{186}

\newcommand{\nUnresolvedFC}{5/8}

\newcommand{\nTiedAk}{2}
\newcommand{\nTiedAclasses}{3}
\newcommand{\nTiedAT}{1/10}
\newcommand{\nTiedAF}{1/10}
\newcommand{\nTiedBk}{3}
\newcommand{\nTiedBclasses}{4}
\newcommand{\nTiedBT}{3/34}
\newcommand{\nTiedBF}{9/85}
\newcommand{\nTiedCk}{4}
\newcommand{\nTiedCclasses}{5}
\newcommand{\nTiedCT}{3/37}
\newcommand{\nTiedCF}{31/296}
\newcommand{\nTiedDk}{5}
\newcommand{\nTiedDclasses}{6}
\newcommand{\nTiedDT}{15/197}
\newcommand{\nTiedDF}{665/6304}
\newcommand{\nTiedEk}{6}
\newcommand{\nTiedEclasses}{7}
\newcommand{\nTiedET}{5/69}
\newcommand{\nTiedEF}{613/5796}
\newcommand{\nTiedFk}{7}
\newcommand{\nTiedFclasses}{8}
\newcommand{\nTiedFT}{35/503}
\newcommand{\nTiedFF}{637/6036}
\newcommand{\nTiedGk}{8}
\newcommand{\nTiedGclasses}{9}
\newcommand{\nTiedGT}{70/1041}
\newcommand{\nTiedGF}{19861/187380}
\newcommand{\nPathAA}{1/3}

\newcommand{\nPathCB}{5/6}

\newcommand{\nMassB}{1/20}

\newcommand{\nCaseT}{1/10}
\newcommand{\nUpper}{1/4}
\newcommand{\nPrior}{1/2}

\newcommand{\nGridDen}{16}

\newcommand{\nSupportAUIndex}{20}

\newcommand{\nSupportAVIndex}{21}

\newcommand{\nSupportBAIndex}{26}

\newcommand{\nLevelGrid}{32}
\newcommand{\nStepAA}{5/8}
\newcommand{\nStepAB}{3/64}
\newcommand{\nStepAC}{1/3}
\newcommand{\nStepAD}{3/32}
\newcommand{\nStepAE}{1/64}
\newcommand{\nStepAF}{1/32}
\newcommand{\nStepBA}{3/4}
\newcommand{\nStepBB}{1/32}
\newcommand{\nStepBC}{1}
\newcommand{\nStepBD}{3/64}
\newcommand{\nStepBE}{1/32}
\newcommand{\nStepBF}{3/64}
\newcommand{\nStepCA}{7/8}
\newcommand{\nStepCB}{1/64}
\newcommand{\nStepCC}{3}
\newcommand{\nStepCD}{1/64}
\newcommand{\nStepCE}{3/64}
\newcommand{\nStepCF}{3/64}
\newcommand{\nStageOne}{3/32}
\newcommand{\nStageTwo}{7/128}
\newcommand{\nStageThree}{3/64}

\newcommand{\nRandomSeed}{20261212}
\newcommand{\nDraws}{200}
\newcommand{\nHard}{43}

\newcommand{\nCover}{96}
\newcommand{\nCert}{96}

\newcommand{\nExampleloss}{1/28}
\newcommand{\nExampleupper}{3/14}

\newcommand{\nDualA}{5/32}
\newcommand{\nDualB}{21/32}
\newcommand{\nDualC}{-3/32}
\newcommand{\nDualD}{0}

\newcommand{\nLadderBF}{3/20}

\newcommand{\nStrikeF}{13/16}

\newcommand{\nYear}{2025}
\newcommand{\nListed}{55,000}
\newcommand{\nEligible}{2,917}
\newcommand{\nPool}{257}
\newcommand{\nStations}{30}
\newcommand{\nDropped}{6}
\newcommand{\nMissing}{86}

\newcommand{\nBins}{10}
\newcommand{\nMCases}{1,500}

\newcommand{\nWCases}{1,666}

\newcommand{\nMADate}{1}
\newcommand{\nMAGap}{5.28}
\newcommand{\nMAError}{5.28}
\newcommand{\nMBDate}{2}
\newcommand{\nMBGap}{3.10}
\newcommand{\nMBError}{4.62}
\newcommand{\nWADate}{1}
\newcommand{\nWAGap}{7.66}
\newcommand{\nWAError}{8.04}
\newcommand{\nWBDate}{2}
\newcommand{\nWBGap}{8.27}
\newcommand{\nWBError}{9.11}
\newcommand{\nWCDate}{3}
\newcommand{\nWCGap}{7.68}
\newcommand{\nWCError}{9.06}
\newcommand{\nWDDate}{4}
\newcommand{\nWDGap}{7.79}
\newcommand{\nWDError}{9.87}
\newcommand{\nCostA}{0.5}
\newcommand{\nMAV}{0.0849}
\newcommand{\nMAT}{0.0679}
\newcommand{\nMAgap}{-0.0170}

\newcommand{\nMAcount}{3}

\newcommand{\nWAV}{0.1177}
\newcommand{\nWAT}{0.2353}
\newcommand{\nWAgap}{0.1176}
\newcommand{\nWAwitness}{0.99}
\newcommand{\nWAcount}{8}

\newcommand{\nCostB}{0.6}
\newcommand{\nMBV}{0.0556}
\newcommand{\nMBT}{0.0539}
\newcommand{\nMBgap}{-0.0017}

\newcommand{\nWBV}{0.0870}
\newcommand{\nWBT}{0.1873}
\newcommand{\nWBgap}{0.1003}

\newcommand{\nCostC}{0.7}
\newcommand{\nMCV}{0.0331}
\newcommand{\nMCT}{0.0399}
\newcommand{\nMCgap}{0.0069}

\newcommand{\nMCcount}{3}

\newcommand{\nWCV}{0.0590}
\newcommand{\nWCT}{0.1393}
\newcommand{\nWCgap}{0.0802}

\newcommand{\nCostD}{0.8}
\newcommand{\nMDV}{0.0155}
\newcommand{\nMDT}{0.0259}
\newcommand{\nMDgap}{0.0105}

\newcommand{\nWDV}{0.0344}
\newcommand{\nWDT}{0.0912}
\newcommand{\nWDgap}{0.0568}

\newcommand{\nCostE}{0.9}
\newcommand{\nMEV}{0.0040}
\newcommand{\nMET}{0.0120}
\newcommand{\nMEgap}{0.0080}

\newcommand{\nMEcount}{2}

\newcommand{\nWEV}{0.0140}
\newcommand{\nWET}{0.0432}
\newcommand{\nWEgap}{0.0292}

\newcommand{\nObserved}{0.118}
\newcommand{\nRequired}{0.235}

\newcommand{\nPairrisesA}{1/128}
\newcommand{\nPairrisesB}{1/256}
\newcommand{\nPairrisesC}{3/256}

\newcommand{\nReduction}{5/128}
\newcommand{\nVersionpython}{3.13.5}
\newcommand{\nVersionnumpy}{2.1.3}
\newcommand{\nVersionscipy}{1.18.0}
\newcommand{\nCodes}{2.47.1}

\newcommand{\nMarketevents}{514}

\newcommand{\nRainevents}{415}
\newcommand{\nRainunity}{26}

\newcommand{\nGridPathAA}{7/16}
\newcommand{\nGridPathAB}{3/8}
\newcommand{\nGridPathAC}{1/4}
\newcommand{\nGridPathAD}{13/72}
\newcommand{\nGridPathBA}{7/16}
\newcommand{\nGridPathBB}{3/8}
\newcommand{\nGridPathBC}{1/2}
\newcommand{\nGridPathBD}{13/72}
\newcommand{\nGridPathCA}{7/16}
\newcommand{\nGridPathCB}{1/2}
\newcommand{\nGridPathCC}{1/2}
\newcommand{\nGridPathCD}{13/36}
\newcommand{\nGridPathDA}{5/8}
\newcommand{\nGridPathDB}{3/8}
\newcommand{\nGridPathDC}{0}
\newcommand{\nGridPathDD}{1/504}
\newcommand{\nGridPathEA}{5/8}
\newcommand{\nGridPathEB}{3/8}
\newcommand{\nGridPathEC}{7/16}
\newcommand{\nGridPathED}{1/84}
\newcommand{\nGridPathFA}{5/8}
\newcommand{\nGridPathFB}{1/2}
\newcommand{\nGridPathFC}{1/2}
\newcommand{\nGridPathFD}{11/144}
\newcommand{\nGridPathGA}{5/8}
\newcommand{\nGridPathGB}{3/4}
\newcommand{\nGridPathGC}{1/2}
\newcommand{\nGridPathGD}{5/144}
\newcommand{\nGridPathHA}{5/8}
\newcommand{\nGridPathHB}{3/4}
\newcommand{\nGridPathHC}{7/8}
\newcommand{\nGridPathHD}{5/72}
\newcommand{\nGridPathIA}{3/4}
\newcommand{\nGridPathIB}{11/16}
\newcommand{\nGridPathIC}{1/2}
\newcommand{\nGridPathID}{1/36}
\newcommand{\nGridPathJA}{3/4}
\newcommand{\nGridPathJB}{11/16}
\newcommand{\nGridPathJC}{7/8}
\newcommand{\nGridPathJD}{1/36}
\newcommand{\nGridPathKA}{3/4}
\newcommand{\nGridPathKB}{7/8}
\newcommand{\nGridPathKC}{1/2}
\newcommand{\nGridPathKD}{1/144}
\newcommand{\nGridPathLA}{3/4}
\newcommand{\nGridPathLB}{7/8}
\newcommand{\nGridPathLC}{1}
\newcommand{\nGridPathLD}{1/48}

\newcommand{\nLongCA}{23/32}

\newcommand{\nRandomStartF}{80}

\newcommand{\nRawAchange}{2.41664}
\newcommand{\nMarketAactions}{499}
\newcommand{\nMarketAwins}{350}
\newcommand{\nMarketAtotal}{376.862277112538}

\newcommand{\nMarketAexcess}{0.084908185}
\newcommand{\nMarketAbound}{0.067865015}

\newcommand{\nRainAactions}{529}
\newcommand{\nRainAwins}{334}
\newcommand{\nRainAtotal}{460.65}

\newcommand{\nRainAexcess}{0.117737095}
\newcommand{\nRainAbound}{0.235294118}

\newcommand{\nMarketBactions}{388}
\newcommand{\nMarketBwins}{302}
\newcommand{\nMarketBtotal}{316.142416294106}

\newcommand{\nMarketBexcess}{0.055561611}
\newcommand{\nMarketBbound}{0.053892012}

\newcommand{\nRainBactions}{491}
\newcommand{\nRainBwins}{325}
\newcommand{\nRainBtotal}{439.52}

\newcommand{\nRainBexcess}{0.086986795}
\newcommand{\nRainBbound}{0.187274910}

\newcommand{\nMarketCactions}{299}
\newcommand{\nMarketCwins}{239}
\newcommand{\nMarketCtotal}{258.885023407977}

\newcommand{\nMarketCexcess}{0.033056682}
\newcommand{\nMarketCbound}{0.039919009}

\newcommand{\nRainCactions}{432}
\newcommand{\nRainCwins}{298}
\newcommand{\nRainCtotal}{400.77}

\newcommand{\nRainCexcess}{0.059045618}
\newcommand{\nRainCbound}{0.139255702}

\newcommand{\nMarketDactions}{226}
\newcommand{\nMarketDwins}{197}
\newcommand{\nMarketDtotal}{204.006916945140}

\newcommand{\nMarketDexcess}{0.015471278}
\newcommand{\nMarketDbound}{0.025946006}

\newcommand{\nRainDactions}{380}
\newcommand{\nRainDwins}{276}
\newcommand{\nRainDtotal}{361.33}

\newcommand{\nRainDexcess}{0.034411765}
\newcommand{\nRainDbound}{0.091236495}

\newcommand{\nMarketEactions}{122}
\newcommand{\nMarketEwins}{112}
\newcommand{\nMarketEtotal}{115.871045628086}

\newcommand{\nMarketEexcess}{0.004047364}
\newcommand{\nMarketEbound}{0.012000000}

\newcommand{\nRainEactions}{300}
\newcommand{\nRainEwins}{229}
\newcommand{\nRainEtotal}{293.30}

\newcommand{\nRainEexcess}{0.013985594}
\newcommand{\nRainEbound}{0.043217287}

\newcommand{\nMarketHistLOLevel}{0.797523262871}

\newcommand{\nMarketHistMDLevel}{0.846782580849}

\newcommand{\nMarketHistMSLevel}{0.914431461665}

\newcommand{\nMarketHistNCLevel}{0.972755633596}

\newcommand{\nRainHistAALevel}{0.25}
\newcommand{\nRainHistAACount}{3}
\newcommand{\nRainHistABLevel}{0.26}
\newcommand{\nRainHistABCount}{12}
\newcommand{\nRainHistACLevel}{0.27}
\newcommand{\nRainHistACCount}{11}
\newcommand{\nRainHistADLevel}{0.28}
\newcommand{\nRainHistADCount}{12}
\newcommand{\nRainHistAELevel}{0.29}
\newcommand{\nRainHistAECount}{7}
\newcommand{\nRainHistAFLevel}{0.30}
\newcommand{\nRainHistAFCount}{11}
\newcommand{\nRainHistAGLevel}{0.31}
\newcommand{\nRainHistAGCount}{4}
\newcommand{\nRainHistAHLevel}{0.32}
\newcommand{\nRainHistAHCount}{6}
\newcommand{\nRainHistAILevel}{0.33}
\newcommand{\nRainHistAICount}{8}
\newcommand{\nRainHistAJLevel}{0.34}
\newcommand{\nRainHistAJCount}{13}
\newcommand{\nRainHistAKLevel}{0.35}
\newcommand{\nRainHistAKCount}{6}
\newcommand{\nRainHistALLevel}{0.36}
\newcommand{\nRainHistALCount}{11}
\newcommand{\nRainHistAMLevel}{0.37}
\newcommand{\nRainHistAMCount}{3}
\newcommand{\nRainHistANLevel}{0.38}
\newcommand{\nRainHistANCount}{7}
\newcommand{\nRainHistAOLevel}{0.39}
\newcommand{\nRainHistAOCount}{5}
\newcommand{\nRainHistAPLevel}{0.40}
\newcommand{\nRainHistAPCount}{7}
\newcommand{\nRainHistAQLevel}{0.41}
\newcommand{\nRainHistAQCount}{11}
\newcommand{\nRainHistARLevel}{0.42}
\newcommand{\nRainHistARCount}{4}
\newcommand{\nRainHistASLevel}{0.43}
\newcommand{\nRainHistASCount}{5}
\newcommand{\nRainHistATLevel}{0.44}
\newcommand{\nRainHistATCount}{2}
\newcommand{\nRainHistAULevel}{0.45}
\newcommand{\nRainHistAUCount}{11}
\newcommand{\nRainHistAVLevel}{0.46}
\newcommand{\nRainHistAVCount}{5}
\newcommand{\nRainHistAWLevel}{0.47}
\newcommand{\nRainHistAWCount}{13}
\newcommand{\nRainHistAXLevel}{0.48}
\newcommand{\nRainHistAXCount}{6}
\newcommand{\nRainHistAYLevel}{0.49}
\newcommand{\nRainHistAYCount}{6}
\newcommand{\nRainHistAZLevel}{0.50}
\newcommand{\nRainHistAZCount}{4}
\newcommand{\nRainHistBALevel}{0.51}
\newcommand{\nRainHistBACount}{4}
\newcommand{\nRainHistBBLevel}{0.52}
\newcommand{\nRainHistBBCount}{11}
\newcommand{\nRainHistBCLevel}{0.53}
\newcommand{\nRainHistBCCount}{6}
\newcommand{\nRainHistBDLevel}{0.54}
\newcommand{\nRainHistBDCount}{4}
\newcommand{\nRainHistBELevel}{0.55}
\newcommand{\nRainHistBECount}{4}
\newcommand{\nRainHistBFLevel}{0.56}
\newcommand{\nRainHistBFCount}{7}
\newcommand{\nRainHistBGLevel}{0.57}
\newcommand{\nRainHistBGCount}{6}
\newcommand{\nRainHistBHLevel}{0.58}
\newcommand{\nRainHistBHCount}{3}
\newcommand{\nRainHistBILevel}{0.59}
\newcommand{\nRainHistBICount}{4}
\newcommand{\nRainHistBJLevel}{0.60}
\newcommand{\nRainHistBJCount}{6}
\newcommand{\nRainHistBKLevel}{0.61}
\newcommand{\nRainHistBKCount}{4}
\newcommand{\nRainHistBLLevel}{0.62}
\newcommand{\nRainHistBLCount}{4}
\newcommand{\nRainHistBMLevel}{0.63}
\newcommand{\nRainHistBMCount}{2}
\newcommand{\nRainHistBNLevel}{0.64}
\newcommand{\nRainHistBNCount}{7}
\newcommand{\nRainHistBOLevel}{0.65}
\newcommand{\nRainHistBOCount}{6}
\newcommand{\nRainHistBPLevel}{0.66}
\newcommand{\nRainHistBPCount}{5}
\newcommand{\nRainHistBQLevel}{0.67}
\newcommand{\nRainHistBQCount}{9}
\newcommand{\nRainHistBRLevel}{0.68}
\newcommand{\nRainHistBRCount}{5}
\newcommand{\nRainHistBSLevel}{0.69}
\newcommand{\nRainHistBSCount}{6}
\newcommand{\nRainHistBTLevel}{0.70}
\newcommand{\nRainHistBTCount}{5}
\newcommand{\nRainHistBULevel}{0.71}
\newcommand{\nRainHistBUCount}{8}
\newcommand{\nRainHistBVLevel}{0.72}
\newcommand{\nRainHistBVCount}{5}
\newcommand{\nRainHistBWLevel}{0.73}
\newcommand{\nRainHistBWCount}{3}
\newcommand{\nRainHistBXLevel}{0.74}
\newcommand{\nRainHistBXCount}{6}
\newcommand{\nRainHistBYLevel}{0.75}
\newcommand{\nRainHistBYCount}{4}
\newcommand{\nRainHistBZLevel}{0.76}
\newcommand{\nRainHistBZCount}{6}
\newcommand{\nRainHistCALevel}{0.77}
\newcommand{\nRainHistCACount}{9}
\newcommand{\nRainHistCBLevel}{0.78}
\newcommand{\nRainHistCBCount}{6}
\newcommand{\nRainHistCCLevel}{0.79}
\newcommand{\nRainHistCCCount}{7}
\newcommand{\nRainHistCDLevel}{0.80}
\newcommand{\nRainHistCDCount}{4}
\newcommand{\nRainHistCELevel}{0.81}
\newcommand{\nRainHistCECount}{8}
\newcommand{\nRainHistCFLevel}{0.82}
\newcommand{\nRainHistCFCount}{6}
\newcommand{\nRainHistCGLevel}{0.83}
\newcommand{\nRainHistCGCount}{4}
\newcommand{\nRainHistCHLevel}{0.84}
\newcommand{\nRainHistCHCount}{3}
\newcommand{\nRainHistCILevel}{0.85}
\newcommand{\nRainHistCICount}{4}
\newcommand{\nRainHistCJLevel}{0.86}
\newcommand{\nRainHistCJCount}{3}
\newcommand{\nRainHistCKLevel}{0.87}
\newcommand{\nRainHistCKCount}{4}
\newcommand{\nRainHistCLLevel}{0.88}
\newcommand{\nRainHistCLCount}{7}
\newcommand{\nRainHistCMLevel}{0.89}
\newcommand{\nRainHistCMCount}{6}
\newcommand{\nRainHistCNLevel}{0.90}
\newcommand{\nRainHistCNCount}{4}
\newcommand{\nRainHistCOLevel}{0.91}
\newcommand{\nRainHistCOCount}{6}
\newcommand{\nRainHistCPLevel}{0.92}
\newcommand{\nRainHistCPCount}{6}
\newcommand{\nRainHistCQLevel}{0.93}
\newcommand{\nRainHistCQCount}{7}
\newcommand{\nRainHistCRLevel}{0.94}
\newcommand{\nRainHistCRCount}{15}
\newcommand{\nRainHistCSLevel}{0.95}
\newcommand{\nRainHistCSCount}{7}
\newcommand{\nRainHistCTLevel}{0.96}
\newcommand{\nRainHistCTCount}{13}
\newcommand{\nRainHistCULevel}{0.97}
\newcommand{\nRainHistCUCount}{2}
\newcommand{\nRainHistCVLevel}{0.98}
\newcommand{\nRainHistCVCount}{7}
\newcommand{\nRainHistCWLevel}{0.99}
\newcommand{\nRainHistCWCount}{8}
\newcommand{\nCounterS}{-16/63}
\newcommand{\nCounterF}{1/6}
\newcommand{\nCounterprice}{4/21}

\newcommand{\nCountermassesA}{1/15}
\newcommand{\nCountermassesB}{11/84}
\newcommand{\nCountermassesC}{1/28}
\newcommand{\nCounterpathsA}{4/15}

\newcommand{\nFixedattained}{276}
\newcommand{\nFixedslack}{12}
\newcommand{\nRandomslack}{445}
\newcommand{\nRandomattained}{155}

\newcommand{\nCounterlow}{1/8}

\newcommand{\nLostA}{22,361}
\newcommand{\nLostB}{0}
\newcommand{\nLostC}{44}
\newcommand{\nLostD}{14,454}
\newcommand{\nLostE}{8,223}
\newcommand{\nLostF}{0}
\newcommand{\nLostG}{6,663}
\newcommand{\nLostH}{338}
\newcommand{\nUnmarked}{1,022}
\newcommand{\nNoTokenA}{1}
\newcommand{\nNoTokenE}{0}
\newcommand{\nObsflag}{0}
\newcommand{\nObsmissing}{86}

\newcommand{\nCaprainA}{0.1245}

\newcommand{\nActualmarketA}{0.0670}
\newcommand{\nActualrainA}{0.0417}
\newcommand{\nActualmarketB}{0.0461}
\newcommand{\nActualrainB}{0.0182}
\newcommand{\nActualmarketC}{0.0198}
\newcommand{\nActualrainC}{-0.0026}
\newcommand{\nActualmarketD}{0.0108}
\newcommand{\nActualrainD}{-0.0168}
\newcommand{\nActualmarketE}{0.0015}
\newcommand{\nActualrainE}{-0.0246}
\newcommand{\nWA}{0}
\newcommand{\nWAKAAEA}{0.0040}
\newcommand{\nWAKABCA}{0.0120}
\newcommand{\nWAKABEA}{0.0140}
\newcommand{\nWAKABFF}{0.0155}
\newcommand{\nWAKACFJ}{0.0259}
\newcommand{\nWAKADDB}{0.0331}
\newcommand{\nWAKADEE}{0.0344}
\newcommand{\nWAKADJJ}{0.0399}
\newcommand{\nWAKAFDJ}{0.0539}
\newcommand{\nWAKAFFG}{0.0556}
\newcommand{\nWAKAFJA}{0.0590}
\newcommand{\nWAKAGHJ}{0.0679}
\newcommand{\nWAKAIEJ}{0.0849}
\newcommand{\nWAKAIHA}{0.0870}
\newcommand{\nWAKBBHH}{0.1177}

\newcommand{\nWAKGIFDDD}{0.685333}

\newcommand{\nWAKHADEJF}{0.703495}

\newcommand{\nWAKJJ}{0.99}
\newcommand{\nWAKJJGDJJ}{0.996399}
\newcommand{\nWB}{1}
\newcommand{\nWBA}{10}

\newcommand{\nWBB}{11}
\newcommand{\nWBBC}{112}
\newcommand{\nWBBJ}{119}
\newcommand{\nWBC}{12}
\newcommand{\nWBCG}{126}
\newcommand{\nWBCI}{128}
\newcommand{\nWBD}{13}

\newcommand{\nWBDJ}{139}
\newcommand{\nWBE}{14}
\newcommand{\nWBEI}{148}
\newcommand{\nWBF}{15}
\newcommand{\nWBFAA}{1500}
\newcommand{\nWBFC}{152}
\newcommand{\nWBFH}{157}
\newcommand{\nWBFJ}{159}
\newcommand{\nWBG}{16}
\newcommand{\nWBGGG}{1666}
\newcommand{\nWBH}{17}
\newcommand{\nWBI}{18}
\newcommand{\nWBKHCEDJI}{1.724398}
\newcommand{\nWBNBA}{1/10}
\newcommand{\nWBNBC}{1/12}
\newcommand{\nWBNBCI}{1/128}
\newcommand{\nWBNBF}{1/15}
\newcommand{\nWBNBG}{1/16}
\newcommand{\nWBNBJC}{1/192}
\newcommand{\nWBNC}{1/2}
\newcommand{\nWBNCA}{1/20}
\newcommand{\nWBNCB}{1/21}
\newcommand{\nWBNCFG}{1/256}
\newcommand{\nWBNCI}{1/28}
\newcommand{\nWBND}{1/3}
\newcommand{\nWBNDC}{1/32}
\newcommand{\nWBNE}{1/4}
\newcommand{\nWBNF}{1/5}
\newcommand{\nWBNGE}{1/64}
\newcommand{\nWBNI}{1/8}
\newcommand{\nWBNJG}{1/96}
\newcommand{\nWC}{2}
\newcommand{\nWCA}{20}

\newcommand{\nWCB}{21}
\newcommand{\nWCCI}{228}
\newcommand{\nWCD}{23}
\newcommand{\nWCDC}{232}

\newcommand{\nWCFG}{256}

\newcommand{\nWCG}{26}
\newcommand{\nWCI}{28}
\newcommand{\nWCNF}{2/5}
\newcommand{\nWCNH}{2/7}
\newcommand{\nWD}{3}
\newcommand{\nWDA}{30}
\newcommand{\nWDB}{31}
\newcommand{\nWDBC}{312}
\newcommand{\nWDC}{32}
\newcommand{\nWDDDC}{3332}
\newcommand{\nWDDDCA}{33320}
\newcommand{\nWDDE}{334}
\newcommand{\nWDF}{35}

\newcommand{\nWDJ}{39}
\newcommand{\nWDJBH}{3917}
\newcommand{\nWDJC}{392}
\newcommand{\nWDJCD}{3923}
\newcommand{\nWDNBA}{3/10}
\newcommand{\nWDNBCI}{3/128}
\newcommand{\nWDNCFG}{3/256}
\newcommand{\nWDNCI}{3/28}
\newcommand{\nWDNDC}{3/32}
\newcommand{\nWDNE}{3/4}
\newcommand{\nWDNF}{3/5}
\newcommand{\nWDNGE}{3/64}
\newcommand{\nWDNI}{3/8}
\newcommand{\nWE}{4}
\newcommand{\nWEA}{40}
\newcommand{\nWEBF}{415}

\newcommand{\nWEI}{48}

\newcommand{\nWEJ}{49}
\newcommand{\nWENBF}{4/15}
\newcommand{\nWENF}{4/5}
\newcommand{\nWF}{5}
\newcommand{\nWFBE}{514}
\newcommand{\nWFCJ}{529}

\newcommand{\nWFJ}{59}
\newcommand{\nWFKCI}{5.28}
\newcommand{\nWFNBBC}{5/112}
\newcommand{\nWFNFG}{5/56}
\newcommand{\nWFNG}{5/6}
\newcommand{\nWFNI}{5/8}
\newcommand{\nWG}{6}
\newcommand{\nWGD}{63}
\newcommand{\nWGE}{64}

\newcommand{\nWGJ}{69}
\newcommand{\nWH}{7}
\newcommand{\nWHC}{72}
\newcommand{\nWHFD}{753}
\newcommand{\nWHKGG}{7.66}
\newcommand{\nWHNI}{7/8}
\newcommand{\nWI}{8}
\newcommand{\nWIE}{84}

\newcommand{\nWJCBD}{9213}

\newcommand{\nProofFirst}{10/23}

\newcommand{\nGridProofAN}{3}
\newcommand{\nGridProofAFirst}{4}
\newcommand{\nGridProofALower}{303525/24117248}
\newcommand{\nGridProofATarget}{1645/131072}
\newcommand{\nGridProofAGap}{845/24117248}
\newcommand{\nGridProofALevels}{21,23,24,25,26,28,29}
\newcommand{\nGridProofAMass}{95040,258840,76800,555800,36720,46240,59040}
\newcommand{\nGridProofAPrices}{0,0,0,1/23,3/23,13/23,59/69}
\newcommand{\nGridProofBN}{3}
\newcommand{\nGridProofBFirst}{4}
\newcommand{\nGridProofBLower}{2144397/58720256}
\newcommand{\nGridProofBTarget}{306153/8388608}
\newcommand{\nGridProofBGap}{663/29360128}
\newcommand{\nGridProofBLevels}{22,24,28,31}
\newcommand{\nGridProofBMass}{115600,210120,85612,10421}
\newcommand{\nGridProofBPrices}{2/7,4/7,9/7,29/7}
\newcommand{\nGridProofCN}{4}
\newcommand{\nGridProofCFirst}{5}
\newcommand{\nGridProofCLower}{102918767/2273312768}
\newcommand{\nGridProofCTarget}{187953/4194304}
\newcommand{\nGridProofCGap}{1048241/2273312768}
\newcommand{\nGridProofCLevels}{18,19,20,21,22,25,26,31}
\newcommand{\nGridProofCMass}{776440,144196,491244,1034,412190,92120,109980,12220}
\newcommand{\nGridProofCPrices}{8/271,24/271,48/271,123/542,84/271,129/271,427/813,609/271}
\newcommand{\nGridProofCMoment}{375906}
\newcommand{\nGridProofCRest}{2154880}
\newcommand{\nGridProofCMoveA}{(18,1358770)\quad (19,879229/2)\quad (20,482079/2)}
\newcommand{\nGridProofCMoveB}{(18,20,582330)\quad (19,20,563859/2)\quad (19,21,17061/4)\quad (19,22,36895/4)\quad (20,22,803465/6)}
\newcommand{\nGridProofCMoveC}{(20,22,2880865/6)\quad (21,22,12925/4)\quad (22,26,1030569/20)}
\newcommand{\nGridProofCMoveD}{(22,25,1601243/16)\quad (22,26,1169031/20)\quad (22,31,68197/16)}
\newcommand{\nGridProofCMoveE}{(25,31,127323/16)}
\newcommand{\nGridProofDN}{4}
\newcommand{\nGridProofDFirst}{5}
\newcommand{\nGridProofDLower}{237717/8388608}
\newcommand{\nGridProofDTarget}{1761/65536}
\newcommand{\nGridProofDGap}{12309/8388608}
\newcommand{\nGridProofDLevels}{17,22,24,26,27,28,29,30}
\newcommand{\nGridProofDMass}{107520,146560,114816,13440,21360,47808,16608,10720}
\newcommand{\nGridProofDPrices}{1/168,1/8,1/3,31/48,49/48,11/6,79/36,29/12}
\newcommand{\nGridProofDMoment}{225408}
\newcommand{\nGridProofDRest}{3715472}
\newcommand{\nGridProofDMoveA}{(17,116046)\quad (22,362786)}
\newcommand{\nGridProofDMoveB}{(17,22,1974)\quad (17,24,6552)\quad (22,24,1080158/5)\quad (22,26,984)}
\newcommand{\nGridProofDMoveC}{(22,24,5922/5)\quad (24,26,728784/25)\quad (24,27,79090)\quad (26,28,1640/3)}
\newcommand{\nGridProofDMoveD}{(24,26,17766/25)\quad (26,27,1010)\quad (26,28,231818/15)\quad (27,28,173998/3)\quad (28,30,1640/7)}
\newcommand{\nGridProofDMoveE}{(26,28,1974/5)\quad (27,28,2222/3)\quad (28,29,16608)\quad (28,30,73400/7)}
\newcommand{\nGridProofEN}{3}
\newcommand{\nGridProofEFirst}{4}
\newcommand{\nGridProofELower}{6600197/282591232}
\newcommand{\nGridProofETarget}{924491/41943040}
\newcommand{\nGridProofEGap}{29715111/22607298560}
\newcommand{\nGridProofELevels}{22,25,26,31}
\newcommand{\nGridProofEMass}{691360,83433,134328,15370}
\newcommand{\nGridProofEPrices}{25/539,250/539,349/539,1339/539}
\newcommand{\nGridProofFN}{4}
\newcommand{\nGridProofFFirst}{5}
\newcommand{\nGridProofFLower}{2547425/88080384}
\newcommand{\nGridProofFTarget}{7575/262144}
\newcommand{\nGridProofFGap}{2225/88080384}
\newcommand{\nGridProofFLevels}{17,24,25,26,28,30}
\newcommand{\nGridProofFMass}{240000,141800,71050,147750,53700,40950}
\newcommand{\nGridProofFPrices}{0,10/63,25/63,37/63,19/21,29/21}
\newcommand{\nGridUnit}{8388608}
\newcommand{\nGridScale}{32}
\newcommand{\nGridShift}{16}

\newcommand{\nGridFull}{4}
\newcommand{\nGridEarly}{2}

\newcommand{\nReviewSets}{103}
\newcommand{\nReviewDistinct}{30}
\newcommand{\nReviewAdded}{6}

\newcommand{\nReviewDateAA}{119}
\newcommand{\nReviewDateAB}{0}
\newcommand{\nReviewDateAC}{0}
\newcommand{\nReviewDateAD}{0}
\newcommand{\nReviewDateAE}{0}
\newcommand{\nReviewDateBA}{159}
\newcommand{\nReviewDateBB}{0}
\newcommand{\nReviewDateBC}{0}
\newcommand{\nReviewDateBD}{0}
\newcommand{\nReviewDateBE}{0}
\newcommand{\nReviewDateCA}{0}
\newcommand{\nReviewDateCB}{126}
\newcommand{\nReviewDateCC}{0}
\newcommand{\nReviewDateCD}{0}
\newcommand{\nReviewDateCE}{0}
\newcommand{\nReviewDateDA}{0}
\newcommand{\nReviewDateDB}{134}
\newcommand{\nReviewDateDC}{23}
\newcommand{\nReviewDateDD}{0}
\newcommand{\nReviewDateDE}{0}
\newcommand{\nReviewDateEA}{0}
\newcommand{\nReviewDateEB}{67}
\newcommand{\nReviewDateEC}{42}
\newcommand{\nReviewDateED}{3}
\newcommand{\nReviewDateEE}{0}
\newcommand{\nReviewDateFA}{0}
\newcommand{\nReviewDateFB}{30}
\newcommand{\nReviewDateFC}{31}
\newcommand{\nReviewDateFD}{7}
\newcommand{\nReviewDateFE}{1}
\newcommand{\nReviewDateGA}{0}
\newcommand{\nReviewDateGB}{14}
\newcommand{\nReviewDateGC}{39}
\newcommand{\nReviewDateGD}{6}
\newcommand{\nReviewDateGE}{0}
\newcommand{\nReviewDateHA}{0}
\newcommand{\nReviewDateHB}{7}
\newcommand{\nReviewDateHC}{27}
\newcommand{\nReviewDateHD}{14}
\newcommand{\nReviewDateHE}{0}
\newcommand{\nReviewDateIA}{0}
\newcommand{\nReviewDateIB}{7}
\newcommand{\nReviewDateIC}{20}
\newcommand{\nReviewDateID}{10}
\newcommand{\nReviewDateIE}{2}
\newcommand{\nReviewDateJA}{278}
\newcommand{\nReviewDateJB}{385}
\newcommand{\nReviewDateJC}{182}
\newcommand{\nReviewDateJD}{40}
\newcommand{\nReviewDateJE}{3}
\newcommand{\nReviewVectorAAA}{5}
\newcommand{\nReviewVectorAAB}{1/2}
\newcommand{\nReviewVectorAAC}{64680}
\newcommand{\nReviewVectorAAD}{715,1560,13728,28600,148720,287320,445720}
\newcommand{\nReviewVectorABA}{5}
\newcommand{\nReviewVectorABB}{5/8}
\newcommand{\nReviewVectorABC}{175}
\newcommand{\nReviewVectorABD}{0,0,18,45,270,545,875}
\newcommand{\nReviewVectorACA}{15}
\newcommand{\nReviewVectorACB}{1/2}
\newcommand{\nReviewVectorACC}{7485}
\newcommand{\nReviewVectorACD}{72,360,600,1500,4920,6675,10835}
\newcommand{\nReviewVectorAEA}{21}
\newcommand{\nReviewVectorAEB}{1/2}
\newcommand{\nReviewVectorAEC}{6270}
\newcommand{\nReviewVectorAED}{72,720,1125,1800,4770,6882,8930}
\newcommand{\nReviewVectorAFA}{24}
\newcommand{\nReviewVectorAFB}{1/2}
\newcommand{\nReviewVectorAFC}{34}
\newcommand{\nReviewVectorAFD}{3,6,12,18,30}
\newcommand{\nReviewVectorAGA}{30}
\newcommand{\nReviewVectorAGB}{1/2}
\newcommand{\nReviewVectorAGC}{29055}
\newcommand{\nReviewVectorAGD}{360,2880,5400,7776,11175,32625,53425,66225}
\newcommand{\nReviewVectorAHA}{38}
\newcommand{\nReviewVectorAHB}{1/2}
\newcommand{\nReviewVectorAHC}{1595}
\newcommand{\nReviewVectorAHD}{75,150,675,885,1125,1269,1485}
\newcommand{\nReviewVectorAIA}{39}
\newcommand{\nReviewVectorAIB}{1/2}
\newcommand{\nReviewVectorAIC}{2940}
\newcommand{\nReviewVectorAID}{24,56,1176,2016,2310,2751,3780,6132}
\newcommand{\nReviewVectorAJA}{44}
\newcommand{\nReviewVectorAJB}{1/2}
\newcommand{\nReviewVectorAJC}{339}
\newcommand{\nReviewVectorAJD}{4,36,72,117,147,197}
\newcommand{\nReviewVectorAKA}{57}
\newcommand{\nReviewVectorAKB}{1/2}
\newcommand{\nReviewVectorAKC}{4623}
\newcommand{\nReviewVectorAKD}{105,189,1029,1425,3279,9129,11729}
\newcommand{\nReviewVectorALA}{72}
\newcommand{\nReviewVectorALB}{1/2}
\newcommand{\nReviewVectorALC}{621}
\newcommand{\nReviewVectorALD}{45,120,175,483,1155}
\newcommand{\nReviewVectorAMA}{80}
\newcommand{\nReviewVectorAMB}{1/2}
\newcommand{\nReviewVectorAMC}{10835}
\newcommand{\nReviewVectorAMD}{120,264,1848,2640,19800,30525,56925}
\newcommand{\nReviewVectorAOA}{85}
\newcommand{\nReviewVectorAOB}{1/2}
\newcommand{\nReviewVectorAOC}{349}
\newcommand{\nReviewVectorAOD}{30,135,177,387,667}
\newcommand{\nReviewVectorAPA}{88}
\newcommand{\nReviewVectorAPB}{1/2}
\newcommand{\nReviewVectorAPC}{2735}
\newcommand{\nReviewVectorAPD}{144,400,576,840,1280,3425,5505,6785}
\newcommand{\nReviewVectorAQA}{91}
\newcommand{\nReviewVectorAQB}{1/2}
\newcommand{\nReviewVectorAQC}{585}
\newcommand{\nReviewVectorAQD}{18,90,120,160,720,2295,4095}
\newcommand{\nReviewVectorARA}{100}
\newcommand{\nReviewVectorARB}{1/2}
\newcommand{\nReviewVectorARC}{2440}
\newcommand{\nReviewVectorARD}{90,180,360,525,756,2296,5656}
\newcommand{\nReviewVectorASA}{101}
\newcommand{\nReviewVectorASB}{1/2}
\newcommand{\nReviewVectorASC}{1404}
\newcommand{\nReviewVectorASD}{20,45,180,1260,2340,6660}
\newcommand{\nReviewVectorAUA}{119}
\newcommand{\nReviewVectorAUB}{5/8}
\newcommand{\nReviewVectorAUC}{4312}
\newcommand{\nReviewVectorAUD}{0,0,0,75,200,2000,2792,10712}
\newcommand{\nReviewVectorAVA}{125}
\newcommand{\nReviewVectorAVB}{1/2}
\newcommand{\nReviewVectorAVC}{3816}
\newcommand{\nReviewVectorAVD}{40,90,240,504,4200,5685,6360,15000}
\newcommand{\nReviewVectorAWA}{140}
\newcommand{\nReviewVectorAWB}{1/2}
\newcommand{\nReviewVectorAWC}{20076}
\newcommand{\nReviewVectorAWD}{315,540,11340,25200,31668,37940,45780}
\newcommand{\nReviewVectorAXA}{140}
\newcommand{\nReviewVectorAXB}{5/8}
\newcommand{\nReviewVectorAXC}{71}
\newcommand{\nReviewVectorAXD}{0,0,20,48,69,93,109}
\newcommand{\nReviewVectorAYA}{141}
\newcommand{\nReviewVectorAYB}{1/2}
\newcommand{\nReviewVectorAYC}{5565}
\newcommand{\nReviewVectorAYD}{360,720,1160,1512,3987,18387}
\newcommand{\nReviewVectorAZA}{148}
\newcommand{\nReviewVectorAZB}{1/2}
\newcommand{\nReviewVectorAZC}{5560}
\newcommand{\nReviewVectorAZD}{45,288,450,1260,3240,8520,10440,18120}
\newcommand{\nReviewVectorBAA}{148}
\newcommand{\nReviewVectorBAB}{5/8}
\newcommand{\nReviewVectorBAC}{348}
\newcommand{\nReviewVectorBAD}{0,0,5,30,100,324,420,852}
\newcommand{\nReviewVectorBBA}{149}
\newcommand{\nReviewVectorBBB}{5/8}
\newcommand{\nReviewVectorBBC}{891}
\newcommand{\nReviewVectorBBD}{0,0,144,256,354,585,2169}
\newcommand{\nReviewVectorBCA}{150}
\newcommand{\nReviewVectorBCB}{1/2}
\newcommand{\nReviewVectorBCC}{6160}
\newcommand{\nReviewVectorBCD}{105,280,480,1120,4060,8176,17584}
\newcommand{\nReviewVectorBDA}{161}
\newcommand{\nReviewVectorBDB}{1/2}
\newcommand{\nReviewVectorBDC}{339}
\newcommand{\nReviewVectorBDD}{15,40,60,159,285,357,789,1365}
\newcommand{\nReviewVectorBEA}{162}
\newcommand{\nReviewVectorBEB}{5/8}
\newcommand{\nReviewVectorBEC}{15}
\newcommand{\nReviewVectorBED}{0,0,1,3,5,7,11,15}
\newcommand{\nReviewVectorBGA}{163}
\newcommand{\nReviewVectorBGB}{5/8}
\newcommand{\nReviewVectorBGC}{710}
\newcommand{\nReviewVectorBGD}{0,21,70,210,490,1030,1300,1480}
\newcommand{\nReviewVectorBHA}{164}
\newcommand{\nReviewVectorBHB}{1/2}
\newcommand{\nReviewVectorBHC}{18270}
\newcommand{\nReviewVectorBHD}{240,560,945,3024,6720,21735,42210,92610}
\newcommand{\nReviewVectorBJA}{172}
\newcommand{\nReviewVectorBJB}{1/2}
\newcommand{\nReviewVectorBJC}{588}
\newcommand{\nReviewVectorBJD}{144,192,256,648,963,1908,3348}
\newcommand{\nReviewVectorBKA}{172}
\newcommand{\nReviewVectorBKB}{5/8}
\newcommand{\nReviewVectorBKC}{1506}
\newcommand{\nReviewVectorBKD}{72,126,196,1176,1935,4146,7710}
\newcommand{\nReviewVectorBLA}{173}
\newcommand{\nReviewVectorBLB}{1/2}
\newcommand{\nReviewVectorBLC}{1365}
\newcommand{\nReviewVectorBLD}{36,60,180,315,720,1395,1595,2235}
\newcommand{\nReviewVectorBMA}{186}
\newcommand{\nReviewVectorBMB}{1/2}
\newcommand{\nReviewVectorBMC}{1424}
\newcommand{\nReviewVectorBMD}{9,576,1296,1776,2160,2672}
\newcommand{\nReviewVectorBOA}{188}
\newcommand{\nReviewVectorBOB}{1/2}
\newcommand{\nReviewVectorBOC}{3771}
\newcommand{\nReviewVectorBOD}{40,90,240,350,4200,5685,6225,14325}
\newcommand{\nReviewVectorBPA}{189}
\newcommand{\nReviewVectorBPB}{1/2}
\newcommand{\nReviewVectorBPC}{3528}
\newcommand{\nReviewVectorBPD}{135,735,1008,2100,2737,7833,14448,22008}
\newcommand{\nReviewVectorBQA}{189}
\newcommand{\nReviewVectorBQB}{5/8}
\newcommand{\nReviewVectorBQC}{700}
\newcommand{\nReviewVectorBQD}{0,45,72,180,280,1080,2180,3500}

\newcommand{\nReviewMass}{124/105}
\newcommand{\nReviewResidual}{-8/21}

\newcommand{\nReviewStationStations}{24}

\newcommand{\nReviewStationAnnual}{8321}

\newcommand{\nReviewStationFields}{292}

\newcommand{\nReviewMarketEligibleabsent}{2006}

\newcommand{\nReviewDropRainATotal}{322.6667}
\newcommand{\nReviewDropRainABefore}{196.1500}

\newcommand{\nReviewDropRainAAfter}{192.7600}
\newcommand{\nReviewDropRainAGap}{0.078351}
\newcommand{\nReviewDropRainAThreshold}{0.940000}
\newcommand{\nReviewDropRainATail}{44}
\newcommand{\nReviewDropRainBTotal}{249.3333}
\newcommand{\nReviewDropRainBBefore}{144.9200}

\newcommand{\nReviewDropRainBAfter}{142.2300}
\newcommand{\nReviewDropRainBGap}{0.064598}
\newcommand{\nReviewDropRainBThreshold}{0.940000}
\newcommand{\nReviewDropRainBTail}{44}
\newcommand{\nReviewDropRainCTotal}{176.0000}
\newcommand{\nReviewDropRainCBefore}{98.3700}

\newcommand{\nReviewDropRainCAfter}{96.3800}
\newcommand{\nReviewDropRainCGap}{0.048022}
\newcommand{\nReviewDropRainCThreshold}{0.940000}
\newcommand{\nReviewDropRainCTail}{44}
\newcommand{\nReviewDropRainDTotal}{102.6667}
\newcommand{\nReviewDropRainDBefore}{57.3300}

\newcommand{\nReviewDropRainDAfter}{56.0400}
\newcommand{\nReviewDropRainDGap}{0.028122}
\newcommand{\nReviewDropRainDThreshold}{0.940000}
\newcommand{\nReviewDropRainDTail}{44}
\newcommand{\nReviewDropRainETotal}{33.0000}
\newcommand{\nReviewDropRainEBefore}{23.3000}

\newcommand{\nReviewDropRainEAfter}{22.7100}
\newcommand{\nReviewDropRainEGap}{0.006206}
\newcommand{\nReviewDropRainEThreshold}{0.960000}
\newcommand{\nReviewDropRainETail}{22}
\newcommand{\nReviewDropMarketATotal}{64.6545}
\newcommand{\nReviewDropMarketABefore}{127.3623}

\newcommand{\nReviewDropMarketAAfter}{126.8766}
\newcommand{\nReviewDropMarketAGap}{-0.041565}

\newcommand{\nReviewDropMarketATail}{44}
\newcommand{\nReviewDropMarketBTotal}{45.0987}
\newcommand{\nReviewDropMarketBBefore}{83.3424}

\newcommand{\nReviewDropMarketBAfter}{82.9567}
\newcommand{\nReviewDropMarketBGap}{-0.025289}

\newcommand{\nReviewDropMarketBTail}{28}
\newcommand{\nReviewDropMarketCTotal}{30.0715}
\newcommand{\nReviewDropMarketCBefore}{49.5850}

\newcommand{\nReviewDropMarketCAfter}{49.2993}
\newcommand{\nReviewDropMarketCGap}{-0.012844}

\newcommand{\nReviewDropMarketCTail}{12}
\newcommand{\nReviewDropMarketDTotal}{16.0477}
\newcommand{\nReviewDropMarketDBefore}{23.2069}

\newcommand{\nReviewDropMarketDAfter}{23.0212}
\newcommand{\nReviewDropMarketDGap}{-0.004658}

\newcommand{\nReviewDropMarketDTail}{12}
\newcommand{\nReviewDropMarketETotal}{5.3410}
\newcommand{\nReviewDropMarketEBefore}{6.0710}

\newcommand{\nReviewDropMarketEAfter}{5.9854}
\newcommand{\nReviewDropMarketEGap}{-0.000430}

\newcommand{\nReviewDropMarketETail}{2}

\newcommand{\nJoinRainKept}{1,658}
\newcommand{\nJoinRainPairs}{6,664}
\newcommand{\nJoinRainA}{0.57 & 0.92 & 0.96 & 0.99 & 0}
\newcommand{\nJoinRainB}{0.67 & 0.79 & 0.96 & 0.99 & 0}
\newcommand{\nJoinRainC}{0.77 & 0.85 & 0.86 & 0.99 & 0}
\newcommand{\nJoinRainD}{0.86 & 0.9 & 0.76 & 0.99 & 0}
\newcommand{\nJoinRainE}{0.92 & 0.65 & 0.99 & 0.38 & 0}
\newcommand{\nJoinRainF}{0.95 & 0.88 & 0.99 & 0.99 & 0}
\newcommand{\nJoinRainG}{0.97 & 0.9 & 0.91 & 0.99 & 0}
\newcommand{\nJoinRainH}{0.98 & 0.99 & 0.87 & 0.95 & 0}
\newcommand{\nJoinMarketKept}{1,497}
\newcommand{\nJoinMarketPairs}{3,000}
\newcommand{\nJoinMarketA}{0.760254804815 & 0.9856866846 & 0}
\newcommand{\nJoinMarketB}{0.99 & 0.037248932329 & 0}
\newcommand{\nJoinMarketC}{0.99 & 0.058349266396 & 0}

\newcommand{\nTimeReported}{1,532}
\newcommand{\nTimeMissing}{134}
\newcommand{\nClockEnd}{2400}
\newcommand{\nAboveFour}{215}
\newcommand{\nByThird}{175}
\newcommand{\nRandomHigh}{468}
\newcommand{\nRandomFull}{23}
\newcommand{\nRandomThree}{85}

\newcommand{\nFirstDayPlain}{5}
\newcommand{\nWindowMarketDate}{9 December 2026}
\newcommand{\nWindowMarketStart}{14:42:20}
\newcommand{\nWindowMarketEnd}{16:19:26}
\newcommand{\nWindowStationDate}{10 December 2026}
\newcommand{\nWindowStationStart}{05:10:10}
\newcommand{\nWindowStationEnd}{05:12:26}
\newcommand{\nWindowEnsembleDate}{10 December 2026}
\newcommand{\nWindowEnsembleStart}{05:15:04}
\newcommand{\nWindowEnsembleEnd}{05:40:42}
\newcommand{\nRunSeconds}{5}
\newcommand{\nTopAtom}{1/40}
\newcommand{\nRatioConstant}{1/20}

\newcommand{\nRegional}{1,091}
\newcommand{\nNoCode}{834}
\newcommand{\nTransferAAR}{3,16,25,30,34,37,40,61,62,63}
\newcommand{\nTransferAAB}{5,6,7,11,15,16,17,26,27}
\newcommand{\nTransferABR}{5,12,15,18,29,30}
\newcommand{\nTransferABB}{4,5,11,13,18}
\newcommand{\nTransferACR}{2,8,9,24,34,37,40,59,61,63}
\newcommand{\nTransferACB}{4,5,6,7,9,15,17,25,27}
\newcommand{\nTransferAER}{3,8,13,24,30,37,58,61,62}
\newcommand{\nTransferAEB}{5,6,7,10,15,16,18,26}
\newcommand{\nTransferAFR}{1,2,15,16,18,26,28,29,30}
\newcommand{\nTransferAFB}{2,3,4,6,13,17,18,19}
\newcommand{\nTransferAGR}{3,9,10,15,19,20,48,51,54,80,82,84}
\newcommand{\nTransferAGB}{5,6,7,8,9,10,11,12,20,22,29}
\newcommand{\nTransferAHR}{2,12,28,33,34,54,55,56,57,60}
\newcommand{\nTransferAHB}{4,5,6,7,8,10,17,24,25}
\newcommand{\nTransferAIR}{9,14,15,16,21,31,48,78,81,83,84}
\newcommand{\nTransferAIB}{5,6,7,8,10,11,17,28,29,30}
\newcommand{\nTransferAJR}{6,10,17,25,40,41,42,44}
\newcommand{\nTransferAJB}{4,5,6,8,9,21,22}
\newcommand{\nTransferAKR}{2,7,12,13,28,34,38,40,56,61,62,63}
\newcommand{\nTransferAKB}{4,5,6,7,8,17,18,19,24,26,27}
\newcommand{\nTransferALR}{2,5,16,18,26,30}
\newcommand{\nTransferALB}{4,5,6,13,19}
\newcommand{\nTransferAMR}{16,19,25,30,34,37,40,61,62,63}
\newcommand{\nTransferAMB}{6,7,12,15,16,17,19,26,27}
\newcommand{\nTransferAOR}{1,5,15,18,26,29,30}
\newcommand{\nTransferAOB}{3,4,5,13,17,18}
\newcommand{\nTransferAPR}{10,16,23,32,48,51,54,67,79,82,83}
\newcommand{\nTransferAPB}{6,7,8,11,13,17,20,21,22,26}
\newcommand{\nTransferAQR}{9,10,14,19,25,30,38,40,42,62,63}
\newcommand{\nTransferAQB}{6,7,10,12,15,16,18,19,20,26}
\newcommand{\nTransferARR}{3,8,9,13,16,24,37,38,40,59,61,63}
\newcommand{\nTransferARB}{5,6,7,9,10,11,15,18,19,25,27}
\newcommand{\nTransferASR}{10,18,22,25,28,43,44,45}
\newcommand{\nTransferASB}{5,6,13,14,16,22,23}
\newcommand{\nTransferAUR}{5,12,15,18,28,29,30}
\newcommand{\nTransferAUB}{4,5,11,13,18,19}
\newcommand{\nTransferAVR}{10,15,19,24,32,38,51,52,80,81,83,84}
\newcommand{\nTransferAVB}{6,7,8,11,12,13,17,21,29,30,31}
\newcommand{\nTransferAWR}{8,12,17,24,29,37,60,62}
\newcommand{\nTransferAWB}{5,6,7,10,15,18,25}
\newcommand{\nTransferAXR}{1,2,5,15,18,29}
\newcommand{\nTransferAXB}{3,4,5,6,13}
\newcommand{\nTransferAYR}{1,6,22,23,38,41,43,44,45}
\newcommand{\nTransferAYB}{3,4,5,6,20,21,22,23}
\newcommand{\nTransferAZR}{9,14,19,31,47,51,76,79,80,82,83}
\newcommand{\nTransferAZB}{5,6,7,8,10,11,12,28,29,30}
\newcommand{\nTransferBAR}{2,6,10,22,25,28,43,44,45}
\newcommand{\nTransferBAB}{4,5,6,7,14,16,22,23}
\newcommand{\nTransferBBR}{1,2,5,6,16,18,26,30}
\newcommand{\nTransferBBB}{3,4,5,6,7,13,19}
\newcommand{\nTransferBCR}{3,8,16,24,30,34,38,60,62,63}
\newcommand{\nTransferBCB}{5,6,7,15,16,17,18,25,26}
\newcommand{\nTransferBDR}{2,3,9,10,31,43,47,51,75,80,81}
\newcommand{\nTransferBDB}{4,5,6,7,8,10,17,19,20,29}
\newcommand{\nTransferBER}{1,2,6,21,25,40,41,42,44}
\newcommand{\nTransferBEB}{3,4,5,6,7,8,21,22}
\newcommand{\nTransferBGR}{8,9,16,24,34,37,58,61,62}
\newcommand{\nTransferBGB}{5,6,7,9,11,15,17,26}
\newcommand{\nTransferBHR}{4,10,15,20,23,24,44,51,52,54,83,84}
\newcommand{\nTransferBHB}{6,7,8,9,10,12,13,19,21,22,30}
\newcommand{\nTransferBJR}{1,2,3,24,29,30,31,35,38,59,60,62,63}
\newcommand{\nTransferBJB}{2,3,4,5,6,15,16,17,18,25,26,27}
\newcommand{\nTransferBKR}{3,12,16,17,29,34,37,38,40,42,59,61,63}
\newcommand{\nTransferBKB}{5,6,7,8,11,16,17,18,19,20,25,27}
\newcommand{\nTransferBLR}{4,10,15,19,23,51,54,80,82,83}
\newcommand{\nTransferBLB}{6,7,8,9,10,11,13,22,29}
\newcommand{\nTransferBMR}{1,6,16,22,25,26,37,43,44}
\newcommand{\nTransferBMB}{3,4,5,6,14,15,20,22}
\newcommand{\nTransferBOR}{10,15,20,32,43,51,54,72,79,83}
\newcommand{\nTransferBOB}{6,7,8,10,12,17,21,27,30}
\newcommand{\nTransferBPR}{2,8,9,10,16,39,44,48,51,54,82,83,84}
\newcommand{\nTransferBPB}{4,5,6,7,8,9,18,19,20,22,30,31}
\newcommand{\nTransferBQR}{13,16,19,25,30,34,40,42,61,62,63}
\newcommand{\nTransferBQB}{6,7,11,12,15,16,19,20,26,27}

\newcommand{\authoremail}{kl3685@columbia.edu}
\title{Peaklaw: Pricing Forecast Revisions from the Law of Their Peaks}
\author{Karl Cosimo Li\\ Columbia University\\ {\normalfont\texttt{\authoremail}}}
\hypersetup{pdfauthor={Karl Cosimo Li},pdftitle={Peaklaw: Pricing Forecast Revisions from the Law of Their Peaks}}
\date{}
\begin{document}
\maketitle
\begin{abstract}
We introduce Peaklaw, a construction that attains the least saving a decision maker can expect from the last of several calibrated forecasts when only the distribution of their peaks is known. A peak is the highest probability that a case attains through settlement, and the saving is measured against acting on the prior at a cost no lower than that prior. Under calibration given the history, failures that crossed a level above cost come with successes that crossed it too, and each such level sets a lower bound on the saving. Peaklaw attains the largest of these bounds with every peak mass intact whenever one calibrated report could produce the finite peak law, using one report for each distinct peak between cost and certainty, or one report in the absence of such peaks. Even a law with one maximizing level can need all of these reports. The bound tests calibration using settled peaks and last forecasts. For grid forecasts paired by date with station indicators for at least one millimetre of rain, the mean excess of the last forecast over a cost of $\nCostA$ is $\nObserved$ per station day against the required $\nRequired$, so these pairs violate calibration given the history.
\end{abstract}

\setcounter{topnumber}{1}
\suppressfloats[t]
\FloatBarrier
\section{Introduction}\label{sec:intro}

By the time a grower must protect a crop, rain may look much less likely than on Monday. The last forecast guides the decision, and its worth to the grower is the expected saving over acting on the prior. Suppose past cases retain only their peaks, the highest probabilities of rain through the day itself. How little can the last forecast save, and how many reports does it take to save so little?

\begin{figure}[t]
\centering
\figuredescription{Purple lines give the forecasts of rain from four days to one day ahead for dry days that peaked above one half. Eight coral lines peak near certainty, and one of them ends below the cost. Bars at the right count the days at each peak. A second plot gives the excess that calibration requires at each level. It climbs above the line of the delivered excess and is highest at the last level, at about twice that line.}%
\includegraphics[width=\textwidth]{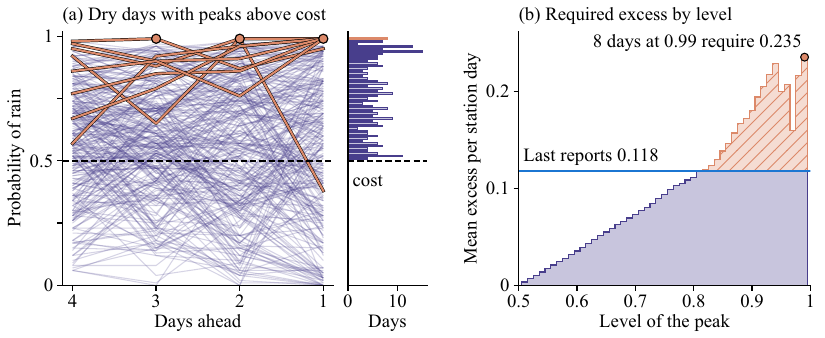}%
\finishdescription
\caption{Calibration would require about twice the excess the last rain forecasts deliver. (a) Paths on dry days with peaks between cost $\nCostA$ and certainty. The bars count days and the dots mark peaks of $\nWAwitness$ on the $\nWAcount$ coral paths. (b) Mean excess required by dry days at or above each level. The blue line gives the observed mean and hatching the shortfall.}
\label{fig:paths}
\end{figure}

Under calibration given the history, at least three in four cases that reach $\nThreeQuarters$ end in rain, so that each dry day among them brings at least three wet days on average and guarantees a saving at lower costs. For the rain forecasts in Figure~\ref{fig:paths} this argument requires about twice what the last reports deliver. The inequality of \citet{blown} bounds one crossing at a time but leaves open whether the largest bound is attainable. Classical bounds on a martingale maximum start from distributions at fixed dates~\citep{dubins,hobson,pathwise,maxmax}, which the peaks do not determine.

The difficulty is that all of the peaks are prescribed at once. For the saving to equal the bound at one level, every case that crosses the level has to land on it exactly and must not finish below cost, and no other case may finish above cost, yet the same history has to give every other peak its share of dry days. Cases with low peaks must then fall from levels that cases with high peaks have to climb through, and the peaks give neither the dates nor the number of these moves.

We resolve this conflict by describing the dry days alone and adding their peaks from the highest down. Each new level is the peak of some paths and a stop for the paths with higher peaks, and the falls of the first can then balance the rises of the second. We call this construction Peaklaw. Earlier work gives the martingale property of such calibration~\citep{sequences} and a bound at each level~\citep{blown}. We add what all of the peaks imply together and make the following contributions:
\begin{enumerate}
\item We prove that the largest of the crossing bounds is the least possible saving for every finite peak law that one calibrated report can produce, and Peaklaw attains it with every peak mass intact.
\item For these laws one report per distinct peak between cost and certainty suffices with a minimum of one report. Some laws need the full count even with one maximizing level, though \nSpare{} of \nCases{} computed pairs of laws and costs need fewer.
\item We turn the bound into a test that uses settled peaks and last forecasts. Rain forecasts fail at all five costs and Manifold markets at the top three.
\end{enumerate}

\FloatBarrier
\section{What the Last Forecast Saves}\label{sec:setting}

Peaks can constrain the last forecast only if calibration extends over the whole history, and we begin with why the usual form of calibration is too weak before we price the last forecast by the decision that it serves.

\subsection{Calibration Given the History}

Calibration compares forecasts with success rates within groups of cases, and the choice of groups matters~\citep{sharpness,multi}. Grouping by the value of the current forecast alone can make the saving vanish. Suppose that protection costs $\nHalf$ and that six cases in ten stay at $\nWBND$, while the other four open at $\nThreeQuarters$ and three of these then rise to $\nPathCB$ as one drops to $\nHalf$. Only the rise pays, and the last report saves $\nCaseT$ per case. Replacing every last report with $\nHalf$ keeps the forecasts calibrated by value, as half of all cases succeed, but it removes the saving and hides that the cases opening at $\nThreeQuarters$ still succeed three times in four. We therefore require calibration given every past report.

\begin{assumption}[Dates and prior]\label{as:space}
Fix an integer $N\ge{\nOne}$ and a prior ${\nZero}<r<{\nOne}$. Give reports $P_{\nOne},\ldots,P_N$ and binary outcome $Y$ a joint law $\prob$ on the Borel space %
\begin{equation}\label{eq:space} \Omega=[{\nZero},{\nOne}]^N\times\{{\nZero},{\nOne}\},\qquad \E_{\prob}Y=r .\end{equation}\end{assumption}
We call $Y=\nOne$ a success and $Y=\nZero$ a failure, use $\E$ for expectation under $\prob$ and allow a report to repeat. The prior opens the history and the outcome closes it, which for $\nZero\le n\le N+\nOne$ we express as %
\begin{equation}\label{eq:info} P_{\nZero}=r,\quad P_{N+{\nOne}}=Y,\quad \mathcal F_n=\sigma(P_{\nZero},\ldots,P_n). \end{equation}
\begin{assumption}[History calibration]\label{as:cal}
At every date, including the prior, require almost surely %
\begin{equation}\label{eq:cal} \E[Y\mid\mathcal F_n]=P_n\qquad({\nZero}\le n\le N). \end{equation}\end{assumption}
This is the martingale property through settlement~\citep{sequences}, under which a report of unity at any date means certain success (Lemma~\ref{r:history}). We count settlement in the peak, and a success thus always peaks at unity while a failure keeps the highest value that its reports attained.

\begin{assumption}[Finite peak law]\label{as:archive}
Fix the law of the settled peak $M$, where %
\begin{equation}\label{eq:archive} M^-=\max_{{\nZero}\le n\le N}P_n,\quad M=\max\{M^-,Y\}. \end{equation} Its mass at unity is $r$. Its restriction $\mu$ to $(r,{\nOne})$ has finite support $\mathcal X$ with %
\begin{equation}\label{eq:atoms} \mathcal X=\{p_{\nOne}<\cdots<p_m\},\quad \mu_x=\prob(M=x)>{\nZero} \end{equation} for $x\in\mathcal X$. The balance ${\nOne}-r-\sum_{x\in\mathcal X}\mu_x\ge{\nZero}$ is at $r$.
\end{assumption}
We call the peaks in $\mathcal X$ interior, and in the rain example they belong to dry days only. The assumption restricts the peaks and nothing else about the path, and a report below a past maximum may have a continuous distribution. Constant reports at the prior satisfy all three assumptions without any interior peak, whereas the pooled reports above violate Assumption~\ref{as:cal} and a certain event violates Assumption~\ref{as:space}.

\suppressfloats[t]
\subsection{The Saving and Its Range}

A score averages over the costs of many decisions~\citep{reid,dominance}, but a buyer of forecasts often faces a single one. We price the last report by one action, for which a false alarm costs $t$, a miss $\nOne-t$ and a correct decision nothing.

\begin{assumption}[Decision costs]\label{as:cost}
Fix $r\le t<{\nOne}$. At probability $q\in[{\nZero},{\nOne}]$ act exactly when $q>t$. Set, for $a\in\mathbb R$, %
\begin{equation}\label{eq:loss} \ell(q)=\min\{({\nOne}-t)q,t({\nOne}-q)\},\quad a_+=\max\{a,{\nZero}\}. \end{equation}\end{assumption}
With the cost at or above the prior, the prior alone never triggers the action, and the whole saving comes from last reports above cost. Under Assumptions~\ref{as:space}, \ref{as:cal} and~\ref{as:cost} it equals the mean excess %
\begin{equation}\label{eq:value} V=\E(P_N-t)_+=r({\nOne}-t)-\E\ell(P_N), \end{equation} which we call the price of the last report, as a buyer gains from any fee below it.
\begin{proposition}[Price of information]\label{r:value}
Under Assumptions~\ref{as:space}, \ref{as:cal} and~\ref{as:cost}, \eqref{eq:value} gives the saving and ${\nZero}\le V\le r({\nOne}-t)$. The upper bound is attained iff $P_N=Y$ almost surely.
\end{proposition}

Histories with the same peaks can have different prices, and our question is how different they can be. We call a law that meets Assumptions~\ref{as:space} to~\ref{as:archive} a history, and for fixed $r$ and $\mu$ a horizon $N$ is feasible when the set $\mathcal P_N$ of histories is nonempty. At a feasible horizon and a cost from Assumption~\ref{as:cost} the prices extend over the range %
\begin{equation}\label{eq:prices} L_N=\inf_{\prob\in\mathcal P_N}V,\quad U_N=\sup_{\prob\in\mathcal P_N}V. \end{equation} Weak limits on the compact set $\Omega$ preserve both the peak law and calibration, so both ends are attained; mixtures fill the range between them, and repeating the last report keeps every price available at the next horizon.

\begin{lemma}[Nested intervals]\label{r:compact}
Under Assumptions~\ref{as:space} to~\ref{as:cost}, at each feasible $N$ prices fill $[L_N,U_N]$. The interval grows by inclusion with $N$.
\end{lemma}
More reports can thus only lower the least price $L_N$. Section~\ref{sec:results} finds how low it can go, and Section~\ref{sec:reports} counts the reports that this takes.

\FloatBarrier
\section{The Least Price a Peak Law Allows}\label{sec:results}

With one report the peaks fix the mass at each interior level above the prior. Every level above cost adds to the price, yet with revisions a single crossing bound can determine the entire price.

\subsection{One Report as a Benchmark}

With one report a failure peaks at the report it received, and as reports at $x\in\mathcal X$ fail at rate $\nOne-x$ by Assumption~\ref{as:cal}, the failures that peak at $x$ determine the mass $v_x$ of reports there. The remaining cases have mass $R$ and must supply the amount $S$ of the mean, where sums over $x$ use $\mathcal X$ and %
\begin{equation}\label{eq:resid} v_x=\frac{\mu_x}{{\nOne}-x},\quad R={\nOne}-\sum_xv_x,\quad S=r-\sum_x xv_x . \end{equation} To price these reports we order the $k$ members of $\mathcal X$ above cost as $x_{\nOne}<\cdots<x_k$, and for ${\nOne}\le i\le k$ and ${\nZero}\le x<{\nOne}$ we set %
\begin{equation}\label{eq:odds} \begin{gathered} w_i=\mu_{x_i},\quad W_i=\sum_{j=i}^k w_j,\quad o(x)=\frac{x-t}{{\nOne}-x},\\ o_i=o(x_i),\quad H=\sum_i o_iw_i,\quad T=\max_i o_iW_i , \end{gathered} \end{equation} with empty sums and maxima equal to zero. A unit of failures at $x$ requires $\nOne/(\nOne-x)$ units of reports, each exceeding cost by $x-t$, and $o(x)$ is thus the price that one failure at $x$ adds. All interior peaks together add $H$, and the remaining cases can add nothing or reveal the outcome, with the candidate endpoints %
\begin{equation}\label{eq:single} H,\qquad H+({\nOne}-t)S . \end{equation}
\begin{proposition}[One report]\label{r:single}
Given the data of Assumptions~\ref{as:space}, \ref{as:archive} and~\ref{as:cost}, a calibrated law exists at one date iff $S\ge{\nZero}$, with endpoints \eqref{eq:single}. At feasible $N\ge{\nTwo}$, $U_N=r({\nOne}-t)$ iff $N-{\nOne}$ dates are feasible.
\end{proposition}
\begin{table}[!t]
\caption{The least price per case is $\nStageOne$ with one report, $\nStageTwo$ with two and $\nStageThree$ with three. At prior and cost $\nHalf$, $w$ is the failure mass at peak $x$, $W$ its tail from $x$ up to but excluding unity and $o=(x-\nHalf)/(\nOne-x)$. The first price is the sum of $ow$ and the last the maximum of $oW$.}
\label{tab:steps}
\ordinaryrows
\begin{lrbox}{\printtablebox}\begin{tabular}{*{6}{x{29}}}
\shline
$x$ & $w$ & $o$ & $W$ & $ow$ & $oW$\\
\shline
\nStepAA{} & \nStepAB{} & \nStepAC{} & \nStepAD{} & \nStepAE{} & \nStepAF{} \\
\nStepBA{} & \nStepBB{} & \nStepBC{} & \nStepBD{} & \nStepBE{} & \nStepBF{} \\
\nStepCA{} & \nStepCB{} & \nStepCC{} & \nStepCD{} & \nStepCE{} & \nStepCF{} \\
\shline
\end{tabular}\end{lrbox}\printtablefit
\end{table}

For $S\ge\nZero$ the identity $rR-S=\sum_x(x-r)v_x$ gives $R>\nZero$ and $S/R\le r$, with $R=\nOne$ for an empty support. The remaining mass can report its own mean $S/R$ for the minimum or split between unity and zero for the maximum. At a longer horizon the full price requires a last report that reveals the outcome, and removing that report leaves every settled peak in place. Table~\ref{tab:steps} gives these quantities for a law with three peaks above cost, which we follow through the next two sections. Its price with one report is $H=\nStageOne$, twice the largest product $T=\nStageThree$. The question is how much of this difference further reports can remove.

\subsection{What a Crossing Guarantees}

A second report breaks this benchmark, as a forecast can now come down after its peak and the last report no longer shows the excess, but calibration still controls the first report at or above a level. For each level $x_i$ above cost let $\min\varnothing=\infty$ and put %
\begin{equation}\label{eq:hit} \tau_i=\min\{n\le N:P_n\ge x_i\},\quad A_i=\{\tau_i\le N\}. \end{equation} With $P_{\tau_i}$ used only on $A_i$ and $\ind$ for an indicator, summing \eqref{eq:cal} over the dates of this first hit gives %
\begin{equation}\label{eq:cross} W_i=\E[({\nOne}-P_{\tau_i})\ind_{A_i}]\le({\nOne}-x_i)\prob(A_i). \end{equation} Crossings of $x_i$ are thus at least $\nOne/(\nOne-x_i)$ times as frequent as the failures that peak there or above.

Conditional on failure \eqref{eq:cross} is Doob's maximal inequality, and \citet{blown} use it to bound the highest win probability of an eventual loser. For a buyer, however, the same inequality bounds the price from below. Acting on every case in $A_i$ is worth at least $(x_i-t)\prob(A_i)\ge o_iW_i$, and the last report can only improve on that decision because it contains later news.

\begin{lemma}[First passage]\label{lem:bound}
Every history under Assumption~\ref{as:cost} satisfies %
\begin{equation}\label{eq:tail} V\ge T\ge o_iW_i\qquad({\nOne}\le i\le k). \end{equation} Equality $V=o_iW_i$ holds iff almost surely $P_{\tau_i}=x_i$ and $P_N\ge t$ on $A_i$, with $P_N\le t$ off it. At $k={\nZero}$, $V=T$ iff $P_N\le t$ almost surely.
\end{lemma}
How far a history lies above the bound follows from the same sum, %
\begin{equation}\label{eq:excess}
\begin{aligned}
 V-o_iW_i={}&\E[(t-P_N)_+\ind_{A_i}]\\
 &+\E[(P_N-t)_+\ind_{A_i^c}]\\
 &+\frac{\nOne-t}{\nOne-x_i}\E[(P_{\tau_i}-x_i)\ind_{A_i}] .
\end{aligned}
\end{equation} The first term charges a finish below cost after a hit, the second a finish above cost without one and the third an overshoot of the level. In Table~\ref{tab:steps} crossings of $\nFiveEighths$ guarantee a price of $\nStepAF$, and crossings of $\nThreeQuarters$ or of $\nSevenEighths$ guarantee $\nStageThree$. The bound is the least price only if a single history avoids all three losses at the maximizing level.

\subsection{A History That Attains the Bound}

Avoiding the three losses may seem easy with only the maximizing level in mind, but every peak is prescribed. Failures with higher peaks must pass through this level exactly, failures with lower peaks must not finish above cost, and each group must preserve its mass. An inequality at one level cannot show that one history does all of this. The next theorem does, with one report for each level above cost.

\begin{theorem}[Attainment at the level count]\label{thm:many}
Given the data of Assumptions~\ref{as:space}, \ref{as:archive} and~\ref{as:cost} with $({\nOne}-t)S + H\ge T$, for every $N\ge\max\{{\nOne},k\}$ a law satisfying Assumption~\ref{as:cal} attains $L_N=T$.
\end{theorem}
When one report is feasible $S\ge\nZero$ and, with $o_i$ increasing in $i$, also $H\ge T$, so the condition of the theorem is met and the least price equals $T$ at every horizon from $\max\{\nOne,k\}$ on. The condition compares the upper end of \eqref{eq:single} with the bound, and for $k\ge\nTwo$ it can hold with $S$ slightly negative, where $k$ reports can produce the peaks and one cannot. With $k=\nZero$ it is the criterion for one report.

\begin{algorithm}[!t]
\caption{Peaklaw adds one level at a time in front of the paths already placed and returns a history with price $T$.}
\label{alg:peaklaw}
\begin{algorithmic}[1]
\REQUIRE $r$, $t$ and masses $\mu$ with $({\nOne}-t)S+H\ge T$
\STATE $G\gets{\nZero}$, $E\gets{\nZero}$
\FOR{$i=k,\ldots,{\nOne}$}
\STATE $o\gets o_i$, $\nu\gets w_i/({\nOne}-r)$, $c\gets\min\{E-oG,\nu o\}$
\STATE for $E>oG$, put $o$ before a fraction $c/(E-oG)$ of each path and repeat the first value on the rest
\STATE add mass $\nu$ at $o$, followed on later dates by $o-c/\nu$
\STATE $G\gets G+\nu$, $E\gets\max\{E,oG\}$
\ENDFOR
\STATE for interior $x\le t$ add the constant path at $o(x)$ with probability $\mu_x/({\nOne}-r)$
\STATE add the constant path that restores the mean $o(r)$
\STATE set $P=(Z+t)/({\nOne}+Z)$ on each path, weight it by $({\nOne}-r)/({\nOne}-P_N)$ and draw $Y$ at $P_N$
\end{algorithmic}
\end{algorithm}

\paragraph{The Peaklaw construction.}
The peaks determine how many failures stop at each level but not how many successes pass through it. We therefore describe the failures alone. Conditional on failure $Z=o(P)$ is a martingale from $z=o(r)$ (Lemma~\ref{r:change}), the prescribed masses become the probabilities $w_i/(\nOne-r)$, and the price is $\nOne-r$ times the mean of the positive part of $Z_N$. We add the levels from the highest down because every path already placed then starts above the new level and can stop there first without changing its later reports (Algorithm~\ref{alg:peaklaw}). A new level is the peak of some paths, which may come down from it, and a stop for those with higher peaks, which must rise from it. Every unit of fall that balances a unit of rise comes off the price.

Let $G$ be the probability placed so far and $E$ the integral of its first values, both zero at the start. The paths of a new level $o=o_i$, which have probability $\nu=w_i/(\nOne-r)$, can fall by $\nu o$ in total before they are at cost, where $Z=\nZero$, and the earlier paths can rise by $E-oG$ in total if they stop first at $o$. Balancing the smaller amount leaves %
\begin{equation}\label{eq:join}
\begin{aligned}
 c&=\min\{E-oG,\nu o\},\\
 E+\nu o-c&=\max\{E,o(G+\nu)\}.
\end{aligned}
\end{equation} If $\nu o$ is the smaller amount, all of the new failures drop to cost and the integral does not change; if $E-oG$ is smaller, every earlier path stops at the new level and the integral rises to the product there. After the last level it thus equals $T/(\nOne-r)$. One proportion for all earlier paths preserves their later means and peaks, and none stops if $E=oG$.

\begin{figure}[!t]
\centering
\figuredescription{Bands show the paths of failures over three reports. The top pair rises to seven eighths, and half of it stops at five eighths first. Two middle bands drop from three quarters to one half, and the widest band drops from five eighths to one half. Beside them the price with one report doubles as levels are added while the price of Peaklaw stays the same.}%
\includegraphics[width=234bp]{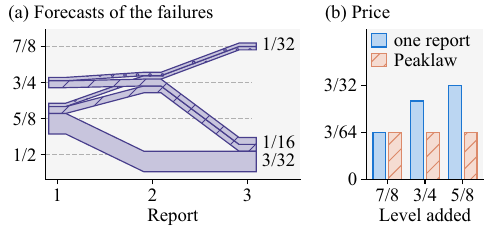}%
\finishdescription
\caption{Inserting a level leaves the Peaklaw price unchanged. (a) Among failures in Table~\ref{tab:steps}, the bands trace paths that peak above cost. Heights and final fractions give shares of all failures. (b) As levels enter from highest to lowest, the price per case rises with one report but stays at $\nStageThree$ with Peaklaw (hatched).}
\label{fig:passes}
\end{figure}

For the law in Table~\ref{tab:steps} the first pass places the failures that peak at $\nSevenEighths$ (Figure~\ref{fig:passes}). At $\nThreeQuarters$ the falls and the rises balance exactly, so every path to $\nSevenEighths$ stops at $\nThreeQuarters$ and every failure that peaks there drops to cost. At $\nFiveEighths$ the new failures can balance only half of the rise that the earlier paths allow; half of those paths stop at $\nFiveEighths$, the others repeat their first report and the new failures again drop to cost. The integral stays at $\nStageOne$ through all three passes, and the price is half of it, the bound $\nStageThree$, whereas with one report it would rise to $\nStageOne$.

Levels at or below cost stay constant, and their values $o(x)$ of mass $\mu_x/(\nOne-r)$ for $x\le t$ bring the integral to $A$ and leave mass $u=(R-S)/(\nOne-r)$, for which %
\begin{equation}\label{eq:restore}
 (\nOne-r)(z+tu-A)=(\nOne-t)S + H - T\ge\nZero
\end{equation} is the condition of the theorem. Since all paths placed to this point start above $z$, we have $u>\nZero$, and the constant $(z-A)/u$ in $[-t,z]$ fills the remaining mass. To return to forecasts, set $P=(Z+t)/(\nOne+Z)$, weight each path by $(\nOne-r)/(\nOne-P_N)$ and draw $Y$ at $P_N$. The weight and its product with $P_N$ are affine in $Z_N$, so averaging over the continuations of a prefix gives \eqref{eq:cal}, the masses and the price $T$ (Appendix~\ref{app:many}).

\FloatBarrier
\section{How Many Reports the Least Price Needs}\label{sec:reports}

Peaklaw spends one report on each level above cost, yet a buyer may see only two or three. We ask when fewer reports are too few, what the least price is after a single revision and how often the full count is needed.

\subsection{Ties Need Dates of Their Own}

\begin{figure}[!t]
\centering
\figuredescription{A purple staircase of failing shares touches a falling coral curve at four levels. Beside it a band climbs through the four levels in four reports, and parts of it drop to one half after each of the first three. A dashed path jumps over the second level and arrives one report earlier.}%
\includegraphics[width=234bp]{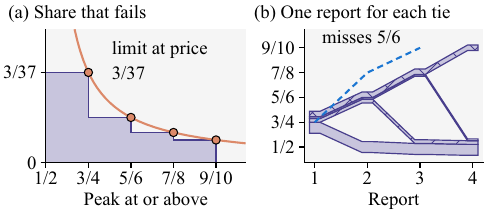}%
\finishdescription
\caption{Four ties at prior and cost $\nHalf$ require four reports. (a) The failure tail touches the limit $(\nTiedCT)/o(x)$ at each marked level. Both panels space levels by $o(x)$. (b) Bands follow failures in proportion to their mass. The dashed path reaches the highest peak in three reports by missing the second tie.}
\label{fig:ties}
\end{figure}

Equality in Lemma~\ref{lem:bound} has to hold at every level whose product equals $T$, and we count these levels by %
\begin{equation}\label{eq:ties} g=\#\{{\nOne}\le i\le k:o_iW_i=T\}. \end{equation} A failure that peaks at the highest of them must land on each lower one exactly, and one report can land on one level only. Figure~\ref{fig:ties} shows a law with four ties. Its failure tail $W$ touches the curve $T/o(x)$ at each of them, and a history that attains $T$ has to stop at all four.

\begin{theorem}[Ties require distinct dates]\label{thm:count}
Under Assumptions~\ref{as:space} to~\ref{as:cost}, $L_N>T$ at each feasible $N<g$. For every $k\ge{\nTwo}$ some peak law with $S>{\nZero}$ has $L_{k-{\nOne}}>T=L_k$.
\end{theorem}
For the second part we need a law in which all $k$ levels tie. At $r=t=\nHalf$ take, for $\nOne\le j\le k$, %
\begin{equation}\label{eq:tied} x_j=\frac{{\nTwo}j+{\nOne}}{{\nTwo}j+{\nTwo}},\ \ W_j=\frac{c}{{\nTwo}j},\ \ c=\frac{{\nOne}}{{\nTwo}+{\nTwo}\sum_{h={\nOne}}^k{\nOne}/h}. \end{equation} Every product $o_jW_j$ equals $c/\nTwo$. Summation by parts with $x_j/(\nOne-x_j)=\nTwo j+\nOne$ gives $r-S=\nTwo\sum_jW_j+W_{\nOne}$ and hence $S=c/\nTwo$, which means that one report is feasible while the least price requires all $k$. With fewer reports than ties some crossing must overshoot by at least the distance between two tied levels, and Appendix~\ref{app:many} turns this distance into a positive lower bound on $L_N-T$. An exact tie is fragile, which suggests that a law with a single maximum needs fewer reports; however, it may still need them all.

\begin{proposition}[A single maximizer can need every date]\label{prop:perturb}
For every $k\ge{\nTwo}$, under Assumptions~\ref{as:space} to~\ref{as:cost} there exists a law with $r=t=\nHalf$, $S>{\nZero}$, $g={\nOne}$, $T=o_{\nOne}W_{\nOne}$ and $L_{k-{\nOne}}>T$.
\end{proposition}
Moving mass $\epsilon$ from the prior to the first peak raises only the first product and reduces $S$ by $\nWD\epsilon$, which leaves it positive for small shifts. If equality held at $k-\nOne$ dates along shifts tending to zero, the varying law argument in the proof of Lemma~\ref{r:compact} would give equality in the limit, contradicting Theorem~\ref{thm:count}. The same count of exact hits shows why the peak law has to be finite, since a failure tail proportional to $\nOne/o$ on an interval of levels ties at every one of them and no fixed number of reports can hit them all (Appendix~\ref{app:test}).

\subsection{The Price Interval after One Revision}

With three tied levels and only two reports, Theorem~\ref{thm:count} rules out $T$ but leaves the buyer without a price. One revision gives a failure only one move, either up to its peak or down from it. As the second report must average to the first among cases starting at the same level, a fall that balances a rise can use only mass available at that starting level. Let $\lambda_{ij}$ be the mass of failures that rise from $x_i$ to $x_j$ with $i<j$. The balancing fall to cost takes mass $\rho_{ij}\lambda_{ij}$ at $x_i$, and the failures that peak at $x_i$ must supply both these falls and the rises that end there, %
\begin{equation}\label{eq:capacity} \begin{gathered} \rho_{ij}=(o_j-o_i)/o_i,\quad\lambda_{ij}\ge{\nZero},\\ \sum_{j>i}\rho_{ij}\lambda_{ij}+\sum_{h<i}\lambda_{hi}\le w_i \quad({\nOne}\le i\le k). \end{gathered} \end{equation} Each balanced rise takes $(o_j-o_i)\lambda_{ij}$ off the price of one report, which leaves at least %
\begin{equation}\label{eq:pair} F=\sum_i o_iw_i-\max_{\lambda}\sum_{i<j}(o_j-o_i)\lambda_{ij}. \end{equation} We call $F$ the pairing value. Computing it takes a linear program with one variable for each pair of levels.

\begin{theorem}[Two date interval]\label{r:pair}
Every two date history under Assumption~\ref{as:cost} has $V\ge F$. If $({\nOne}-t)S + H\ge F$, then $L_{\nTwo}=F$. For $S\ge{\nZero}$ the prices fill $[F,r({\nOne}-t)]$.
\end{theorem}
The completion of Peaklaw attains $F$ once $F$ replaces $T$ in \eqref{eq:restore}. For the lower bound we price the failures at each level by minimizing $\sum_iw_iy_i$ over $y_i\ge\nZero$ with $\rho_{ij}y_i+y_j\ge o_j-o_i$, where $y_i$ need not exceed $o_i$. Put $z_i=\nOne-y_i/o_i$, $a(x_i)=z_io_i$ and $b(x_i)=z_i(\nOne-t)/(\nOne-x_i)$, with both functions zero elsewhere. Successive reports $p,q$ satisfy %
\begin{equation}\label{eq:shortpair} (q-t)_+\ge(\nOne-q)a(\max\{r,p,q\})+b(p)(q-p), \end{equation} where the increment $q-p$ has conditional mean zero, and the right side averages to $\sum_i w_i a(x_i)=F$ by duality.

\begin{figure}[!t]
\centering
\figuredescription{The hatched share of pairs at the bound is largest for three levels and below a fifth for seven and eight. Marks at the right give distances above the bound for all remaining pairs.}%
\includegraphics[width=234bp]{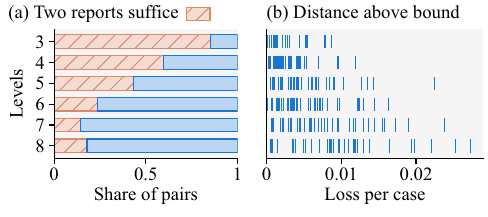}%
\finishdescription
\caption{Two reports attain the bound for most pairs with three levels above cost and few with seven or eight. (a) Hatched share at the bound by number of levels. (b) Excess price per case for each pair in the blue remainder.}
\label{fig:extra}
\end{figure}

In Table~\ref{tab:steps} only two levels tie, yet the balanced rises save $\nReduction$, leaving $\nStageTwo$, still $\nPairrisesA$ above the bound. Two reports suffice for \nPaired{} of the \nHigh{} pairs in Figure~\ref{fig:extra}, from \nReviewDateDB{} of $\nWBFH$ with three levels to \nReviewDateIB{} of $\nWDJ$ with eight. Keep the levels in Table~\ref{tab:steps} and set $r=t=\nHalf$. With failure masses $(\nWB/\nWBF,\nWBB/\nWIE,\nWB/\nWCI)$, the remaining moment is negative and $F=\nCounterF$ falls short of $L_{\nTwo}=\nCounterprice$ (Appendix~\ref{app:negative}).

\paragraph{The upper end.}
For $S<\nZero$ revelation would leave a feasible first report, contradicting Proposition~\ref{r:single}. At $r<p<\nOne$ some of the mass at $p$ must report $q\le p$ and fail. Thus $p$ must be a listed peak, as must any $q$ between $\max\{r,p\}$ and certainty (Lemma~\ref{r:support}). The column $(p;u)$ reports $p$ first and then $u$ with probability $p/u$ and zero otherwise, and the list consists of constant zero, $(\nOne;\nOne)$, $(r;\nOne)$, $(p_i;\nOne)$ and $(p_i;p_j)$ with $i<j$. If column $a$ starts at $p_a$ and has expected loss $d_a$ and failure mass $b_{ia}$ at peak $p_i$, the least loss is %
\begin{equation}\label{eq:cover} \begin{aligned} C={}&\min_{s\ge{\nZero}}\ \sum_a d_as_a,\\ &\sum_a s_a={\nOne},\quad \sum_a p_as_a=r,\\ &\sum_a b_{ia}s_a=\mu_{p_i}\qquad (i\le m). \end{aligned} \end{equation}
\begin{theorem}[Minimum loss gives the upper price]\label{thm:cover}
For every peak law under Assumptions~\ref{as:space} to~\ref{as:cost} feasible at two dates, $U_{\nTwo}=r({\nOne}-t)-C$ with an optimum omitting $({\nOne};{\nOne})$.
\end{theorem}
Rises that replace revelation must together save $-S$ of the mean. A feasible dual vector bounds loss along each path by peak charges and an affine function of the first report plus a multiple of $q-p$ whose coefficient depends only on $p$. The last term therefore has conditional mean zero, giving the bound in expectation (Proposition~\ref{r:slope}).

\subsection{How Often Fewer Reports Suffice}\label{sec:often}

How often does the worst case occur? At prior $\nHalf$ we took the \nReviewDistinct{} laws induced by eight equally weighted reports of that mean on a fixed grid and \nReviewAdded{} further laws at costs spaced by sixteenths. After the first results we drew \nDraws{} laws with three to eight interior levels and reused each at three costs\post{} (Appendix~\ref{app:implementation}). Of \nCases{} pairs, \nSpare{} need fewer than $\max\{\nOne,k\}$ reports and only \nHard{} need more than three (Table~\ref{tab:counts}).

\suppressfloats[t]
\begin{table}[!t]
\caption{Of \nCases{} pairs of peak law and cost at prior $\nHalf$, \nSpare{} attain the bound with fewer than $\max\{\nOne,k\}$ reports, where $k$ counts peaks between cost and certainty. Need counts the rest. The numbered columns count pairs by fewest reports. The last rows give costs for \nEarlier{} fixed pairs and \nRandom{} drawn after the first results\post{}.}
\label{tab:counts}
\ordinaryrows
\begin{lrbox}{\printtablebox}\begin{tabular}{@{\extracolsep{\fill}}*{8}{r}@{}}
\shline
$k$ & Need & Earlier & $\nWB$ & $\nWC$ & $\nWD$ & $\nWE$ & $\nWF$\\
\shline
\nGroupAA{} & \nGroupAC{} & \nGroupAD{} & \nReviewDateAA{} & \nReviewDateAB{} & \nReviewDateAC{} & \nReviewDateAD{} & \nReviewDateAE{}\\
\nGroupBA{} & \nGroupBC{} & \nGroupBD{} & \nReviewDateBA{} & \nReviewDateBB{} & \nReviewDateBC{} & \nReviewDateBD{} & \nReviewDateBE{}\\
\nGroupCA{} & \nGroupCC{} & \nGroupCD{} & \nReviewDateCA{} & \nReviewDateCB{} & \nReviewDateCC{} & \nReviewDateCD{} & \nReviewDateCE{}\\
\nGroupDA{} & \nGroupDC{} & \nGroupDD{} & \nReviewDateDA{} & \nReviewDateDB{} & \nReviewDateDC{} & \nReviewDateDD{} & \nReviewDateDE{}\\
\nGroupEA{} & \nGroupEC{} & \nGroupED{} & \nReviewDateEA{} & \nReviewDateEB{} & \nReviewDateEC{} & \nReviewDateED{} & \nReviewDateEE{}\\
\nGroupFA{} & \nGroupFC{} & \nGroupFD{} & \nReviewDateFA{} & \nReviewDateFB{} & \nReviewDateFC{} & \nReviewDateFD{} & \nReviewDateFE{}\\
\nGroupGA{} & \nGroupGC{} & \nGroupGD{} & \nReviewDateGA{} & \nReviewDateGB{} & \nReviewDateGC{} & \nReviewDateGD{} & \nReviewDateGE{}\\
\nGroupHA{} & \nGroupHC{} & \nGroupHD{} & \nReviewDateHA{} & \nReviewDateHB{} & \nReviewDateHC{} & \nReviewDateHD{} & \nReviewDateHE{}\\
\nGroupIA{} & \nGroupIC{} & \nGroupID{} & \nReviewDateIA{} & \nReviewDateIB{} & \nReviewDateIC{} & \nReviewDateID{} & \nReviewDateIE{}\\
\midrule
All & \nNeed & \nSpare & \nReviewDateJA{} & \nReviewDateJB{} & \nReviewDateJC{} & \nReviewDateJD{} & \nReviewDateJE{}\\
\midrule
Fixed & \nFixedattained & \nFixedslack & \multicolumn{5}{c}{$\nHalf$ to $\nTopLevel$}\\
Draws\post{} & \nRandomattained & \nRandomslack & \multicolumn{5}{c}{$\nHalf,\nFiveEighths,\nThreeQuarters$}\\
\shline
\end{tabular}\end{lrbox}\printtablefit
\end{table}

A history attaining $T$ cannot tell us whether fewer reports would also suffice. To rule out a shorter horizon we need the minimum over a continuum of reports. It suffices to use the grid %
\begin{equation}\label{eq:grid} \mathcal H=\{r,{\nOne}\}\cup\mathcal X,\qquad \mathcal G=\mathcal H\cup\{{\nZero},t\}. \end{equation}
\begin{proposition}[Exact grid interval]\label{r:envelope}
Under Assumptions~\ref{as:space} to~\ref{as:cost}, for each feasible $N$ and one cost $t$, an excess $v$ is compatible with the peaks iff $L_N\le v\le U_N$. Every such $v$ is attained on $\mathcal G$.
\end{proposition}
With a charge on each failure peak, the least price net of charges at one date is the lower convex envelope of the same quantity one date later, and these envelopes have their vertices on the grid. Adding back the mean charge fixed by the peak masses gives a lower bound on every feasible price. A history on $\mathcal G$ certifies that a horizon attains $T$, and a list of charges certifies that it does not. We checked such certificates in exact fractions for all \nHigh{} pairs with at least three levels above cost (Appendix~\ref{app:cases}).

\FloatBarrier
\section{A Test on Recorded Forecasts}\label{sec:archives}

Do the last forecasts in two public samples save as much as their peaks require? We ask whether the empirical law giving equal probability to each case is compatible with calibration given the history, counting every success as a peak at certainty even when all reports on that case were below cost.

\subsection{A Test from Peaks and Last Forecasts}\label{sec:test}

A mean bias or a bin error compares forecasts with outcomes at one date. The bound also uses what happened between dates, since a high forecast before a failure stays in the peak even after the last report has come down. For mean final excess $V$ and peak masses $\mu$ in this sample set %
\begin{equation}\label{eq:gap} D(t)=T - V,\qquad J=\sum_x xv_x . \end{equation} A failure that peaks at $x$ has visited $x$, and under calibration a fraction $\nOne-x$ of the visits to $x$ end in failure, so the expected number of visits is at least $v_x$. They add at least $J$ to the sum of the reports, whose mean is $Nr$.

\begin{corollary}[Necessary tests]\label{cor:test}
Every history under Assumption~\ref{as:cost} satisfies $D(t)\le{\nZero}$, $T\le r({\nOne}-t)$, $J\le Nr$ and $\E P_n=r$ for ${\nOne}\le n\le N$. A violation rules out that law.
\end{corollary}
A positive gap $D(t)$ therefore excludes calibration given the history at any number of reports. A nonpositive gap leaves feasibility at a given horizon open, since a price between $T$ and $H$ in Table~\ref{tab:steps} passes although one report cannot have it.

\subsection{Two Public Samples}

\paragraph{Rain.}
We paired daily totals at \nReviewStationStations{} stations drawn from a regional list in the central and eastern United States with forecasts of at least one millimetre of rain from the European Centre for Medium-Range Weather Forecasts. Every fifth day of \nYear{} gave \nWCases{} cases after missing observations were removed. The nearest grid point supplied ensemble probabilities one to four days ahead, each covering the day from midnight to midnight in universal time, whereas the observations give no time zone. On one dry day they were $\nRainHistCSLevel$, $\nRainHistCLLevel$, $\nWAwitness$ and $\nWAwitness$ in time order. The last forecast coincides with the peak on this day. Neither the daily interval nor the grid location need match the observation.

\paragraph{Manifold.}
Of \nListed{} listings on Manifold, \nEligible{} were binary constant product markets created from January through June \nYear{} with play money or no stated token, a yes or no resolution, at least \nBettors{} distinct bettors and at least \nMinDays{} days to close. From these markets we drew \nMCases{} without replacement and read the market probability at one third and two thirds of the interval from creation to the listed close, which may itself reflect information received after creation. Both reports precede resolution. Each sample uses its event rate as $r$ (Appendix~\ref{app:implementation}).

\subsection{Rain Forecasts Save Too Little}

\suppressfloats[t]
\begin{table}[!t]
\caption{Mean excess $V$ of last forecasts over cost is below the bound $T$ at all costs $t$ for rain and the highest three for Manifold. Values are per case, over \nWCases{} days with $r=\nRainevents/\text{\nWCases}$ and \nMCases{} questions with $r=\nMarketevents/\text{\nMCases}$. A positive $D=T-V$ excludes calibration given the history. Comparisons marked \post{} were chosen after seeing $V$ and $T$.}
\label{tab:costs}
\ordinaryrows
\begin{lrbox}{\printtablebox}\begin{tabular}{@{\extracolsep{\fill}}*{7}{r}@{}}
\shline
& \multicolumn{3}{c}{Rain} & \multicolumn{3}{c}{Manifold}\\
$t$ & $V$ & $T$ & $D$\post{} & $V$ & $T$ & $D$\post{}\\
\midrule
\nCostA{} & $\nWAV{}$ & $\nWAT{}$ & $\nWAgap{}$ & $\nMAV{}$ & $\nMAT{}$ & $\nMAgap{}$ \\
\nCostB{} & $\nWBV{}$ & $\nWBT{}$ & $\nWBgap{}$ & $\nMBV{}$ & $\nMBT{}$ & $\nMBgap{}$ \\
\nCostC{} & $\nWCV{}$ & $\nWCT{}$ & $\nWCgap{}$ & $\nMCV{}$ & $\nMCT{}$ & $\nMCgap{}$ \\
\nCostD{} & $\nWDV{}$ & $\nWDT{}$ & $\nWDgap{}$ & $\nMDV{}$ & $\nMDT{}$ & $\nMDgap{}$ \\
\nCostE{} & $\nWEV{}$ & $\nWET{}$ & $\nWEgap{}$ & $\nMEV{}$ & $\nMET{}$ & $\nMEgap{}$ \\
\shline
\end{tabular}\end{lrbox}\printtablefit
\end{table}

The rain forecasts fall short at all five costs (Table~\ref{tab:costs}), and at $\nHalf$ the mean excess of \nObserved{} per day amounts to about half the \nRequired{} that the peaks require. The requirement comes from \nWAcount{} dry days whose forecasts peaked at $\nWAwitness$, each of which adds $o(\nWAwitness)=\nWEJ$, and together they give $T=\nWAcount\cdot\nWEJ/\text{\nWCases}$. In a calibrated sample law at most one in a hundred cases reaching this level would end dry, which would require more wet days than the \nRainevents{} observed in the entire sample. The bound exceeds even the price of a perfect forecast, $r(\nOne-t)=\nCaprainA$. The outcomes agree with this account. The forecasts on the \nRainAactions{} days with a last report above $\nHalf$ sum to $\nRainAtotal$, yet it rained on only \nRainAwins{} of them, and the buyer would have saved \nActualrainA{} per day instead of the \nObserved{} that the forecasts promise (Lemma~\ref{lem:audit}).

The Manifold gaps suggest a greater dependence on cost, with negative signs at the lowest two costs and positive signs at the highest three. At cost $\nCostC$ the questions give a mean excess of $\nMCV$ against the required $\nMCT$, and only \nMCcount{} failures attain the maximizing level. Two simpler tests from Corollary~\ref{cor:test} agree for both samples. The mean forecast exceeds the event rate at every date, by at least $\nWAGap$ percentage points for rain and $\nMBGap$ for Manifold, and in both the peaks require more visits than the reports allow\post{} (Proposition~\ref{r:data}).

\begin{figure}[!t]
\centering
\figuredescription{Pairs of bars at five costs. For rain all bars point right and shrink as the cost rises, and the bars without eight days are shorter. For Manifold the bars of the whole sample point left at two costs and right at three, and the bars without three questions all point left.}%
\includegraphics[width=234bp]{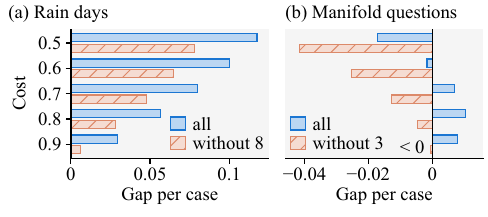}%
\finishdescription
\caption{Only rain retains positive gaps after removal. Bars show $T - V$ per case before (blue) and after (hatched) excluding the \nWAcount{} dry days or \nMCcount{} failed questions with the highest peaks below certainty\post{}. A positive gap rules out calibration given the history.}
\label{fig:remove}
\end{figure}

Since few failures set the bounds, we removed the highest interior failures and recomputed both sides of the comparison\post{}, as deleting a case whose final report still exceeds cost can reduce the excess too. The same \nWAcount{} dry days attain the maximum at every cost\post{}, yet without them every gap for rain is still positive\post{}, because the \nReviewDropRainATail{} remaining dry days that peaked from $\nRainHistCRLevel$ up to but excluding unity require more than the original total excess at every cost. Another \nRainunity{} peaked at unity, which calibration rules out (Lemma~\ref{r:history}). For Manifold, however, deleting the three highest interior failures\post{} makes every gap negative (Figure~\ref{fig:remove}), so the signs at the highest three costs depend on these questions.

\FloatBarrier
\section{Related Work}
\label{sec:relatedR}

\paragraph{The value of one decision.}
Work on information design asks which posterior distributions a signal can induce, and any distribution with the right mean is possible~\citep{persuade}. Comparisons of forecasts by proper scores average over many thresholds~\citep{reid,dominance}, while studies of early warnings ask whether successive forecasts agree~\citep{money}. We price the last forecast for a single decision and ask what the peaks alone imply about that price.

\paragraph{The law of the maximum.}
Classical results bound the maximum of a martingale from its terminal distribution~\citep{dubins,hobson}, and intermediate distributions can tighten the bound~\citep{pathwise,maxmax}. \citet{walk} characterize the joint distribution of the extrema and the final value of a stopped walk. We go the other way, from the distribution of the settled maximum to a bound on the last report and a history that attains it.

\paragraph{Prescribed marginals and the number of dates.}
Martingale transport prices a claim on the path under prescribed marginals~\citep{mass,transport}, by linear programming for discrete distributions and by approximation under relaxed constraints~\citep{numerical,computation}, and sometimes an intermediate distribution has no effect on the price~\citep{sester}. Our constraint is on the maximum and not on any date, which makes the number of dates a part of the answer.

\paragraph{Calibration at a crossing.}
Calibration depends on how cases are grouped~\citep{sharpness,multi}, and given the history it is equivalent to the martingale property through settlement~\citep{sequences}. \citet{blown} correct the tail of an eventual loser's highest win probability for the overshoot of a level. Given the resulting price bound at each level, we ask when a single history attains the largest bound with all peak masses intact and how many reports it needs.

\FloatBarrier
\section{Limitations}\label{sec:limits}

Only the visit test depends on the number of reports, and a nonpositive gap therefore leaves open whether a calibrated history exists at the horizon of a sample. The actions in both samples are those implied by the cost threshold, since neither sample records actual purchases. The market comparison concerns only active questions of sufficient duration because the sample conditions on eventual resolution and excludes thin markets. Wider inference requires a model of dependence and sampling variation, since a storm can cover several sites and markets that appear separate may react to the same news, which may also move the close and both report times.

\FloatBarrier
\section{Conclusion and Discussion}\label{sec:conclusion}

Whenever one calibrated report can produce a finite peak law, Peaklaw attains the bound using one report per distinct interior peak above cost, or one report when there are none. As the bound needs only peaks, last forecasts and outcomes, a forecaster can check past cases without their full histories. The number of reports also matters to a buyer, since under the law in Table~\ref{tab:steps} a fee strictly between $\nStageThree$ and $\nStageTwo$ is covered in expectation by two reports but not necessarily by three. Two reports can already hit both tied levels exactly, yet only a third allows no shortfall after any crossing and no excess without one. Can we read the fewest reports needed from the masses and cost without searching each law separately?

\clearpage
\appendix

\captionsetup[table]{margin=0.6em}
\captionsetup[algorithm]{margin=0.6em}
\renewcommand{\topfraction}{0.8}
\renewcommand{\floatpagefraction}{0.8}

\noindent{\Large\bfseries Appendix}\par\vspace{0.6\baselineskip}
\subsection*{Contents}
\noindent\ref{app:single}\quad Proofs for the Saving and Its Bounds\dotfill\pageref{app:single}\par
\noindent\ref{app:many}\quad The Peaklaw Construction\dotfill\pageref{app:many}\par
\noindent\ref{app:pair}\quad One Revision\dotfill\pageref{app:pair}\par
\noindent\ref{app:cases}\quad Exact First Dates\dotfill\pageref{app:cases}\par
\noindent\ref{app:data}\quad Recorded Peaks and Outcomes\dotfill\pageref{app:data}\par
\noindent\ref{app:implementation}\quad Implementation\dotfill\pageref{app:implementation}\par
\noindent\ref{sec:related}\quad Further Related Work\dotfill\pageref{sec:related}\par

\newcommand{\pE}{\mathbb{E}}
\newcommand{\pP}{\mathbb{P}}
\newcommand{\pI}{\mathbf{{\nWB}}}
\newcommand{\pF}{\mathcal{F}}
\newcommand{\pQ}{\mathbb{Q}}

\FloatBarrier
\section{Proofs for the Saving and Its Bounds}\label{app:single}

We prove the results of Sections~\ref{sec:setting} and~\ref{sec:results} up to the crossing bound. Lemma~\ref{r:history} turns calibration into increments of mean zero, Lemma~\ref{lem:mass} converts the mass of failures at a peak into a weighted mass of forecasts, and Lemma~\ref{lem:stop} carries the means of the outcome and of the last report back to the first crossing.

The sample space in \eqref{eq:space} accounts for all the randomness in a history, and both the coordinates and their finite maxima are Borel measurable even when the reports are dependent. In a constructed history we may draw $Y$ as $\ind_{\{U\le P_N\}}$ using a uniform $U$ on $[{\nZero},{\nOne}]$ independent of the forecast path, and integration over $U$ gives the last equation in \eqref{eq:cal}.

\paragraph{Examples for the assumptions.}
Repeating $r$ on every date and drawing the event at $r$ satisfies Assumptions~\ref{as:space} to~\ref{as:archive} with empty interior support, and $t=r$ meets Assumption~\ref{as:cost}. A certain event violates the interior prior in Assumption~\ref{as:space} and leaves no law conditional on failure. Pooling the last reports as in Proposition~\ref{r:paths} violates Assumption~\ref{as:cal}.

To see how Assumption~\ref{as:archive} can fail, take one uniform report on $[{\nZero},{\nOne}]$ and draw at that probability. Then $r={\nHalf}$ and the interior failure density is ${\nOne}-x$, so a finite list cannot describe it. At $t<r$ the constant prior earns no information gain although its excess is positive, which explains the lower limit in Assumption~\ref{as:cost}. At $t={\nOne}$ the loss vanishes under inaction, even for a constant report.

A peak below unity identifies a failure, but it identifies the highest forecast issued only if the peak exceeds the prior, since all the forecasts may be lower when the peak equals the prior.
Throughout the proofs a history includes Assumptions~\ref{as:space} to~\ref{as:archive}, and the price uses Assumption~\ref{as:cost} except for the stated unit cost boundary. Table~\ref{tab:notation} lists the symbols.

\begin{lemma}[Certainty identifies success]\label{r:history}
Under Assumption~\ref{as:space}, \eqref{eq:cal} is equivalent to the martingale property through $Y$. Either gives $\{M={\nOne}\}=\{Y={\nOne}\}$ up to null sets.
\end{lemma}
\begin{proof}[Proof of Lemma~\ref{r:history}]
For ${\nZero}\le n\le N$ and $B\in\pF_n$ of \eqref{eq:info}, Assumption~\ref{as:cal} gives
\begin{equation}\label{eq:prefix}
 \pE[(P_{n+{\nOne}}-P_n)\pI_B]=
 \pE[(Y-P_n)\pI_B]-\pE[(Y-P_{n+{\nOne}})\pI_B]={\nZero} .
\end{equation} The second term is zero also at settlement. Conversely, fixing $B$ and summing these increment identities from $n$ through $N$ recovers \eqref{eq:cal}. On $\{P_n={\nOne}\}$ the integral of ${\nOne}-Y$ is zero by \eqref{eq:cal}. By the finite union in \eqref{eq:archive}, certainty without success has probability zero.
\end{proof}
\begin{lemma}[Failure mass is a weighted forecast mass]\label{lem:mass}
For any history and bounded Borel $f$ vanishing off $(r,{\nOne})$,
\begin{equation}\label{eq:massid}
 \sum_x f(x)\mu_x=\pE[({\nOne}-P_N)f(M^-)].
\end{equation}\end{lemma}
\begin{proof}
By \eqref{eq:archive}, $f(M)=({\nOne}-Y)f(M^-)$. The maximum $M^-$ is $\pF_N$ measurable by \eqref{eq:info}. Thus \eqref{eq:cal} replaces $Y$ by $P_N$ in expectation and \eqref{eq:atoms} gives the left side.
\end{proof}
Only a last report above cost changes the decision that the buyer would make on the prior, which gives the saving.
\begin{proof}[Proof of Proposition~\ref{r:value}]
The last report is $\pF_N$ measurable by \eqref{eq:info}, so \eqref{eq:cal} gives $\pE[Y\mid P_N]=P_N$. Under Assumption~\ref{as:cost} subtract the risk of acting from that of inaction,
\begin{equation}\label{eq:act}
 ({\nOne}-t)q-t({\nOne}-q)=q-t,\qquad \ell(q)=({\nOne}-t)q-(q-t)_+.
\end{equation} The prior action is no. Using $\pE P_N=r$ by \eqref{eq:cal} in \eqref{eq:act} gives \eqref{eq:value}. Nonnegative excess and loss imply the two bounds. Under Assumption~\ref{as:cost}, ${\nZero}<t<{\nOne}$, so \eqref{eq:loss} vanishes only at the endpoints. By \eqref{eq:cal} these reports force the corresponding outcomes. Conversely $P_N=Y$ gives zero loss. At unit cost, outside Assumption~\ref{as:cost}, inaction always costs zero.
\end{proof}

\begin{table}[!t]
\caption{Notation for the decision. All price quantities are in loss per case. A peak includes the outcome unless the superscript marks its exclusion.}
\label{tab:notation}
\ordinaryrows
\begin{lrbox}{\printtablebox}\begin{tabular}{@{}p{.216\linewidth}p{.45\linewidth}p{.18\linewidth}r@{}}
\toprule
Symbol & Meaning & Space & Definition \\
\midrule
$\Omega$ & Paths of reports with their outcomes & Borel product & \eqref{eq:space} \\
$\prob,\E$ & Joint law and integration under that law & Law, operator & \eqref{eq:space} \\
$r,N,n$ & Prior, horizon and date index & $({\nZero},{\nOne})$, integers & \eqref{eq:space}, \eqref{eq:info} \\
$P_n,Y$ & Report and binary outcome & $[{\nZero},{\nOne}]$, $\{{\nZero},{\nOne}\}$ & \eqref{eq:space}, \eqref{eq:info} \\
$\mathcal F_n$ & Information at the prefix & Sigma algebra & \eqref{eq:info} \\
$M^-,M$ & Maximum before and after settlement & $[r,{\nOne}]$ & \eqref{eq:archive} \\
$\mathcal X,p_i$ & All interior levels in increasing order & Finite in $(r,{\nOne})$ & \eqref{eq:atoms} \\
$m$ & Number of interior levels & Nonnegative integer & \eqref{eq:atoms} \\
$\mu,\mu_x$ & Interior measure and its mass at $x$ & Subprobability & \eqref{eq:atoms} \\
$t,\ell(q),a_+$ & Act for $q>t$, risk at $q$ and positive part & $r\le t<\nOne$, reals & Assumption~\ref{as:cost} \\
$V$ & Mean excess and, under calibration, price & $[{\nZero},{\nOne}]$ & \eqref{eq:value} \\
$\mathcal P_N,L_N,U_N$ & Feasible laws and price endpoints & Laws, scalars & \eqref{eq:prices} \\
$v_x,R,S$ & Report mass $\mu_x/(\nOne-x)$, residual mass and first moment & Real scalars & \eqref{eq:resid} \\
$k,x_i,w_i,W_i$ & Above cost only, count, level, mass and inclusive tail & Integer, shares & \eqref{eq:odds} \\
$o(x),o_i,H,T$ & Transformed level, its value at $x_i$, weighted sum and largest tail product & Real scalars & \eqref{eq:odds} \\
$\tau_i,A_i$ & First crossing and its event & Time or infinity, event & \eqref{eq:hit} \\
$g$ & Number of levels tying at the maximum & Integer & \eqref{eq:ties} \\
\bottomrule
\end{tabular}\end{lrbox}\printtablefit
\end{table}
\paragraph{Tightness.}
Under Assumption~\ref{as:cost}, the constant prior and immediate revelation share the same settled peaks. By \eqref{eq:act} their savings are zero and $r({\nOne}-t)$, respectively. These examples also attain the two ends of \eqref{eq:single} with empty support. Neither bound of Proposition~\ref{r:value} can therefore be improved.

\subsection{Feasible Prices}

We optimize over all report laws consistent with the finite peak distribution. Both endpoints are attained in this class. In fact the first report must have an atom. Above the prior it can take only listed peaks or unity by the nonincrease argument of Lemma~\ref{lem:record}, and if it never exceeds the prior its mean forces it to be constant.

\begin{proof}[Proof of Lemma~\ref{r:compact}]
Use the compact product \eqref{eq:space}. To see sequential compactness, partition each forecast coordinate into nested dyadic cells, closing only the final right edge, and keep the outcomes separate. From any sequence of laws select a subsequence on which every cell mass converges, by diagonal selection across these finite partitions. Since the limiting masses of the children sum to that of their parent, we can divide the unit interval into nested subintervals of these lengths. A uniform point outside the countable endpoints picks a branch whose lower corners converge coordinatewise to a measurable random vector with law $\pP$. For continuous $f$ on $\Omega$ at depth $d$, put
\begin{equation}\label{eq:limits} \omega_f(u)=\sup_{\|v-w\|_\infty\le u}|f(v)-f(w)|,\qquad \limsup_j|\pE_j f-\pE_{\pP} f|\le {\nTwo}\omega_f({\nTwo}^{-d}). \end{equation} Indeed each cell and its closure give error at most $\omega_f({\nTwo}^{-d})$ from its corner. The finite corner sums converge along the selected subsequence, and uniform continuity makes the right side vanish as the partitions become finer.

The increment tests \eqref{eq:prefix} against continuous prefix functions pass to the limit by \eqref{eq:limits}. For each date define a signed measure on the prefix space by integrating the increment over each prefix event. For any closed set $K$ the functions $\max({\nZero},{\nOne}-j\,\mathrm{dist}(\cdot,K))$ decrease to its indicator. Their products with the increment have absolute value at most one. Bounded convergence therefore gives zero signed mass on $K$. The sets of zero signed mass include the whole space and are closed under complements and countable disjoint unions.
For completeness, in the smallest class with these two closure properties containing the closed sets, fix a closed set $K$. Members whose intersection with $K$ still belongs to the class have the same closure properties and include every closed set. Hence they exhaust the class. Repeat with an arbitrary member in place of $K$. The class is closed under intersections, hence under countable unions by disjoint decomposition. It therefore contains the Borel sets. This gives Assumption~\ref{as:cal} by Lemma~\ref{r:history}.

The same continuous tests on \eqref{eq:archive} preserve the peak law, even for a convergent sequence of prescribed laws at fixed $r,N$. The payoff in \eqref{eq:value} is bounded and continuous. Thus extremizing sequences have feasible limits. Mixtures preserve \eqref{eq:prefix} and the peak probabilities by linearity, and interpolate all prices. Repeating the last report preserves \eqref{eq:cal}, \eqref{eq:archive} and \eqref{eq:value}.
\end{proof}

With one report a losing peak fixes the mass at the corresponding forecast only if the peak lies strictly between $r$ and unity, in which case we divide the peak mass by the conditional failure rate to obtain the forecast mass. A losing peak at $r$, however, can come from any report at or below $r$; revelation and the constant prior give the same losing peak, though only the constant prior reports $r$.
We use the residuals in \eqref{eq:resid} and the two candidate values in \eqref{eq:single}, and the elementary identities are
\begin{equation}\label{eq:allocate}
 R-S={\nOne}-r-\sum_x\mu_x,\qquad rR-S=\sum_x(x-r)v_x.
\end{equation}

\begin{proof}[Proof of Proposition~\ref{r:single}]
Equation~\eqref{eq:massid} at one date fixes the mass \(v_x\) and rules out the
whole unlisted part of \((r,{\nWB})\) by strict positivity of \({\nWB}-P_{\nWB}\) there.
The remaining law must contribute \(S\ge{\nWA}\) to the mean. Conversely, by \eqref{eq:allocate},
\(R-S\) is the prior atom and \(rR-S=\sum_x(x-r)v_x\ge{\nWA}\).
If any interior mass exists this last inequality is strict, so \(S\ge{\nWA}\)
implies \(R>{\nWA}\). Otherwise \(R={\nWB}\).
Place \(R\) at \(S/R\le r\), or place \(S\) at unity and \(R-S\) at zero.
Draw the outcome with probability equal to the report.
By \eqref{eq:odds} the interior masses contribute \(H\). The remaining law can contribute
only through unity, whose mass is between zero and \(S\).
The two choices attain these extremes. For $N\ge{\nTwo}$, append $Y$ to any feasible shorter history at date $N-{\nOne}$ as its new report at date $N$. Assumption~\ref{as:cal} and the maximum in \eqref{eq:archive} persist. Conversely, at full saving take a maximizer by Lemma~\ref{r:compact}. Proposition~\ref{r:value} forces $P_N=Y$ almost surely. Deleting this report preserves \eqref{eq:cal} on every earlier prefix and leaves \eqref{eq:archive} unchanged.
\end{proof}

\subsection{The First Crossing}\label{app:test}

Acting at the first crossing can cost more than acting on the last report in two ways, because the last report can correct a decision on either side of the threshold, and a jump past the level adds a third loss. To separate the three losses in \eqref{eq:excess} we need the means of the outcome and of the last report on the crossing event.
\begin{lemma}[The crossing preserves both means]\label{lem:stop}
For every history and ${\nOne}\le i\le k$, take $A=A_i$ and $\tau=\tau_i$ from \eqref{eq:hit}. For $X=Y$ or $P_N$,
\begin{equation}\label{eq:stop}
 \pE[X\pI_A]=\sum_{n={\nOne}}^N\pE[P_n\pI_{\{\tau=n\}}]=\pE[P_\tau\pI_A].
\end{equation}\end{lemma}
\begin{proof}
Each event $\{\tau=n\}$ is the intersection of earlier misses with $P_n\ge x_i$, hence belongs to \eqref{eq:info}. On this event \eqref{eq:cal} permits the first substitution for $Y$ and conditioning twice permits it for $P_N$. The events partition $A$ by \eqref{eq:hit}.
\end{proof}
\begin{proof}[Proof of Lemma~\ref{lem:bound}]
The bound and its equality conditions follow from the identities
\begin{equation}\label{eq:split}
\begin{aligned}
 W_i&=\pE[({\nWB}-P_\tau)\pI_A]\le({\nWB}-x_i)\pP(A),\\
 V-o_iW_i
 &=\pE[(t-P_N)_+\pI_A]+\pE[(P_N-t)_+\pI_{A^c}]\\
 &\quad+\frac{{\nWB}-t}{{\nWB}-x_i}\pE[(P_\tau-x_i)\pI_A].
\end{aligned}
\end{equation}

By Lemma~\ref{r:history} failures in \(A\) have precisely the interior peaks at or above \(x_i\),
apart from the null event of failure at unity. On each prefix event
\(\{\tau=n\}\) use \eqref{eq:stop} to replace \(Y\) or \(P_N\) in the integral by \(P_n\).
Summing gives the first line and
\(\pE[(P_N-t)\pI_A]=({\nWB}-t)\pP(A)-W_i\).
By \eqref{eq:act} split the positive part on \(A\) into this signed integral and the negative
part. Subtract \(o_iW_i\) and use \({\nWB}+o_i=({\nWB}-t)/({\nWB}-x_i)\).
Each term of \eqref{eq:split} vanishes exactly under its stated path condition, since a nonnegative variable has zero integral iff it vanishes almost surely. For $k={\nZero}$ use \eqref{eq:value}, with equality iff $P_N\le t$ almost surely.
\end{proof}

\paragraph{Tightness of first passage.}
Both products in Proposition~\ref{r:paths} equal its price, since exact entry makes \eqref{eq:cross} an equality there and each term in \eqref{eq:split} vanishes. The pooled reports show why calibration at the last value alone cannot replace Assumption~\ref{as:cal}.

\paragraph{The role of finite support.}\label{ex:continuum}
Drop only Assumption~\ref{as:archive}'s restriction to finite support. At $r=t=\nHalf$ take $a=\nThreeQuarters$, $b=\nPathCB$ and $c=\nRatioConstant$. Let the interior failure measure $\mu$ have inclusive tail $W(x)=c$ for $r<x<a$, $W(x)=c/o(x)$ for $a\le x\le b$ and zero above $b$. The tail decreases continuously from $c$ to $c/\nTwo$ on the closed interval and has an atom of mass $\nTopAtom$ at $b$.

Assigning report mass $\mu(dx)/(\nOne-x)$ to $x$ on $[a,b]$ uses at most $c/(\nOne-b)$ of the probability and at most $bc/(\nOne-b)<r$ of the mean. Since every assigned value exceeds $r$, the residual mean lies in $[\nZero,r]$ and a constant report there completes the distribution. Drawing the outcome at the report restores the failure measure and puts mass $r$ at certainty.

Every level in $[a,b]$ maximizes $o(x)W(x)$ at $c$, and \eqref{eq:split} applies at each fixed level because \eqref{eq:stop} sums only over dates. For any choice of $N+\nOne$ distinct levels in that interval, equality would require exact first hits at each chosen level on failures peaking at $b$, apart from a finite union of null sets. This event has probability $\nTopAtom$, yet only $N$ reports are available, so every finite history has $V>c$.

\subsection{Three Paths and a Pooled Forecast}

Calibration by current value alone puts no lower limit on the saving, which is why Assumption~\ref{as:cal} conditions on the whole history. Section~\ref{sec:setting} replaces the last reports of three paths by $\nHalf$. The replacement keeps calibration by current value and removes calibration given the history.
\begin{proposition}[Pooling destroys history calibration]\label{r:paths}
Take \(r=t={\nWB}/{\nWC}\). The paths
\(({\nWB}/{\nWD},{\nWB}/{\nWD}),({\nWD}/{\nWE},{\nWB}/{\nWC}),({\nWD}/{\nWE},{\nWF}/{\nWG})\) with masses \({\nWD}/{\nWF},{\nWB}/{\nWBA},{\nWD}/{\nWBA}\)
and a Bernoulli draw at the last probability give \(V=T={\nWB}/{\nWBA}\).
Replacing every last report by \({\nWB}/{\nWC}\) while retaining the outcomes
keeps calibration by current value alone and gives \(V={\nWA}<T\).
\end{proposition}

Pooling the last forecasts at the prior changes the peak on the rising branch only on failure, when the maximum drops to the first report. For a path of reports, the two joint masses are its weight times the last probability and its complement by \eqref{eq:cal}, so the two sum to the path weight in each row of Table~\ref{tab:branches}.
\begin{proof}[Proof of Proposition~\ref{r:paths}]
Weight the first reports by these row sums. The resulting mean is \({\nWB}/{\nWF}+{\nWD}/{\nWBA}={\nWB}/{\nWC}\).
The high group has conditional mean
\(({\nWB}/{\nWCA}+{\nWB}/{\nWE})/({\nWC}/{\nWF})={\nWD}/{\nWE}\). There is no change at the lower entry, which therefore keeps its conditional mean.

By \eqref{eq:archive} both high paths cross \({\nWD}/{\nWE}\). On failure the falling path peaks there and the rising path peaks at \({\nWF}/{\nWG}\). Each contributes \({\nWB}/{\nWCA}\) to the tail at \({\nWD}/{\nWE}\).
By \eqref{eq:odds} the tail times \(o({\nWD}/{\nWE})={\nWB}\) is \({\nWB}/{\nWBA}\). The product at \({\nWF}/{\nWG}\) is \({\nWC}({\nWB}/{\nWCA})={\nWB}/{\nWBA}\) as well.
In \eqref{eq:value} only the rise contributes \(({\nWD}/{\nWBA})({\nWF}/{\nWG}-{\nWB}/{\nWC})={\nWB}/{\nWBA}\).
The replacement preserves both first group rates and the overall rate.
After pooling, every failure in the high group peaks at \({\nWD}/{\nWE}\), but the last
report is now at cost. Its conditional success rate in the high group
remains \({\nWD}/{\nWE}\), which violates Assumption~\ref{as:cal}.
\end{proof}
\suppressfloats[t]
\begin{table}[!t]
\caption{Only the path that rises saves anything when the buyer acts above cost on the last report. At prior and cost $\nHalf$, Success and Failure split the mass of each path by outcome. The failure peak includes the prior, and Saving gives the unconditional contribution in loss per case.}
\label{tab:branches}
\fractionrows
\begin{lrbox}{\printtablebox}\begin{tabular}{*{7}{x{59}}}
\shline
First & Last & Mass & Success & Failure & Failure peak & Saving \\
\shline
${\nWBND}$ & ${\nWBND}$ & ${\nWDNF}$ & ${\nWBNF}$ & ${\nWCNF}$ & ${\nWBNC}$ & ${\nWA}$ \\
${\nWDNE}$ & ${\nWBNC}$ & ${\nWBNBA}$ & ${\nWBNCA}$ & ${\nWBNCA}$ & ${\nWDNE}$ & ${\nWA}$ \\
${\nWDNE}$ & ${\nWFNG}$ & ${\nWDNBA}$ & ${\nWBNE}$ & ${\nWBNCA}$ & ${\nWFNG}$ & ${\nWBNBA}$ \\
\shline
\end{tabular}\end{lrbox}\printtablefit
\end{table}

\subsection{The Necessary Tests}

Corollary~\ref{cor:test} combines first passage with the value of perfect information, the number of visits and the means of the reports,
\begin{equation}\label{eq:visits} D(t)\le{\nZero},\qquad T\le r({\nOne}-t),\qquad J\le Nr,\qquad \pE P_n=r\quad({\nOne}\le n\le N). \end{equation} The third inequality counts visits. A case has a single peak but can visit its level on several dates, and counting every visit therefore gives an upper bound on the failures that peak there.

\begin{proof}[Proof of Corollary~\ref{cor:test}]
Use Lemma~\ref{lem:bound} and Proposition~\ref{r:value} for the first two
claims. Assumption~\ref{as:cal} gives each mean. A failure at an interior peak $x$ includes at least one visit by \eqref{eq:archive}. Thus
\begin{equation}\label{eq:visitproof} \mu_x\le\sum_{n={\nOne}}^N\pE[({\nOne}-Y)\pI_{\{P_n=x\}}] =({\nOne}-x)\sum_{n={\nOne}}^N\pP(P_n=x). \end{equation} The equality follows by conditioning on \eqref{eq:info} at each date using \eqref{eq:cal}. Multiply by $x/({\nOne}-x)$ and sum over $\mathcal X$. At each date the disjoint atoms contribute at most $\pE P_n$ by nonnegativity. This gives \eqref{eq:visits}. Dividing both sides of \eqref{eq:visitproof} by $\nOne-r$ gives the same comparison conditional on failure, with $\nu_x=\mu_x/(\nOne-r)$ as in Appendix~\ref{app:many}.
\end{proof}

\paragraph{Tightness of the other tests.}
For the empty interior, a constant report gives $D(t)={\nZero}$. A single report at $x>t$ with probability $r/x$ and zero otherwise has $J=r$ by \eqref{eq:resid}, attaining the visit budget for one date. Its product $r(x-t)/x$ approaches the ceiling in \eqref{eq:visits} only in the limit as $x$ tends to unity. For a failure of sufficiency, take the explicit two level example in Corollary~\ref{r:two}. Its excesses pass the crossing test by Lemma~\ref{lem:bound}. Proposition~\ref{r:single} excludes a one date law with those peaks.

\FloatBarrier
\section{The Peaklaw Construction}\label{app:many}

Theorem~\ref{thm:many} rests on three lemmas. Lemma~\ref{r:change} shows that a martingale on the failures alone determines a calibrated history, Lemma~\ref{lem:insert} inserts one level at a time and keeps all higher peaks, and Lemma~\ref{lem:rescue} restores the prior. We then show that ties and nearby laws can need every date.

\suppressfloats[t]
\begin{table}[!t]
\caption{Notation for the construction and the two date bounds. In the insertion $G,E,\nu$ use the law given failure. The entries $b_{ia}$ condition on a column. The weights $\lambda_{ij}$ and $s_a$ refer to the original population.}
\label{tab:transform}
\ordinaryrows
\begin{lrbox}{\printtablebox}\begin{tabular}{@{}p{.216\linewidth}p{.45\linewidth}p{.18\linewidth}r@{}}
\toprule
Symbol & Meaning & Space & Definition \\
\midrule
$\pQ,Z_n,z_{\nZero}$ & Law on failures, transformed report and start & Law, $[-t,\infty)$ & \eqref{eq:lift} \\
$D_n$ & Factor that changes the path law & Positive real & \eqref{eq:lift} \\
$\nu_x,G_i,J_i$ & Mass $\mu_x/(\nOne-r)$ on failures, remaining mass and largest product & Nonnegative & \eqref{eq:pool} \\
$G,E,o,\nu$ & Old mass and entry integral, new level and mass & Nonnegative & \eqref{eq:insert} \\
$B,c,\gamma,\zeta$ & Available rise, matched rise, fraction and fall destination & Nonnegative & \eqref{eq:insert} \\
$\nu_*,A$ & Prior mass on failures and other entry integral & Share, real & \eqref{eq:rescue} \\
$\rho_{ij},\lambda_{ij}$ & Required fall per rise and mass on the rise & Nonnegative & \eqref{eq:capacity} \\
$F$ & Pairing value & Nonnegative & \eqref{eq:pair} \\
$y_i$ & Dual price for the reduction & Nonnegative & \eqref{eq:pairdual} \\
$z_i$ & Retained fraction & $[{\nZero},{\nOne}]$ & \eqref{eq:paircharge} \\
$p,q,p_a$ & $p=P_{\nOne}$, $q=P_{\nTwo}$, start $p_a=p$ in column $a=(p;u)$ & $[{\nZero},{\nOne}]$ & \eqref{eq:columns} \\
$d_a,b_{ia}$ & Column loss and failure share & Nonnegative & \eqref{eq:columncost} \\
$s_a,C$ & Mixing weight and least loss & Nonnegative & \eqref{eq:cover} \\
$\pi_i,\alpha,\beta$ & Mass, mean and normalization charges & Real scalars & \eqref{eq:dual} \\
$\psi(p),\theta(p)$ & Charge and slope functions on reports & $[{\nZero},{\nOne}]\to\mathbb R$ & \eqref{eq:slope} \\
$d(x,y)$ & First moment saved per rise & Positive & \eqref{eq:replace} \\
$L,b$ & Rise loss per unit and optimal rise weight & Nonnegative & \eqref{eq:two} \\
$\delta,W_*,x_*$ & Spacing, highest tied tail and its level & Positive reals & \eqref{eq:spacing} \\
\bottomrule
\end{tabular}\end{lrbox}\printtablefit
\end{table}
The construction uses the law conditional on failure, while the shares in \eqref{eq:columncost} are conditional on a column, and only \eqref{eq:cover} weights them by that column's share of the mixture. A law built on failures alone can supply the entire history if its first mean is right. Table~\ref{tab:transform} lists the symbols of this part and the next.
\begin{lemma}[Weighting restores the event law]\label{r:change}
Under Assumptions~\ref{as:space} and~\ref{as:cost}, take a finite tree martingale $Z$ under $\pQ$ on its leaves with all subsets measurable, its prefix filtration and $Z_n\ge-t$. Require $Z_{\nZero}=o(r)$. For ${\nZero}\le n\le N$ put
\begin{equation}\label{eq:lift}
 Z_{\nZero}=z_{\nZero}=o(r),\quad P_n=\frac{Z_n+t}{{\nOne}+Z_n},\quad D_n=\frac{({\nOne}-r)({\nOne}+Z_n)}{{\nOne}-t}.
\end{equation} Weight paths by $D_N$ and draw $Y$ at $P_N$. Then \eqref{eq:cal} holds, the forecast paths given failure have law $\pQ$ under this transformation and $V=({\nOne}-r)\pE_{\pQ}(Z_N)_+$.
\end{lemma}
\begin{proof}[Proof of Lemma~\ref{r:change}]
By \eqref{eq:odds} and \eqref{eq:lift} the inverse of \(o\) is increasing and maps this range to \([{\nWA},{\nWB})\).
The two processes \(D_n\) and \(D_nP_n=({\nWB}-r)(Z_n+t)/({\nWB}-t)\) are affine in
\(Z_n\), hence martingales starting at unity and \(r\).
The weights are positive and sum to one in expectation.
On each positive prefix in \eqref{eq:info}, the inverse identifies the same prefix of $Z$. Thus the new conditional mean of \(P_{n+{\nWB}}\) is
\(D_nP_n/D_n\) by conditioning both weighted sums.
The final draw of \eqref{eq:cal} closes the martingale. Since \(D_N({\nWB}-P_N)={\nWB}-r\), failures
have exactly the stipulated conditional law. In \eqref{eq:value} multiplying the excess by
\(D_N\) gives the price identity.
\end{proof}

\paragraph{Transition probabilities.}
At a node $z$ with child probabilities $q(z'|z)$ on the given prefix, set
\begin{equation}\label{eq:node} \widetilde q(z'|z)=q(z'|z)\frac{{\nOne}+z'}{{\nOne}+z},\quad \sum_{z'}\widetilde q(z'|z)={\nOne},\quad \sum_{z'}\widetilde q(z'|z)\frac{z'+t}{{\nOne}+z'}=\frac{z+t}{{\nOne}+z}. \end{equation} Both sums use the old mean $z$ and \eqref{eq:lift}. The notation suppresses the earlier prefix.
The product along a path telescopes to \(({\nWB}+Z_N)/({\nWB}+z_{\nWA})=D_N\).
Its product with the last failure probability is constant at \({\nWB}-r\).
With the excess the product is instead \(({\nWB}-r)(Z_N)_+\).
This verifies the construction node by node.

\subsection{Proof of Theorem~\ref{thm:many}}

At each new level we can use the same continuations to offset a further fall. Each new low entry can either absorb the entire rise of the higher paths or spend its own mass on a fall to zero in the transformed coordinates.

For $x\in\mathcal X$ use failure probabilities
\begin{equation}\label{eq:pool}
 \nu_x=\frac{\mu_x}{{\nOne}-r},\qquad G_i=\sum_{j\ge i}\nu_{x_j},\qquad
 J_i=\max_{j\ge i}o_j G_j,\qquad G_{k+{\nOne}}=J_{k+{\nOne}}={\nZero}.
\end{equation}
\begin{lemma}[Insertion preserves all higher maxima]\label{lem:insert}
Given the data of Assumptions~\ref{as:space}, \ref{as:archive} and~\ref{as:cost}, for each ${\nOne}\le i\le k$ there are nonnegative paths of length $k-i+{\nOne}$ with total mass $G_i$, first values at least $o_i$, and maximum masses $\nu_{x_j}$ at $o_j$ for all $j\ge i$. They satisfy the martingale equations after entry and their entry integral is $J_i$.
\end{lemma}
\begin{proof}
For $i=k$, put the mass at $o_k$ by \eqref{eq:pool}. For the induction step let $G=G_{i+{\nOne}}$, $E=J_{i+{\nOne}}$, $o=o_i$ and $\nu=\nu_{x_i}$. The higher first values exceed $o$ by \eqref{eq:odds}, so put
\begin{equation}\label{eq:insert}
 B=E-oG>{\nZero},\qquad c=\min\{B,\nu o\},\qquad \gamma=c/B,\qquad \zeta=o-c/\nu .
\end{equation} Prepend $o$ to fraction $\gamma$ of each path and its own entry to the rest. Add mass $\nu$ starting at $o$ and then staying at $\zeta\in[{\nZero},o)$. By \eqref{eq:insert} the rise from $o$ integrates to $\gamma B=c=\nu(o-\zeta)$ and the other starts repeat. The new fall is distinguished by its second value. On each old prefix the split multiplies all continuations by the same fraction, independent of their future. Hence the equations \eqref{eq:prefix} for the transformed reports after entry persist even when entries coincide. No old maximum changes. The new paths peak at $o$. The first and last integrals agree by those mean equations and equal
\begin{equation}\label{eq:groups}
 E+\nu o-c=\max\{E,o(G+\nu)\}=J_i
\end{equation} by \eqref{eq:insert} and \eqref{eq:pool}.
\end{proof}

\begin{lemma}[The remaining path restores the prior]\label{lem:rescue}
Given the data of Assumptions~\ref{as:space}, \ref{as:archive} and~\ref{as:cost} with $({\nOne}-t)S + H\ge T$ and $k>{\nZero}$, the paths of Lemma~\ref{lem:insert} for $i={\nOne}$ extend to a probability law satisfying Lemma~\ref{r:change} with no further positive terminal contribution.
\end{lemma}
\begin{proof}
After adding constant paths of mass $\nu_x$ at $o(x)$ for $r<x\le t$, the remaining mass is $\nu_*=(R-S)/({\nOne}-r)\ge{\nZero}$ by \eqref{eq:archive} and \eqref{eq:resid}. Since \eqref{eq:groups} replaces $H$ by $T$ in the entry integral $A$, we obtain from \eqref{eq:odds}, \eqref{eq:resid} and \eqref{eq:lift}
\begin{equation}\label{eq:rescue}
 \begin{aligned}
 ({\nOne}-r)A&=\sum_x\mu_xo(x)-H + T=r-S-t({\nOne}-R)-H + T\\
 &=({\nOne}-r)(z_{\nZero}+t\nu_*)-[({\nOne}-t)S + H - T].
 \end{aligned}
\end{equation} Every assigned entry exceeds $z_{\nZero}$, so $\nu_*={\nZero}$ would give $A>z_{\nZero}$ in contradiction to \eqref{eq:rescue}. To restore the first mean, let the remaining path stay at $(z_{\nZero}-A)/\nu_*$. This value is at least $-t$ by \eqref{eq:rescue} and at most $z_{\nZero}$ because the other entries exceed $z_{\nZero}$. Its maximum including the prior is therefore $z_{\nZero}$, and all the added paths end at or below zero by Assumption~\ref{as:cost}.
\end{proof}

\begin{proof}[Proof of Theorem~\ref{thm:many}]
Because $H\ge T$ by \eqref{eq:odds}, $S\ge{\nZero}$ suffices for the hypothesis even though a surplus $H - T$ can offset a negative $S$. For $k={\nZero}$ it reduces to $S\ge{\nZero}$, so repeat the lower construction of Proposition~\ref{r:single}. Otherwise apply Lemmas~\ref{lem:insert} and~\ref{lem:rescue} at $i={\nOne}$. They give a finite tree with first mean $z_{\nZero}$ and all values at least $-t$. The increasing inverse in \eqref{eq:lift} and Lemma~\ref{r:change} give failure masses $({\nOne}-r)\nu_x=\mu_x$ and price $({\nOne}-r)J_{\nOne}=T$ by \eqref{eq:pool}. Lemma~\ref{r:history} accounts for unity. Repeat the last report by Lemma~\ref{r:compact} for $N>k$. Lemma~\ref{lem:bound} excludes any smaller price.
\end{proof}

For the levels in Table~\ref{tab:steps} we proceed from the largest down, adding each new weight to the mass above it (Table~\ref{tab:build}). Then \eqref{eq:rescue} gives $\nu_*={\nStrikeF}$ and constant entry $-{\nGroupDA}/{\nSupportBAIndex}$, and Lemma~\ref{r:change} gives mass ${\nLongCA}$ at report ${\nProofFirst}$. In Figure~\ref{fig:ties} the construction visits every tie in order.

\begin{table}[!t]
\caption{The integral $E$ of the first transformed report given failure stays at ${\nWDNDC}$ while the levels of Table~\ref{tab:steps} enter, so the price $(\nOne-r)E$ stays at $\nStageThree$ at $r=t=\nHalf$. From $G=E=\nZero$, at level $o=(x-t)/(\nOne-x)$ with mass $\nu$ set $B=E-oG$ and $c=\min\{B,\nu o\}$, then add $\nu o-c$ to $E$ and $\nu$ to $G$.}
\label{tab:build}
\fractionrows
\begin{lrbox}{\printtablebox}\begin{tabular}{*{6}{x{70}}}
\shline
Peak & Mass $\nu$ & Old $E$ & Rise $B$ & Used $c$ & New $E$ \\
\shline
${\nWHNI}$ & ${\nWBNDC}$ & ${\nWA}$ & ${\nWA}$ & ${\nWA}$ & ${\nWDNDC}$ \\
${\nWDNE}$ & ${\nWBNBG}$ & ${\nWDNDC}$ & ${\nWBNBG}$ & ${\nWBNBG}$ & ${\nWDNDC}$ \\
${\nWFNI}$ & ${\nWDNDC}$ & ${\nWDNDC}$ & ${\nWBNBG}$ & ${\nWBNDC}$ & ${\nWDNDC}$ \\
\shline
\end{tabular}\end{lrbox}\printtablefit
\end{table}

\subsection{Proof of Theorem~\ref{thm:count}}

At equality almost every path that reaches the highest tied level must hit each
lower tie on a date of its own. Use \eqref{eq:tied} and $W_{k+{\nOne}}={\nZero}$. Set $w_j=W_j-W_{j+{\nOne}}$ and put the balance of failure mass at the prior. Each of the four levels in Figure~\ref{fig:ties} follows \eqref{eq:tied}, and every maximizing level has positive failure mass.
\begin{proof}[Proof of Theorem~\ref{thm:count}]
A minimizing history exists by Lemma~\ref{r:compact}. At equality the simultaneous
first hit requirements of Lemma~\ref{lem:bound} hold outside a finite union
of null sets. The highest tied level has positive failure tail. On that
event the first passages must be strictly ordered, which needs \(g\) dates.
In the example the weights are positive and total \(c/{\nWC}<{\nWB}/{\nWC}\).
By \eqref{eq:tied}, \(o_j=j\) and \(x_j/({\nWB}-x_j)={\nWC}j+{\nWB}\).
Summing tails in \eqref{eq:resid} gives
\(S={\nWB}/{\nWC}-{\nWC}\sum_jW_j-W_{\nWB}={\nWB}/{\nWC}-c\sum_j{\nWB}/j-c/{\nWC}=c/{\nWC}\).
All products tie. Apply Theorem~\ref{thm:many} and the strict inequality.
\end{proof}

\paragraph{A quantitative gap.}
For $N<g$ let $x_*$ be the highest tied level, $W_*$ its failure tail and $\delta$ the smallest distance between distinct tied levels. Write $A_*$ for its crossing event in \eqref{eq:hit}. On $A_*$ group the $g$ ties by their first crossing dates. There are at most $N$ groups. In a group of size $m$ the report reaches at least the highest newly crossed level, so the other $m-{\nOne}$ crossings each overshoot by at least $\delta$. At least $g-N$ crossings pay this cost. The coefficients in \eqref{eq:split} are at least unity. Summing that identity and applying \eqref{eq:cross} gives
\begin{equation}\label{eq:spacing}
 g(V-T)\ge(g-N)\delta\prob(A_*)\ge (g-N)\delta W_* /({\nOne}-x_*)>{\nZero}.
\end{equation}

In Figure~\ref{fig:ties} the smallest spacing is ${\nWB}/{\nWEA}$ and the highest failure tail is ${\nWD}/{\nWBEI}$, and when there are fewer dates, their product bounds the sum of the four gaps from below. We use the same spacing argument for the perturbation below.

\paragraph{Tightness of the horizon.}
For the tied family in \eqref{eq:tied}, the least number of dates required equals the number guaranteed to suffice. Although the spacing argument gives a positive gap, we know of no matching general expression for the gap in terms of spacing alone.
\subsection{Proof of Proposition~\ref{prop:perturb}}

Breaking a tie need not buy even one earlier date. A small transfer changes only the product at the first peak, and any path reaching the last level in fewer than $k$ dates still crosses two levels together. The cost of skipping a level can exceed the advantage of the first product over the others.

\begin{proof}[Proof of Proposition~\ref{prop:perturb}]
In \eqref{eq:tied} move \(\varepsilon\) of the prior mass \(({\nWB}-c)/{\nWC}\) to the lowest interior peak. Since \(x_{\nWB}={\nWD}/{\nWE}\), \(S\) decreases by
\({\nWD}\varepsilon\). By \eqref{eq:odds} only \(W_{\nWB}\) increases, so the bound becomes \(c/{\nWC}+\varepsilon\).
If equality persisted for arbitrarily small shifts, take a sequence tending
to zero and minimizing laws at \(k-{\nWB}\) dates. Weak compactness gives a
subsequence converging to a calibrated law for the original peak law by
the continuous tests in the proof of Lemma~\ref{r:compact}. The continuous payoff gives price \(c/{\nWC}\), contrary
to Theorem~\ref{thm:count}.
\end{proof}

\paragraph{A bound on the shift.}
Sum the crossing identities over all \(k\) levels of the shifted
example at horizon \(k-{\nWB}\). The last tail stays \(c/({\nWC}k)\).
The spacing argument still forces total overshoot at least
\(\delta c/({\nWC}k)\). The first product exceeds the others by \(\varepsilon\),
so
\begin{equation}\label{eq:shift} k(V-T)+(k-{\nWB})\varepsilon\ge\delta c/({\nWC}k). \end{equation} It suffices to take \({\nWA}<\varepsilon<\min\{({\nWB}-c)/{\nWC},c/{\nWG},
\delta c/({\nWC}k(k-{\nWB}))\}\).
This gives strict separation without an attainment argument.

\FloatBarrier
\section{One Revision}\label{app:pair}

Both ends of the price interval can be computed after one revision because few paths are possible. Lemma~\ref{r:support} shows that every rise lands on a listed peak. Lemma~\ref{lem:dual} then gives the prices that certify the lower end, and Lemmas~\ref{lem:compress} and~\ref{lem:save} reduce the upper end to a finite list of moves.

The conditional mean rules out a hidden collection of first reports above
the prior, even when individual reports have zero probability.
\begin{lemma}[Every interior rise is listed]\label{r:support}
For any history under Assumptions~\ref{as:space} to~\ref{as:archive} with \(N={\nWC}\), let \(p=P_{\nWB},q=P_{\nWC}\), and let \(p_{\nWB}<\cdots<p_m\) be all interior
peaks. Almost surely \(p\in(r,{\nWB})\) implies \(p=p_i\) for some \(i\).
Every \(q\in(\max(r,p),{\nWB})\) is also listed almost surely.
\end{lemma}
\begin{proof}[Proof of Lemma~\ref{r:support}]
Let $\mathcal U=(r,{\nOne})\setminus\mathcal X$. Equation~\eqref{eq:massid} at $f=\pI_{\mathcal U}$ excludes $M^-\in\mathcal U$ because ${\nOne}-q>{\nZero}$ there. A strict rise as in the statement gives $M^-=q$ by \eqref{eq:archive}. If $B=\{p\in\mathcal U\}$ had positive probability, we would have $q>p$ almost surely on $B$, since otherwise $M^-=p$ there. But $B\in\pF_{\nOne}$ by \eqref{eq:info} and $\pE[(q-p)\pI_B]={\nZero}$ by \eqref{eq:prefix}. This rules out $B$.
\end{proof}

\subsection{Pairing and Its Dual}

The reduction in \eqref{eq:pair} is a linear program, and prices on its capacities certify the largest value.
\begin{lemma}[Equal finite objectives]\label{lem:dual}
Let $\mathsf B$ be a finite real matrix with columns indexed by $a$ and let $\mathsf b,\mathsf d$ be real vectors indexed by rows and columns respectively. If the left program has a finite infimum and is feasible, both extrema exist and
\begin{equation}\label{eq:matrix}
 \min_{\mathsf s\ge{\nZero},\,\mathsf B\mathsf s=\mathsf b}\mathsf d^\top\mathsf s
 =\max_{\mathsf B^\top\vec\eta\le\mathsf d}\mathsf b^\top\vec\eta .
\end{equation}\end{lemma}
\begin{proof}
For feasible vectors the difference is $\sum_a s_a(d_a-(\mathsf B^\top\vec\eta)_a)\ge{\nZero}$. For the converse consider $(\mathbf u,v)$ generated by $\mathsf s\ge{\nZero}$ with $\mathbf u=\mathsf B\mathsf s$ and $v\ge\mathsf d^\top\mathsf s$. Use both directions for each equality. Eliminate the coordinates of $\mathsf s$ one by one. For a coordinate $z$ the exact remaining conditions are the inequalities independent of $z$ and
\begin{equation}\label{eq:eliminate}
 L_i\le U_j\qquad\text{for every lower bound }L_i\le z\text{ and upper bound }z\le U_j.
\end{equation} A value between the largest lower and smallest upper bound exists, and with one side absent any value meeting the other works. Thus the projection is given by finitely many closed homogeneous linear inequalities. To determine which objective values are possible, write each inequality as $\boldsymbol\gamma^\top\mathbf u\le c v$ with $c\ge{\nZero}$, since $(\mathbf{\nZero},v)$ is possible for every $v\ge{\nZero}$. At $\mathbf u=\mathsf b$ at least one has $c>{\nZero}$ by finiteness. The largest of these lower bounds is attained by \eqref{eq:eliminate}. Divide its coefficients by $c$ and set $\vec\eta=\boldsymbol\gamma/c$. A unit weight on column $a$ gives a point of the projection with that column as $\mathbf u$ and $v=d_a$. Substitution gives $(\mathsf B^\top\vec\eta)_a\le d_a$ for every $a$. At the lower endpoint the same inequality on the projection binds, so $v=\mathsf b^\top\vec\eta$ in \eqref{eq:matrix}.
\end{proof}
A rise need only be paired with a fall to cost, since a fall below cost can remove no more than the whole contribution of the lower peak.
\begin{table}[!t]
\caption{All capacities of the law in Table~\ref{tab:steps} bind at prior and cost $\nHalf$. Rise and Fall give unconditional failure shares, and Used adds up falls and incoming rises at each origin. Final rises total $\nPairrisesB+\nPairrisesC=\nStepCB$. Reduction is Rise times the increase in $o=(x-t)/(\nOne-x)$. Prices satisfying \eqref{eq:pairdual} times capacities $\nStepAB,\nStepBB,\nStepCB$ sum to this reduction.}
\label{tab:pairs}
\fractionrows
\begin{lrbox}{\printtablebox}\begin{tabular}{*{6}{x{70}}}
\shline
From & To & Rise & Fall & Reduction & Used \\
\shline
${\nWFNI}$ & ${\nWDNE}$ & ${\nWBNBCI}$ & ${\nWBNGE}$ & ${\nWBNBJC}$ & ${\nWBNGE}$ \\
${\nWFNI}$ & ${\nWHNI}$ & ${\nWBNCFG}$ & ${\nWBNDC}$ & ${\nWBNJG}$ & ${\nWDNGE}$ \\
${\nWDNE}$ & ${\nWHNI}$ & ${\nWDNCFG}$ & ${\nWDNBCI}$ & ${\nWDNBCI}$ & ${\nWBNDC}$ \\
\shline
\multicolumn{6}{c}{Capacity prices in peak order $\nOne/\nWG,\nWBND,\nWE/\nWD$}\\
\multicolumn{3}{c}{Primal reduction $\nReduction$} & \multicolumn{3}{c}{Dual reduction $\nReduction$} \\
\shline
\end{tabular}\end{lrbox}\printtablefit
\end{table}
The budgets in Table~\ref{tab:pairs} allow all three rises. We use \eqref{eq:capacity} and \eqref{eq:pair}, with zero reduction when no pair exists, and all indices in the pairing range over the $k$ levels of \eqref{eq:odds}.
When one report can produce the peak law, the buyer can calculate both endpoints from the peak masses and the prior alone.
\begin{proof}[Proof of Theorem~\ref{r:pair}]
In \eqref{eq:capacity} the zero vector is feasible and each $\lambda_{ij}\le w_j$. Add a nonnegative unused amount to each capacity, negate the objective of the maximization and use Lemma~\ref{lem:dual}. On reversing the signs the reduction is
\begin{equation}\label{eq:pairdual}
 \min_y\sum_i w_iy_i,\qquad y_i\ge{\nZero},\qquad \rho_{ij}y_i+y_j\ge o_j-o_i\quad(i<j).
\end{equation}

\paragraph{The pairing bound for arbitrary forecasts.}
Truncating $y_i$ at $o_i$ preserves \eqref{eq:pairdual}, since $\rho_{ij}o_i=o_j-o_i$ and $o_j\ge o_j-o_i$. For a truncated optimum define
\begin{equation}\label{eq:paircharge} z_i={\nOne}-y_i/o_i\in[{\nZero},{\nOne}],\quad a(x_i)=o_i z_i,\quad b(x_i)=z_i({\nOne}-t)/({\nOne}-x_i), \quad F=\sum_iw_i a(x_i). \end{equation} Set both functions to zero elsewhere. For $p,q\in[{\nZero},{\nOne}]$,
\begin{equation}\label{eq:minor} (q-t)_+\ge({\nOne}-q)a(\max\{r,p,q\})+b(p)(q-p). \end{equation} At $p=x_i$ and $q=x_j>p$ divide by ${\nOne}-q$ and use \eqref{eq:odds}. The required inequality is $z_i(o_j-o_i)\le y_j$ from \eqref{eq:pairdual}. For $q\le p=x_i$ the right side is $z_i(q-t)$ by \eqref{eq:paircharge}. For an unlisted rise from $x_i$ compare the affine slope term with $q-t$ at $q=x_i$ and $q={\nOne}$. The two values are bounded by $x_i-t$ and ${\nOne}-t$ respectively. When the start is unlisted, a nonzero charge requires $q=x_j$, so $z_j\le{\nOne}$ suffices. In expectation \eqref{eq:prefix} cancels the bounded slope and \eqref{eq:massid} prices the charge at $F$.

For $({\nOne}-t)S + H\ge F$, use an optimal pairing and denote its unused capacities by
\(s_i\). Assign mass \(\lambda_{ij}/({\nWB}-x_j)\) to \((x_i,x_j)\)
and \(\rho_{ij}\lambda_{ij}/({\nWB}-t)\) to \((x_i,t)\).
The increments cancel by \eqref{eq:capacity} since
\((x_j-x_i)/({\nWB}-x_j)=\rho_{ij}(x_i-t)/({\nWB}-t)\).
Add mass \(s_i/({\nWB}-x_i)\) at \((x_i,x_i)\) and \(v_x\) at \((x,x)\)
for \(r<x\le t\). Call the assigned probability \(a_{\nWA}\) and its first
moment \(b_{\nWA}\). Each first value exceeds \(r\).
Relative to placing both peak masses at their own levels, pairing saves
the difference in their required first moments on the rise and the fall.
For each rise the fall replaces $\rho_{ij}\lambda_{ij}/({\nOne}-x_i)$ by $\rho_{ij}\lambda_{ij}/({\nOne}-t)$ at the same start. The rise replaces $x_j$ by $x_i$. Inserting \eqref{eq:capacity} in these two differences yields
\begin{equation}\label{eq:weights}
 ra_{\nWA}\le b_{\nWA}=r-S-\sum_{i<j}
\frac{(x_j-x_i)\lambda_{ij}}{({\nOne}-x_j)({\nOne}-x_i)}=r-S-\frac{H - F}{{\nOne}-t}\le r .
\end{equation} The last equality uses \eqref{eq:odds} and optimality in \eqref{eq:pair}.
Hence masses \((r-b_{\nWA})/r\) at \((r,r)\) and \(b_{\nWA}/r-a_{\nWA}\) at \(({\nWA},{\nWA})\)
are nonnegative and complete both the mass and the prior.
Draw \(Y\) at \(q\). By \eqref{eq:capacity} the capacities including \(s_i\) reproduce the failure
weights. Each fall removes \(o_i\rho_{ij}\lambda_{ij}\) from \(H\),
so the price is $F$ by \eqref{eq:pair}. For $S\ge{\nZero}$ the condition holds since $F\le H$. Proposition~\ref{r:single} then gives the upper end and Lemma~\ref{r:compact} gives the interval.
\end{proof}

\paragraph{Scope of the two sufficient conditions.}
At $r=t={\nHalf}$, let $x_{\nOne}={\nFiveEighths}$, $x_{\nTwo}={\nSevenEighths}$, $w_{\nOne}={\nCounterlow}$ and $w_{\nTwo}={\nMassB}$. By \eqref{eq:odds} the multipliers are ${\nPathAA},{\nGroupDA}$ and the second product is larger. Taking $\lambda_{{\nOne},{\nTwo}}=w_{\nOne}/{\nGroupIA}={\nWBNGE}$ saturates the first capacity and leaves the second slack. Thus $F=T={\nLadderBF}$. Directly from \eqref{eq:resid},
\begin{equation}\label{eq:gain}
 S={\nHalf}-{\nGroupFA}/({\nGroupDA}\cdot{\nGroupIA})-{\nFamily}/{\nSupportAUIndex}<{\nZero},\qquad ({\nOne}-t)S + H - F={\nOne}/{\nRandomStartF}>{\nZero} .
\end{equation} Thus both constructions can apply when one report is infeasible. Conversely, in Corollary~\ref{r:two} take $t=y$ and $z=\nZero$. The mixture of the rise and zero gives $V=T=F={\nZero}$ since $P_{\nTwo}\le t$, yet both conditions fail as $S<{\nZero}$ and $H={\nZero}$.

\subsection{The Prices at Three Horizons}

\begin{proposition}[Three dates beat two]\label{r:steps}
At \(r=t={\nWB}/{\nWC}\) and levels \({\nWF}/{\nWI},{\nWD}/{\nWE},{\nWH}/{\nWI}\) with failure weights
\(({\nWD},{\nWC},{\nWB})/{\nWGE}\), the minima for one, two and three dates are respectively
\({\nWD}/{\nWDC},{\nWH}/{\nWBCI},{\nWD}/{\nWGE}\).
\end{proposition}
\begin{proof}[Proof of Proposition~\ref{r:steps}]
By \eqref{eq:odds} the multipliers above cost are \({\nWB}/{\nWD},{\nWB},{\nWD}\), so \(H={\nWG}/{\nWGE}\) and the products are
\(({\nWC},{\nWD},{\nWD})/{\nWGE}\). The required first moment is
\(({\nWF}+{\nWG}+{\nWH})/{\nWGE}={\nWBI}/{\nWGE}<{\nWB}/{\nWC}\).
In \eqref{eq:capacity} pair order \({\nWBC},{\nWBD},{\nWCD}\), \(\rho=({\nWC},{\nWI},{\nWC})\).
The rising weights \(({\nWC},{\nWB},{\nWD})/{\nWCFG}\) use capacities
\(({\nWBC},{\nWI},{\nWE})/{\nWCFG}\) exactly. The dual \(y=({\nWB}/{\nWG},{\nWB}/{\nWD},{\nWE}/{\nWD})\) satisfies
all three inequalities in \eqref{eq:pairdual} at equality. Both reductions equal \({\nWF}/{\nWBCI}\),
five sixths of \(H - T\). Use Proposition~\ref{r:single} and
Theorems~\ref{r:pair} and~\ref{thm:many}.
\end{proof}

\subsection{A Negative Residual Moment}\label{app:negative}

Changing only the masses can make a feasible pairing require more first moment than is available.
\begin{proposition}[A strict pairing gap]\label{r:negative}
At \(r=t={\nWB}/{\nWC}\) and peaks \({\nWF}/{\nWI},{\nWD}/{\nWE},{\nWH}/{\nWI}\) with weights
\(({\nWB}/{\nWBF},{\nWBB}/{\nWIE},{\nWB}/{\nWCI})\) the peak law has \(S=-{\nWBG}/{\nWGD}\) and
\(F={\nWB}/{\nWG}<L_{\nWC}={\nWE}/{\nWCB}\).
\end{proposition}
Both nonconstant groups contribute to the middle failure peak, one by reaching it from below and the other by starting there and retaining the peak on a fall. We must add the contributions before computing $S$, even though the two paths have different final reports.

\begin{proof}[Proof of Proposition~\ref{r:negative}]
For \eqref{eq:prefix} group paths by the first report.
The positive first groups have mass \({\nWC}/{\nWF},{\nWB}/{\nWD}\) and each gives \({\nWB}/{\nWE}\)
to both report means. Their conditional means are therefore correct.
The remaining group starts and stays at zero with mass \(\nCounterpathsA\). The middle failure weight is
\({\nWB}/{\nWBC}+{\nWB}/{\nWCB}={\nWBB}/{\nWIE}\), and the other two are \({\nWB}/{\nWBF},{\nWB}/{\nWCI}\).
Subtracting \(\sum_x x\mu_x/({\nWB}-x)\) from \({\nWB}/{\nWC}\) gives the stated \(S\).
By \eqref{eq:value} the price is \({\nWB}/{\nWBC}+{\nWD}/{\nWCI}={\nWE}/{\nWCB}\).
Pair weights \(({\nWB}/{\nWDA},{\nWA},{\nWB}/{\nWCI})\) consume
\(({\nWB}/{\nWBF},{\nWB}/{\nWDA}+{\nWB}/{\nWBE},{\nWB}/{\nWCI})\) within the capacities.
In \eqref{eq:paircharge} the dual \(z=({\nWA},{\nWB},{\nWB}/{\nWD})\) obeys the three constraints and gives
\({\nWBB}/{\nWIE}+{\nWB}/{\nWCI}={\nWB}/{\nWG}\), equal to the reduced price of this pairing.

For a lower certificate put \(g=({\nWF}/{\nWE},{\nWD},{\nWG})\), \(h_*=({\nWB},{\nWD},{\nWG})\)
at the three levels and \(g={\nWA},h_*=-{\nWB}\) elsewhere. We have
\begin{equation}\label{eq:negative} (q-t)_+\ge ({\nWB}-q)g(\max(r,p,q))-p+h_*(p)(q-p). \end{equation} At \(p\le r\) the right side is at most zero since \(g(q)\le q/({\nWB}-q)\)
for interior \(q\). For listed first values and \(q\le p\) the three
expressions are \(-q/{\nWE},{\nWA},-{\nWB}/{\nWI}\). For the three listed rises the right
sides are \({\nWB}/{\nWE},{\nWD}/{\nWI},{\nWD}/{\nWI}\), exactly the payoff.
At \(q={\nWB}\) the three right sides are \(-{\nWB}/{\nWE},{\nWA},-{\nWB}/{\nWI}\).
A start at unity stays there. This exhausts the support by
Lemma~\ref{r:support}. Integration by \eqref{eq:prefix} and \eqref{eq:massid} gives
\(\sum_i g(x_i)w_i-r={\nWE}/{\nWCB}\). The paths attain the bound.
\end{proof}

\suppressfloats[t]
\begin{table}[!t]
\caption{At prior and cost $\nHalf$ the least price $\nCounterprice$ per case exceeds the pairing value $\nCounterF$. In \eqref{eq:negative} the charges $(\nWF/\nWE,\nWD,\nWG)$ and slopes $(\nOne,\nWD,\nWG)$ at the three levels certify it with $g=\nZero$, $h_*=-\nOne$ elsewhere and deduction $p$ at each start. Pairing subtracts $\sum_iw_io_i(\nOne-z_i)$ from $H=\sum_iw_io_i$ for failure masses $w_i$, $o_i=(x_i-t)/(\nOne-x_i)$ and $z=(\nZero,\nOne,\nWBND)$. Its pair weights $\lambda_{ij}$ are $(\nWB/\nWDA,\nZero,\nWBNCI)$ by origin and then destination.}
\label{tab:failure}
\fractionrows
\begin{lrbox}{\printtablebox}\begin{tabular}{*{7}{x{59}}}
\shline
First & Last & Mass & Success & Failure & Failure peak & Saving \\
\shline
${\nWA}$ & ${\nWA}$ & ${\nWENBF}$ & ${\nWA}$ & ${\nWENBF}$ & ${\nWBNC}$ & ${\nWA}$ \\
${\nWFNI}$ & ${\nWA}$ & ${\nWBNBF}$ & ${\nWA}$ & ${\nWBNBF}$ & ${\nWFNI}$ & ${\nWA}$ \\
${\nWFNI}$ & ${\nWDNE}$ & ${\nWBND}$ & ${\nWBNE}$ & ${\nWBNBC}$ & ${\nWDNE}$ & ${\nWBNBC}$ \\
${\nWDNE}$ & ${\nWA}$ & ${\nWBNCB}$ & ${\nWA}$ & ${\nWBNCB}$ & ${\nWDNE}$ & ${\nWA}$ \\
${\nWDNE}$ & ${\nWHNI}$ & ${\nWCNH}$ & ${\nWBNE}$ & ${\nWBNCI}$ & ${\nWHNI}$ & ${\nWDNCI}$ \\
\shline
\end{tabular}\end{lrbox}\printtablefit
\end{table}

\paragraph{Tightness of pairing.}
Proposition~\ref{r:steps} attains \eqref{eq:minor} in expectation. Proposition~\ref{r:negative}, whose paths Table~\ref{tab:failure} lists, satisfies Assumptions~\ref{as:space} to~\ref{as:cost} and violates $S\ge{\nZero}$. Thus the unconditional lower bound cannot in general be reported as the minimum.
Even when no peak lies between cost and certainty a law can require two reports, as can be seen by taking $x=\nFiveEighths,y=\nSevenEighths,z=\nZero$ in the rise example with $r=\nHalf$ at cost $\nSevenEighths$. Although no report exceeds cost, the peaks above the prior on failures have masses $\nWI/\nWDF$ and $\nWB/\nWBE$. Dividing each by one minus its level would require total mass $\nReviewMass$ at one date, or equivalently $S=\nReviewResidual$. The two date price can be zero even though one date is infeasible.

\subsection{Proof of Theorem~\ref{thm:cover}}\label{app:cover}

At the upper end of the price interval the buyer prefers more decisive reports to intermediate probabilities with the same mean. Each column $a=(p;u)$ of the cover reports $p$ first and then $u$ with probability $p/u$ and zero otherwise, and besides constant zero the list consists of
\begin{equation}\label{eq:columns} ({\nOne};{\nOne}),\ (r;{\nOne}),\ (p_i;{\nOne}),\ (p_i;p_j)\quad(i<j). \end{equation} We set $p_a=p$, draw $Y$ at the final probability and define
\begin{equation}\label{eq:columncost} d_a=\E_a\ell(P_{\nTwo}),\qquad b_{ia}=\prob_a(M=p_i). \end{equation} By \eqref{eq:columns} and \eqref{eq:columncost}, the loss and the nonzero interior failure contributions for a rise are
\begin{equation}\label{eq:compress} d_a=(p_i/p_j)\ell(p_j),\quad b_{ia}={\nOne}-p_i/p_j,\quad b_{ja}=(p_i/p_j)({\nOne}-p_j). \end{equation}
\begin{lemma}[Every feasible law admits a cover]\label{lem:compress}
For a two date history under Assumption~\ref{as:cost} some mixture in \eqref{eq:cover} has at most its loss. Every feasible mixture gives a history.
\end{lemma}
\begin{proof}
Revelation from \(p_i\) gives just \({\nWB}-p_i\) there and zero loss.
The constant and prior columns have no interior weights and zero loss.
By \eqref{eq:prefix} every feasible mixture is a martingale through the final Bernoulli draw
since the mean of each column conditional on its first report is that report.

\paragraph{Sufficiency of the columns.}
At a start $p=p_i$, Lemma~\ref{r:support} lists all higher destinations. Replace each $q\le p$ by $p$ with probability $q/p$ and zero otherwise. This Borel rule keeps the mean. It preserves expected failure weight ${\nOne}-q$ at $p$ by \eqref{eq:massid}, and concavity of \eqref{eq:loss} cannot increase loss under splitting. Let $m_u$ be the conditional mass now at $u>{\nZero}$. The zero atom contributes nothing to the mean. Thus $\sum_{u>{\nZero}}m_u u=p$ by \eqref{eq:prefix}, and division by $p$ shows that the weights $m_u u/p$ sum to one. They reproduce every mass $m_u$ by \eqref{eq:columns}. Replace a stay by revelation from $p$ with the same failure mass ${\nOne}-p$ and zero loss.

On the whole event $p\le r$, promote each $q>r$ to the first date and reveal at the second. By Lemma~\ref{r:support} and \eqref{eq:massid} this uses listed columns and keeps their interior masses. Allocate the remainder to the two constant columns in proportions ${\nOne}-q,q$. These allocations sum to the original event probability. Their first moment including the promotions is $\pE[q\pI_{\{p\le r\}}]=\pE[p\pI_{\{p\le r\}}]$ by \eqref{eq:prefix}. The loss is zero. A start at unity stays there by \eqref{eq:cal}.
\end{proof}

\begin{lemma}[Revelation replaces excess rises]\label{lem:save}
Under the hypotheses of Theorem~\ref{thm:cover}, an optimum in \eqref{eq:cover} exists without constant unity. For $S<{\nZero}$ every optimum uses exactly $-S$ of first moment savings from rises.
\end{lemma}
\begin{proof}
For a rise from $x=p_i$ to $y=p_j$ with $i<j$, use the following replacement weights on revelation from $x,y$ and write $d(x,y)$ for the increase in first moment,
\begin{equation}\label{eq:replace}
 u=\frac{{\nOne}-x/y}{{\nOne}-x},\qquad v=x/y,\qquad
 d(x,y)=xu+yv-x=xu=u+v-{\nOne}>{\nZero} .
\end{equation} By \eqref{eq:columncost} the two failure masses agree. The original loss is $v\ell(y)>{\nZero}$ by \eqref{eq:loss}, and both replacements cost zero. An optimum exists by Lemma~\ref{lem:compress} and compactness of the feasible set in \eqref{eq:cover}. Let $D$ be the sum of $d(x,y)$ times the weights on rises. Replacing all rises would give revelation weights $v_x$ by \eqref{eq:resid}. Thus the original interior columns have first moment $r-S - D$. The first moment of the remaining columns is therefore $S + D\ge{\nZero}$.

If $S<{\nZero}$ and $D>-S$, keep fraction $-S / D$ of each rise and replace the rest by \eqref{eq:replace}. The weight and mean both increase by $D + S$. Remove all columns without interior masses and restore their weight less $D + S$ at zero. This is nonnegative since their total weight covered their mean. All equations in \eqref{eq:cover} persist at strictly smaller loss. Hence $D=-S$ and the remaining mean is zero. For $S\ge{\nZero}$, use weights $v_x$ on revelations from $x$, $S/r$ on revelation from $r$ and $R-S/r$ at zero by \eqref{eq:allocate}. This has zero loss.
\end{proof}

\begin{proof}[Proof of Theorem~\ref{thm:cover}]
Lemma~\ref{lem:compress} gives feasibility and both comparisons with the least loss. By \eqref{eq:cover} the weights are a closed subset of a finite simplex. By Lemma~\ref{lem:save} a mixture without constant unity attains $C$ and Proposition~\ref{r:value} gives $U_{\nTwo}=r({\nOne}-t)-C$.
\end{proof}

\subsection{The Pathwise Certificate}\label{app:slope}

A feasible mixture bounds the least loss from above. For the matching lower bound the dual of \eqref{eq:cover} chooses free numbers $\pi_i,\alpha,\beta$ to maximize $\sum_i\pi_i\mu_{p_i}+\alpha r+\beta$ subject to
\begin{equation}\label{eq:dual} \sum_i\pi_i b_{ia}+\alpha p_a+\beta\le d_a\qquad(\text{all }a). \end{equation} For $p=P_{\nOne}$ and $q=P_{\nTwo}$ we extend these numbers to all reports by
\begin{equation}\label{eq:slope} \psi(p_i)=\pi_i,\qquad \theta(p_i)=\frac{\pi_i+\alpha p_i+\beta}{p_i} \end{equation} and $\psi={\nZero},\theta=\alpha$ elsewhere, and we compare
\begin{equation}\label{eq:certificate} \begin{aligned} \ell(q)\ \ge{}& ({\nOne}-q)\psi(\max\{r,p,q\})\\ &+\alpha p+\beta+\theta(p)(q-p). \end{aligned} \end{equation}
\begin{proposition}[Pathwise certificate]\label{r:slope}
For every two date history under Assumption~\ref{as:cost}, each feasible vector of \eqref{eq:dual} gives \eqref{eq:certificate} almost surely. The maximum dual value is $C$.
\end{proposition}
The slope covers falls to unlisted values as well, and the slack in each inequality gives a numerical check.
\begin{proof}[Proof of Proposition~\ref{r:slope}]
In \eqref{eq:dual} the constant columns give \(\beta\le{\nWA},\alpha+\beta\le{\nWA}\).
For \(p\le r\) the right side at \(q\le r\) is \(\alpha q+\beta\le{\nWA}\).
At a rise to \(p_j\) use its revelation constraint, and at unity use
\(\alpha+\beta\le{\nWA}\). A first report of unity is constant.

By \eqref{eq:slope} at \(p=p_i\) the right side vanishes at \(q={\nWA}\). By \eqref{eq:slope} at \(q=p_i\)
it is nonpositive by revelation. Between these points use affinity on the
right and concavity on the left. For \(q=u>p_i\) multiply through by \(p_i/u\).
The right side becomes
\begin{equation}\label{eq:charge}
 ({\nWB}-p_i/u)\pi_i+(p_i/u)({\nWB}-u)\psi(u)+\alpha p_i+\beta .
\end{equation} This is the constraint in \eqref{eq:dual} of \((p_i;u)\), including \(u={\nWB}\).
Lemma~\ref{r:support} exhausts the possible rises. Taking expectations
removes the bounded slope term by \eqref{eq:prefix} and prices the masses by \eqref{eq:massid}. Lemmas~\ref{lem:compress} and~\ref{lem:dual} apply to \eqref{eq:cover} since it is feasible and each loss is nonnegative. This yields the stated dual maximum.
\end{proof}

\paragraph{Column slacks.}
Write the column slack as loss minus charge.
At a listed start \(p_i\) and rise to \(u\), the pointwise slack is
\(u/p_i\) times the column slack, by multiplying out the two failure
weights. On \(q\le p_i\) the pointwise slack is the loss plus \(q/p_i\)
times the revelation slack,
\begin{equation}\label{eq:slack}
 \ell(q)+\frac{q}{p_i}\big[-({\nWB}-p_i)\pi_i-\alpha p_i-\beta\big].
\end{equation} At \(p\le r\) it is the loss plus either the revelation slack for the
destination or the mixture of constant slacks with weights \({\nWB}-q,q\).
At \(p={\nWB}\) use the unity slack. All terms are nonnegative.
Table~\ref{tab:columns} evaluates these slacks. For the reverse comparison, Lemma~\ref{lem:dual} supplies charges of value $C$. The calculation above uses just the individual column inequalities, so every history costs at least $C$ by \eqref{eq:massid} and \eqref{eq:prefix}. Every mixture pays its own loss by \eqref{eq:columncost}. This recovers Theorem~\ref{thm:cover} directly from the slacks once feasibility is known.

In the two level example of Table~\ref{tab:columns} at cost $\nHalf$, both columns we use have zero slack because the zero column has neither loss nor charge and the rise costs precisely the amount assigned by the charges. Since every other column has nonnegative slack, changing the mixture cannot reduce the loss.

\begin{table}[!t]
\caption{The rise and constant zero minimize loss at prior and cost $\nHalf$. For start $p$ the peak columns give failure masses $a,b$ at $x=\nFiveEighths,y=\nSevenEighths$. Slack subtracts $\pi_x a+\pi_y b+\alpha p+\beta$ from loss with $(\pi_x,\pi_y,\alpha,\beta)=(\nDualA,\nDualB,\nDualC,\nDualD)$. Reach a positive target $u$ with probability $p/u$, otherwise go to zero. Weight gives the mixing probability.}
\label{tab:columns}
\fractionrows
\begin{lrbox}{\printtablebox}\begin{tabular}{*{7}{x{59}}}
\shline
Start & Target & At $\nFiveEighths$ & At $\nSevenEighths$ & Loss & Weight & Slack \\
\shline
${\nWFNI}$ & ${\nWB}$ & ${\nWDNI}$ & ${\nWA}$ & ${\nWA}$ & ${\nWA}$ & ${\nWA}$ \\
${\nWHNI}$ & ${\nWB}$ & ${\nWA}$ & ${\nWBNI}$ & ${\nWA}$ & ${\nWA}$ & ${\nWA}$ \\
${\nWFNI}$ & ${\nWHNI}$ & ${\nWCNH}$ & ${\nWFNFG}$ & ${\nWFNBBC}$ & ${\nWENF}$ & ${\nWA}$ \\
${\nWBNC}$ & ${\nWB}$ & ${\nWA}$ & ${\nWA}$ & ${\nWA}$ & ${\nWA}$ & ${\nWDNGE}$ \\
${\nWA}$ & ${\nWA}$ & ${\nWA}$ & ${\nWA}$ & ${\nWA}$ & ${\nWBNF}$ & ${\nWA}$ \\
${\nWB}$ & ${\nWB}$ & ${\nWA}$ & ${\nWA}$ & ${\nWA}$ & ${\nWA}$ & ${\nWDNDC}$ \\
\shline
\end{tabular}\end{lrbox}\printtablefit
\end{table}

For two interior levels the only possible rise fixes the saving in first moment per unit of weight. Minimizing its weight subject to the residual constraint determines the minimum loss and hence the upper endpoint $U_{\nTwo}$, even if several mixtures attain that endpoint.

For the following family let $r<x<y<\nOne$ and $\nZero\le z<x$. Start at $x$ with probability $r/x$, otherwise at zero. From $x$ rise to $y$ with probability $(x-z)/(y-z)$ and fall to $z$ otherwise. Stay at zero from zero and draw $Y$ at the last forecast.
\begin{corollary}[One rise fixes the loss]\label{r:two}
For every feasible two date law under Assumptions~\ref{as:space} to~\ref{as:cost} with $\mathcal X=\{x,y\}$ and $x<y$, the optimal rise weight $b$ and loss satisfy
\begin{equation}\label{eq:two}
 d=d(x,y),\qquad L=(x/y)\ell(y),\qquad b=(-S)_+/d,\qquad C=bL.
\end{equation} The family just defined has $S<\nZero$.
\end{corollary}
\begin{proof}[Proof of Corollary~\ref{r:two}]
Lemma~\ref{lem:save} gives \eqref{eq:two} when $S<{\nZero}$, since the sole rise gives the entire saving and loss. For $S\ge{\nZero}$ the same lemma gives zero loss, and the positive loss $v\ell(y)$ of every interior rise excludes it. Equation~\eqref{eq:replace} measures the first moment saved. 

Consider the stated family.
By \eqref{eq:prefix} the mean from \(x\) is \(x\) and the initial mean is \(r\). Write
\(a=r/x\), \(j=(x-z)/(y-z)\).
By \eqref{eq:massid} \(\mu_x=a({\nWB}-j)({\nWB}-z)\) and \(\mu_y=aj({\nWB}-y)\).
Splitting the fall at \({\nWA},x\) as above leaves a rise column of weight
\(b=ajy/x>{\nWA}\) and revelation from \(x\) of weight \(a-b\ge{\nWA}\)
since \(jy\le x\). Zero takes \({\nWB}-a\).
A rise uses first moment \(x\) in place of
\(x({\nWB}-x/y)/({\nWB}-x)+y(x/y)=d+x\), so \(S=-bd\).
Equivalently the revelation weights at \(x,y\) are
\((\mu_x-b({\nWB}-x/y))/({\nWB}-x)\) and \(\mu_y/({\nWB}-y)-bx/y\).
Take \(\alpha=-L/d,\beta={\nWA},\pi_p=-\alpha p/({\nWB}-p)\) for \(p=x,y\).
In \eqref{eq:dual} revelation constraints bind, the rise gives \(-\alpha d=L\),
and the other constraints hold since \(\alpha\le{\nWA}\).
The objective is \(\alpha S=bL\). By \eqref{eq:matrix} the matching mixture minimizes loss even when the list omits constant unity.
At \(r=t={\nWB}/{\nWC},x={\nWF}/{\nWI},y={\nWH}/{\nWI},z={\nWA}\), \(b={\nWE}/{\nWF}\), \(d={\nWBA}/{\nWCB}\)
and \(S=-{\nWI}/{\nWCB}\). The dual values are \({\nWF}/{\nWDC},{\nWCB}/{\nWDC},-{\nWD}/{\nWDC},{\nWA}\)
in order \(\pi_x,\pi_y,\alpha,\beta\). The loss is \({\nWB}/{\nWCI}\)
and the price \({\nWD}/{\nWBE}\).
\end{proof}

\paragraph{Tightness of the certificate.}
The positive columns of Table~\ref{tab:columns} have zero slack. The nonnegative pathwise difference in \eqref{eq:certificate} therefore vanishes almost surely in their mixture. More generally the optimal mixture and a maximizing dual have this property by \eqref{eq:matrix}.

\paragraph{Mixtures with and without certainty.}
Theorem~\ref{thm:cover} lets us omit the column $({\nOne};{\nOne})$. We compared both programs in \nCert{} cases, with $x\in\{\nFiveEighths,\nThreeQuarters\}$, $y\in\{\nSevenEighths,\nTopLevel\}$ and $z\in\{\nZero,\nLowerScale,\nHalf\}$ in the family above at prior $\nPrior$ and with cost at each sixteenth from $\nHalf$ through $\nTopLevel$. The losing masses at $x$ and $y$ are respectively
\begin{equation}\label{eq:branch} \frac{r}{x}\frac{y-x}{y-z}({\nOne}-z) \quad\text{and}\quad \frac{r}{x}\frac{x-z}{y-z}({\nOne}-y). \end{equation} With $d=x(\nOne-x/y)/(\nOne-x)$, $L=(x/y)\ell(y)$ and the mixture weight $b$ of the rise, the selected weights for $(x;y)$, $(x;\nOne)$ and $(y;\nOne)$ in that order are
\begin{equation}\label{eq:cells} b=-S/d,\qquad u=\frac{\mu_x-b(\nOne-x/y)}{\nOne-x},\qquad v=\frac{\mu_y-b(x/y)(\nOne-y)}{\nOne-y}. \end{equation} Give the constant zero column weight $\nOne-b-u-v$ and all remaining columns zero. These weights are nonnegative in every row. They match both masses by construction. Relative to direct revelation the first column saves $d$ in required first moment per unit weight, so the mean becomes $r-S-bd=r$.

Take $\alpha=-L/d$, $\beta=\nZero$ and $\pi_p=-\alpha p/(\nOne-p)$ at $p=x,y$. The revelation inequalities bind there. The rise constraint gives equality at $L$, and the remaining columns satisfy the inequality since $\alpha\le\nZero$. Both objectives are $bL$. Deleting the constant unity coordinate gives an optimum for the smaller program too.
We verified these identities in fractions for all \nCover{} comparisons, and the two programs agree in each. For $x=\nFiveEighths,y=\nSevenEighths,z=\nZero$ at cost $\nHalf$ the peak law requires expected loss $\nExampleloss$, which leaves a price of $\nExampleupper$ compared with $\nUpper$ under full information.

\FloatBarrier
\section{Exact First Dates}\label{app:cases}

Section~\ref{sec:reports} counts first dates, which requires the exact least price at each horizon. A history on a finite grid shows that a horizon attains the bound, and a list of charges on the peaks shows that a shorter horizon does not.

\subsection{Checking Paths on a Grid}

A feasible grid history certifies equality when its price is $T$, since Lemma~\ref{lem:bound} applies to every admissible history. We first check the conditional means.
On any finite grid containing $\mathcal H$, let $\omega$ range over forecast paths and $a_\omega$ denote their probabilities, and for every prefix $u$ of length ${\nZero}\le n<N$ require
\begin{equation}\label{eq:flow}
 \sum_{\omega\text{ extending }u}a_\omega(P_{n+{\nOne}}(\omega)-P_n(\omega))={\nZero}.
\end{equation} The empty prefix starts at $r$, and we impose \eqref{eq:massid} for indicators of each possible interior maximum, with target zero off $\mathcal X$.
\begin{samepage}
\begin{proposition}[Prefix sums certify attainment]\label{r:grid}
For the specified peak law, normalized nonnegative grid weights give a history with a final Bernoulli draw iff they match every interior mass and satisfy \eqref{eq:flow}. Price $T$ then certifies unrestricted attainment.
For $S\ge{\nZero}$ the first attaining horizon is $\max\{{\nOne},k\}$ if $k\le{\nTwo}$. At $k=\nMinDays$ and $S\ge{\nZero}$ two dates suffice iff $F=T$.

\end{proposition}
\end{samepage}
\begin{proof}[Proof of Proposition~\ref{r:grid}]
Divide each identity in \eqref{eq:flow} by the mass of its prefix when positive.
A null prefix gives zero on both sides. This proves the martingale
conditions in both directions. At each possible interior peak, including
unlisted values, sum \(a_\omega({\nWB}-P_N(\omega))\) over paths with that
maximum before settlement. Equation~\eqref{eq:massid} with Lemma~\ref{r:history} gives the required
equivalence and accounts for both endpoints. The restricted feasible
set is contained in the unrestricted one. Lemma~\ref{lem:bound} thus
certifies equality but a feasible price above \(T\) alone gives only an
upper bound on \(L_N\).

Now assume \(S\ge{\nWA}\). For \(k={\nWA},{\nWB}\) one date is the smallest allowed.
For \(k\ge{\nWC}\), at the lowest level some later terms have strictly larger
multipliers, and at any higher level a positive earlier contribution is missing.
Since \(H>o_iW_i\) for every \(i\), the minimum in Proposition~\ref{r:single} excludes attainment of the bound at one date.
Theorem~\ref{thm:many} gives attainment at \(k\) dates. For three levels Theorem~\ref{r:pair} gives \(L_{\nTwo}=F\). In the tied example the worked history below attains $T$ at three dates.
In Proposition~\ref{r:negative} the residual is \(S=\nCounterS\), so the pairing theorem gives no history that realizes its bound. The middle peak maximizes the product since
\begin{equation}\label{eq:strict} \nStepAC\cdot(\nCountermassesA+\nCountermassesB+\nCountermassesC) <\nCountermassesB+\nCountermassesC =\nCounterF>\nStepCC\cdot\nCountermassesC. \end{equation} Here \(F=T\) but \(L_{\nTwo}=\nCounterprice>T\).
\end{proof}
The last claim thus fails without its condition on $S$. In this law the pairing value equals the bound, yet the negative residual leaves too little of the mean to complete a history at that price, and the least price with two reports is $\nCounterprice$ where the bound is $\nCounterF$.

\paragraph{The worked grid history.}
For the law in Table~\ref{tab:steps}, with cost and prior $\nHalf$, a history on the grid attains the bound at three dates, and Table~\ref{tab:worked} gives its paths with their unconditional masses. For example, the prefix $(\nGridPathAA,\nGridPathAB)$ sends equal masses $\nGridPathAD$ to $\nGridPathAC$ and $\nGridPathBC$, whose mean is $\nGridPathAB$.

\suppressfloats[t]
\begin{table}[!t]
\caption{These paths attain the least price $\nStageThree$ for the law in Table~\ref{tab:steps} with three reports at prior and cost $\nHalf$. Mass gives the probability of each path of reports before settlement, and the outcome is drawn at the third report.}
\label{tab:worked}
\ordinaryrows
\begin{lrbox}{\printtablebox}\begin{tabular}{*{4}{x{46}}}
\shline
First & Second & Third & Mass\\
\shline
\nGridPathAA{} & \nGridPathAB{} & \nGridPathAC{} & \nGridPathAD{} \\
\nGridPathBA{} & \nGridPathBB{} & \nGridPathBC{} & \nGridPathBD{} \\
\nGridPathCA{} & \nGridPathCB{} & \nGridPathCC{} & \nGridPathCD{} \\
\nGridPathDA{} & \nGridPathDB{} & \nGridPathDC{} & \nGridPathDD{} \\
\nGridPathEA{} & \nGridPathEB{} & \nGridPathEC{} & \nGridPathED{} \\
\nGridPathFA{} & \nGridPathFB{} & \nGridPathFC{} & \nGridPathFD{} \\
\nGridPathGA{} & \nGridPathGB{} & \nGridPathGC{} & \nGridPathGD{} \\
\nGridPathHA{} & \nGridPathHB{} & \nGridPathHC{} & \nGridPathHD{} \\
\nGridPathIA{} & \nGridPathIB{} & \nGridPathIC{} & \nGridPathID{} \\
\nGridPathJA{} & \nGridPathJB{} & \nGridPathJC{} & \nGridPathJD{} \\
\nGridPathKA{} & \nGridPathKB{} & \nGridPathKC{} & \nGridPathKD{} \\
\nGridPathLA{} & \nGridPathLB{} & \nGridPathLC{} & \nGridPathLD{} \\
\shline
\end{tabular}\end{lrbox}\printtablefit
\end{table}

\subsection{The Minimum on a Finite Grid}\label{app:finite}

A forecast below an earlier peak may vary continuously even when the maximum takes only finitely many values. For a given set of peak charges, however, the conditional mean lets us minimize over mixtures on one finite grid.
\begin{lemma}[Record values stay on the list]\label{lem:record}
In every history each running maximum including the prior lies in $\mathcal H$ of \eqref{eq:grid} almost surely.
\end{lemma}
\begin{proof}
If at date $n$ this fails on a set $B$ of positive probability, then $B\in\pF_n$ by \eqref{eq:info}. For $n<N$, the subset with $P_{n+{\nOne}}\le P_n$ has positive probability, since otherwise the integral in \eqref{eq:prefix} would be positive. Restrict to this subset and repeat through date $N$. The maximum remains unlisted and below unity, contradicting \eqref{eq:massid} with $f$ the indicator of $(r,{\nOne})\setminus\mathcal X$. The union over dates is finite.
\end{proof}

\begin{table}[!t]\noindent In Table~\ref{tab:worked} the mean increment at every prefix is zero. Weighting peaks by the final failure probabilities recovers all three masses, and the excess averages $\nStageThree$.\par\medskip
\caption{Notation for grid tests and recorded comparisons. The index $\iota$ denotes a question or station day. The current probability $p$ can be any report on the grid. The empirical law puts the same mass on every retained case in a sample.}
\label{tab:tests}
\ordinaryrows
\begin{lrbox}{\printtablebox}\begin{tabular}{@{}p{.216\linewidth}p{.45\linewidth}p{.18\linewidth}r@{}}
\toprule
Symbol & Meaning & Space & Definition \\
\midrule
$\mathcal H,\mathcal G$ & Allowed running maxima and report grid & Finite in $[{\nZero},{\nOne}]$ & \eqref{eq:grid} \\
$\omega,u,a_\omega$ & Report path, prefix and path weight & Grid tuples, share & \eqref{eq:flow} \\
$h,p,j$ & Maximum, probability and remaining reports & $\mathcal H$, $[\nZero,h]$, integer & \eqref{eq:hull} \\
$\sigma,\pi_x,g_j$ & Sign, failure charge and charged value function & Real values & \eqref{eq:hull} \\
$\mathsf B,\mathsf b,\mathsf d$ & Constraint matrix, targets and objective costs & Finite real arrays & \eqref{eq:matrix} \\
$\mathsf s,\vec\eta$ & Primal weights and dual vector & Real vectors & \eqref{eq:matrix} \\
$D(t),J$ & Gap and lower bound on weighted visits & Real scalars & \eqref{eq:gap} \\
$\mathsf n,I_t,\mathsf a$ & Sample size, action set and its size & Integers and set & \eqref{eq:audit} \\
$q_\iota,y_\iota,m_\iota$ & Recorded probability, outcome and settled peak & Unit interval & \eqref{eq:audit} \\
$s,f,\widehat V$ & Success count, forecast sum on actions and realized saving & Integer and reals & \eqref{eq:observe} \\
$\widehat h(x)$ & Empirical peak frequency & Share & \eqref{eq:audit} \\
$W(x)$ & Inclusive interior tail & Share & \eqref{eq:scan} \\
$B_{\rm mean},f_b,e_b$ & Mean bias in points, bin forecast sum and event count & Reals, integer & \eqref{eq:bin} \\
\bottomrule
\end{tabular}\end{lrbox}\printtablefit
\end{table}

The next lemma puts a charge on the failures at each peak. Table~\ref{tab:tests} lists the symbols of this part and the next.
\begin{lemma}[Two destinations suffice for a charged minimum]\label{lem:hull}
Under Assumptions~\ref{as:space}, \ref{as:cal} and~\ref{as:cost}, restrict running maxima to $\mathcal H$. Allow peak masses to vary. For either sign $\sigma\in\{-{\nOne},{\nOne}\}$ multiply the excess by $\sigma$. Subtract any charge $\pi_x\in\mathbb R$ for failure at each $x\in\mathcal X$. Some grid tree minimizes expected charged excess with at most two successors per forecast node.
\end{lemma}
\begin{proof}
Set $\pi_r=\pi_{\nOne}={\nZero}$. At running maximum $h\in\mathcal H$ and report ${\nZero}\le p\le h$ define the functions for $j$ reports still to come by
\begin{equation}\label{eq:hull}
 g_{\nZero}(h,p)=\sigma(p-t)_+-({\nOne}-p)\pi_h,\qquad
 g_{j+{\nOne}}(h,p)=\co_q[g_j(\max\{h,q\},q)](p)\quad({\nZero}\le j<N).
\end{equation} Here $\co$ is the lower convex envelope on $[{\nZero},h]\cup\mathcal H$ evaluated at mean $p$. The first equality uses \eqref{eq:cal}. For fixed $h$ this graph on $[{\nZero},h]$ is affine between grid points since $t\in\mathcal G$. Inductively the next graph uses these segments plus isolated higher points. Each segment is the mixture of its endpoints. Its lower hull is therefore polygonal with vertices among the finite input points. Restricting to $[{\nZero},h]$ cuts it at a grid point by \eqref{eq:grid}.

At every prefix, choose a line supporting this hull at $p$. One can use the left segment at a tie and the first segment at zero, a Borel choice among finitely many slopes. Its integral conditional on the prefix equals its value at $p$ by \eqref{eq:prefix}, so \eqref{eq:hull} bounds every continuation from below. Conversely a vertex needs only its report. For endpoints $a<p<b$ use
\begin{equation}\label{eq:chord} \Pr(q=a)=\frac{b-p}{b-a},\qquad \Pr(q=b)=\frac{p-a}{b-a}. \end{equation} The weights sum to one, average to $p$ and attain the hull value. Recursion from $(r,r)$ preserves the allowed records and attains $g_N(r,r)$.
\end{proof}

We now prove Proposition~\ref{r:envelope}, whose inequality with positive sign lets the charges in Table~\ref{tab:charges} exclude a horizon.
\begin{proof}[Proof of Proposition~\ref{r:envelope}]
By Lemmas~\ref{lem:record} and~\ref{lem:hull}, for every history, either sign and all real charges
\begin{equation}\label{eq:charged}
 \sigma V\ge g_N(r,r)+\sum_{x\in\mathcal X}\pi_x\mu_x .
\end{equation} Let $K$ consist of pairs of interior failure masses and prices of grid laws with allowed records. It is nonempty by the constant prior. It is compact and convex by \eqref{eq:flow} and linearity of \eqref{eq:massid} and \eqref{eq:value}.
 Take any attainable $(\mu,v)$ outside $K$ and a nearest point $w\in K$. Set $u=w-(\mu,v)$. For $z\in K$, differentiating squared distance on $[w,z]$ gives
\begin{equation}\label{eq:separate}
 u\cdot(z-w)\ge{\nZero},\qquad u\cdot(z-(\mu,v))\ge\|u\|^{\nTwo}>{\nZero} .
\end{equation} If the price coefficient vanishes, perturb it by less than $\|u\|^{\nTwo}$ to a nonzero value. The strict separation persists since prices lie in $[{\nZero},{\nOne}]$ by Proposition~\ref{r:value}. Divide by the absolute price coefficient to obtain coefficients $(-\pi,\sigma)$. The strictly smaller value at $(\mu,v)$ contradicts \eqref{eq:charged} since Lemma~\ref{lem:hull} attains the charged minimum in $K$. Finally Lemma~\ref{r:compact} gives the full interval. This matches one scalar excess. It does not certify the generating history or joint compatibility across costs.
\end{proof}

\begin{table}[!t]
\caption{At prior $\nHalf$ all six pairs miss $T$ at horizon $N$. Since $g_N(r,r)=\nZero$ in \eqref{eq:hull}, the bound sums charges times failure masses. Above $T$ gives the gap and First the earliest attainment. Divide levels by $\nGridScale$ and failure masses by $\nGridUnit$. Draw indices start at zero.}
\label{tab:charges}
\ordinaryrows
\begin{lrbox}{\printtablebox}\begin{tabular}{@{\extracolsep{\fill}}*{7}{r}@{}}
\shline
Draw & Cost & $N$ & Lower bound & $T$ & Above $T$ & First\\
\shline
$\nUnresolvedAA$ & $\nUnresolvedAC$ & $\nGridProofAN$ & $\nGridProofALower$ & $\nGridProofATarget$ & $\nGridProofAGap$ & $\nGridProofAFirst$\\
$\nUnresolvedBA$ & $\nUnresolvedBC$ & $\nGridProofBN$ & $\nGridProofBLower$ & $\nGridProofBTarget$ & $\nGridProofBGap$ & $\nGridProofBFirst$\\
$\nUnresolvedCA$ & $\nUnresolvedCC$ & $\nGridProofCN$ & $\nGridProofCLower$ & $\nGridProofCTarget$ & $\nGridProofCGap$ & $\nGridProofCFirst$\\
$\nUnresolvedDA$ & $\nUnresolvedDC$ & $\nGridProofDN$ & $\nGridProofDLower$ & $\nGridProofDTarget$ & $\nGridProofDGap$ & $\nGridProofDFirst$\\
$\nUnresolvedEA$ & $\nUnresolvedEC$ & $\nGridProofEN$ & $\nGridProofELower$ & $\nGridProofETarget$ & $\nGridProofEGap$ & $\nGridProofEFirst$\\
$\nUnresolvedFA$ & $\nUnresolvedFC$ & $\nGridProofFN$ & $\nGridProofFLower$ & $\nGridProofFTarget$ & $\nGridProofFGap$ & $\nGridProofFFirst$\\
\shline
\end{tabular}\end{lrbox}\printtablefit
\par
\begin{lrbox}{\printtablebox}\begin{tabular}{@{\extracolsep{\fill}}rll@{}}
\midrule
\nUnresolvedAA & Levels & $\nGridProofALevels$\\
 & Masses & $\nGridProofAMass$\\
 & Charges & $\nGridProofAPrices$\\
\midrule
\nUnresolvedBA & Levels & $\nGridProofBLevels$\\
 & Masses & $\nGridProofBMass$\\
 & Charges & $\nGridProofBPrices$\\
\midrule
\nUnresolvedCA & Levels & $\nGridProofCLevels$\\
 & Masses & $\nGridProofCMass$\\
 & Charges & $\nGridProofCPrices$\\
\midrule
\nUnresolvedDA & Levels & $\nGridProofDLevels$\\
 & Masses & $\nGridProofDMass$\\
 & Charges & $\nGridProofDPrices$\\
\midrule
\nUnresolvedEA & Levels & $\nGridProofELevels$\\
 & Masses & $\nGridProofEMass$\\
 & Charges & $\nGridProofEPrices$\\
\midrule
\nUnresolvedFA & Levels & $\nGridProofFLevels$\\
 & Masses & $\nGridProofFMass$\\
 & Charges & $\nGridProofFPrices$\\
\shline
\end{tabular}\end{lrbox}\printtablefit
\end{table}

\paragraph{Tightness on the grid.}
For the gaps in Table~\ref{tab:charges}, Proposition~\ref{r:envelope} preserves the minimum on the grid. For positive sign the optimal charges attain \eqref{eq:charged}. Apply \eqref{eq:matrix} to the path weights with normalization, prefix and mass constraints. Fix the optimal mass charges and drop the corresponding constraints. The remaining dual variables bound the charged cost from below, with equality at the old optimum by duality.

\paragraph{Checking a strict gap.}
For each pair in Table~\ref{tab:charges} we start at the terminal row of the recurrence and work back $N$ times, and at $p$ we compare the value for $q=p$ with every permitted pair $a<p<b$ on the grid. We use weights $(b-p)/(b-a)$ and $(p-a)/(b-a)$ on their continuation values and take the least of these fractions at each state. The starting value $g_N(r,r)$ is zero on every row, so multiplying each vector of charges by the corresponding failure masses and summing gives the displayed lower bound, and each exceeds $T$ strictly. A shorter history could repeat its final report through $N$, so each exclusion also holds at every shorter horizon. The strict gaps in Table~\ref{tab:charges} exclude the indicated horizons, and the two longer histories attain the bound one date later by the transfers in Table~\ref{tab:moves}.

\paragraph{Attaining the next date.}
For the four pairs in Table~\ref{tab:charges} with $k=N+\nOne$ use Theorem~\ref{thm:many}. In the other two pairs eight peaks lie between cost and certainty. At $r=t=\nHalf$ write $o_i=(i-\nGridShift)/(\nGridScale-i)$ for the transformed value of the actual level $i/\nGridScale$. In units of unconditional failure mass let the initially positive paths have total moment $J_{\rm in}$ and the unused mass be $U$. Start that mass at $-J_{\rm in}/U$ and hold it there. Use the charges in Table~\ref{tab:charges} to check the preceding exclusion for each of these laws. Both residual entries lie in $[-t,\nZero]$. After normalization by total failure mass the first mean is zero.

For each rise send $(o_j/o_i-\nOne)w$ from $i$ to transformed zero and leave it there. Leave the rest at $i$ for this step. At every active node the sum of $w o_j/o_i$ over its rises is at most the mass that arrived. Split all copies of that node in the same proportions. These splits thus give zero mean increment at each prefix.

\begin{table}[!t]
\caption{At $r=t=\nHalf$ these transfers attain $T$ at the fifth date for two draws with \nGroupIA{} peaks above cost. Divide $i,j$ by $\nGridScale$ and unconditional masses and moment by $\nGridUnit$. Starts $(i,v)$ give level and failure mass. A rise $(i,j,w)$ sends $w$ to $j$ and $(o_j/o_i-\nOne)w$ to transformed zero (forecast $\nHalf$), splitting copies alike and retaining any remainder. For $o_i=(i-\nGridShift)/(\nGridScale-i)$ and $J_{\rm in}=\sum v o_i$ the reserve $U$ stays at $-J_{\rm in}/U$. Targets follow Table~\ref{tab:charges}.}
\label{tab:moves}
\ordinaryrows
\begin{lrbox}{\printtablebox}\begin{tabular}{@{\extracolsep{\fill}}ll@{}}
\shline
\multicolumn{2}{l}{Draw $\nUnresolvedCA$\qquad $J_{\rm in}=\nGridProofCMoment$\qquad $U=\nGridProofCRest$}\\
\midrule
Start & $\nGridProofCMoveA$\\
Second & $\nGridProofCMoveB$\\
Third & $\nGridProofCMoveC$\\
Fourth & $\nGridProofCMoveD$\\
Fifth & $\nGridProofCMoveE$\\
\shline
\multicolumn{2}{l}{Draw $\nUnresolvedDA$\qquad $J_{\rm in}=\nGridProofDMoment$\qquad $U=\nGridProofDRest$}\\
\midrule
Start & $\nGridProofDMoveA$\\
Second & $\nGridProofDMoveB$\\
Third & $\nGridProofDMoveC$\\
Fourth & $\nGridProofDMoveD$\\
Fifth & $\nGridProofDMoveE$\\
\shline
\end{tabular}\end{lrbox}\printtablefit
\end{table}

\subsection{The Count at Each Horizon}

We call a first date early when it comes before the guaranteed date $\max\{\nOne,k\}$. Appendix~\ref{app:implementation} defines the \nEarlier{} fixed pairs and the \nRandom{} pairs from draws.
\begin{proposition}[Count of first attainments]\label{r:counts}
Of the \nPass{} cases in Table~\ref{tab:counts} at $r=\nHalf$, \nNeed{} first attain $T$ at $\max\{{\nOne},k\}$ dates and \nSpare{} earlier. All \nCert{} separate mixtures in \eqref{eq:cover} have equal minimum losses with or without $({\nOne};{\nOne})$.
\end{proposition}

In Table~\ref{tab:moves} initial mass plus arrivals less rises gives exactly the required losing mass at each peak, since a balancing fall keeps the old peak. The positive terminal moment is still $J_{\rm in}$. Lemma~\ref{r:change} therefore gives price $J_{\rm in}/\nGridUnit=T$ on both rows.
\begin{proof}[Proof of Proposition~\ref{r:counts}]
For each pair check \(S\ge{\nWA}\), order the levels
strictly above its cost and take the largest inclusive tail product.
At the tested $S\ge{\nZero}$, Theorem~\ref{thm:many} gives a construction. Apply the prefix and failure
sums \eqref{eq:flow} and \eqref{eq:massid} of Proposition~\ref{r:grid} to its recorded paths and compare the
positive part sum with that product. These equalities hold in fractions
on {\nWBH},{\nWCCI} paths and {\nWDB},{\nWHFD} prefixes counted separately by case.
The same test on the tied family gives all seven sizes from two to eight.

For each \(k\) from zero to eight, the row counts in order are
\begin{equation}\label{eq:counts} ({\nWBBJ},{\nWBFJ},{\nWBCG},{\nWBFH},{\nWBBC},{\nWGJ},{\nWFJ},{\nWEI},{\nWDJ}). \end{equation} The first three groups need the guaranteed number of dates. In the remaining groups, $H>T$ excludes one report, and $F=T$ gives two dates for \nPaired{} pairs by Theorem~\ref{r:pair}. For each other pair use the first feasible date from the prefix equations, with the strict inequality at the preceding date from Tables~\ref{tab:charges} and~\ref{tab:further} whenever that date exceeds two.

\begin{table}[!t]
\caption{These charges put the least price with three reports above $T$ for the other drawn pairs that need a fourth. The prior is $\nHalf$, and the laws follow \eqref{eq:draw} with seed $\nRandomSeed$ and indices from zero. Divide charges by $d$ in peak order. The charged minimum $g_{\nMinDays}(r,r)$ in \eqref{eq:hull} is zero.}
\label{tab:further}
\ordinaryrows
\begin{lrbox}{\printtablebox}\begin{tabular}{@{\extracolsep{\fill}}rrrl@{}}
\toprule
Draw & $t$ & $d$ & Numerators\\
\midrule
$\nReviewVectorAAA$ & $\nReviewVectorAAB$ & $\nReviewVectorAAC$ & $\nReviewVectorAAD$\\
$\nReviewVectorABA$ & $\nReviewVectorABB$ & $\nReviewVectorABC$ & $\nReviewVectorABD$\\
$\nReviewVectorACA$ & $\nReviewVectorACB$ & $\nReviewVectorACC$ & $\nReviewVectorACD$\\
$\nReviewVectorAEA$ & $\nReviewVectorAEB$ & $\nReviewVectorAEC$ & $\nReviewVectorAED$\\
$\nReviewVectorAFA$ & $\nReviewVectorAFB$ & $\nReviewVectorAFC$ & $\nReviewVectorAFD$\\
$\nReviewVectorAGA$ & $\nReviewVectorAGB$ & $\nReviewVectorAGC$ & $\nReviewVectorAGD$\\
$\nReviewVectorAHA$ & $\nReviewVectorAHB$ & $\nReviewVectorAHC$ & $\nReviewVectorAHD$\\
$\nReviewVectorAIA$ & $\nReviewVectorAIB$ & $\nReviewVectorAIC$ & $\nReviewVectorAID$\\
$\nReviewVectorAJA$ & $\nReviewVectorAJB$ & $\nReviewVectorAJC$ & $\nReviewVectorAJD$\\
$\nReviewVectorAKA$ & $\nReviewVectorAKB$ & $\nReviewVectorAKC$ & $\nReviewVectorAKD$\\
$\nReviewVectorALA$ & $\nReviewVectorALB$ & $\nReviewVectorALC$ & $\nReviewVectorALD$\\
$\nReviewVectorAMA$ & $\nReviewVectorAMB$ & $\nReviewVectorAMC$ & $\nReviewVectorAMD$\\
$\nReviewVectorAOA$ & $\nReviewVectorAOB$ & $\nReviewVectorAOC$ & $\nReviewVectorAOD$\\
$\nReviewVectorAPA$ & $\nReviewVectorAPB$ & $\nReviewVectorAPC$ & $\nReviewVectorAPD$\\
$\nReviewVectorAQA$ & $\nReviewVectorAQB$ & $\nReviewVectorAQC$ & $\nReviewVectorAQD$\\
$\nReviewVectorARA$ & $\nReviewVectorARB$ & $\nReviewVectorARC$ & $\nReviewVectorARD$\\
$\nReviewVectorASA$ & $\nReviewVectorASB$ & $\nReviewVectorASC$ & $\nReviewVectorASD$\\
$\nReviewVectorAUA$ & $\nReviewVectorAUB$ & $\nReviewVectorAUC$ & $\nReviewVectorAUD$\\
$\nReviewVectorAVA$ & $\nReviewVectorAVB$ & $\nReviewVectorAVC$ & $\nReviewVectorAVD$\\
$\nReviewVectorAWA$ & $\nReviewVectorAWB$ & $\nReviewVectorAWC$ & $\nReviewVectorAWD$\\
$\nReviewVectorAXA$ & $\nReviewVectorAXB$ & $\nReviewVectorAXC$ & $\nReviewVectorAXD$\\
$\nReviewVectorAYA$ & $\nReviewVectorAYB$ & $\nReviewVectorAYC$ & $\nReviewVectorAYD$\\
$\nReviewVectorAZA$ & $\nReviewVectorAZB$ & $\nReviewVectorAZC$ & $\nReviewVectorAZD$\\
$\nReviewVectorBAA$ & $\nReviewVectorBAB$ & $\nReviewVectorBAC$ & $\nReviewVectorBAD$\\
$\nReviewVectorBBA$ & $\nReviewVectorBBB$ & $\nReviewVectorBBC$ & $\nReviewVectorBBD$\\
$\nReviewVectorBCA$ & $\nReviewVectorBCB$ & $\nReviewVectorBCC$ & $\nReviewVectorBCD$\\
$\nReviewVectorBDA$ & $\nReviewVectorBDB$ & $\nReviewVectorBDC$ & $\nReviewVectorBDD$\\
$\nReviewVectorBEA$ & $\nReviewVectorBEB$ & $\nReviewVectorBEC$ & $\nReviewVectorBED$\\
$\nReviewVectorBGA$ & $\nReviewVectorBGB$ & $\nReviewVectorBGC$ & $\nReviewVectorBGD$\\
$\nReviewVectorBHA$ & $\nReviewVectorBHB$ & $\nReviewVectorBHC$ & $\nReviewVectorBHD$\\
$\nReviewVectorBJA$ & $\nReviewVectorBJB$ & $\nReviewVectorBJC$ & $\nReviewVectorBJD$\\
$\nReviewVectorBKA$ & $\nReviewVectorBKB$ & $\nReviewVectorBKC$ & $\nReviewVectorBKD$\\
$\nReviewVectorBLA$ & $\nReviewVectorBLB$ & $\nReviewVectorBLC$ & $\nReviewVectorBLD$\\
$\nReviewVectorBMA$ & $\nReviewVectorBMB$ & $\nReviewVectorBMC$ & $\nReviewVectorBMD$\\
$\nReviewVectorBOA$ & $\nReviewVectorBOB$ & $\nReviewVectorBOC$ & $\nReviewVectorBOD$\\
$\nReviewVectorBPA$ & $\nReviewVectorBPB$ & $\nReviewVectorBPC$ & $\nReviewVectorBPD$\\
$\nReviewVectorBQA$ & $\nReviewVectorBQB$ & $\nReviewVectorBQC$ & $\nReviewVectorBQD$\\
\bottomrule
\end{tabular}\end{lrbox}\printtablefit
\end{table}

At three, four and five levels the numbers needing every date are $\nGroupDC$, $\nGroupEC$ and $\nGroupFC$ respectively, and at six or more levels all attain earlier. Thus $\nGroupAC+\nGroupBC+\nGroupCC+\nGroupDC+\nGroupEC+\nGroupFC=\nNeed$ need the guarantee, leaving $\nPass-\nNeed=\nSpare$ earlier attainments. Among the six rows of Table~\ref{tab:charges}, the gaps force all dates on \nGridFull{} rows and the histories of Table~\ref{tab:moves} attain earlier on \nGridEarly{}.

In every cover comparison use the matrix, targets and losses of \eqref{eq:matrix} for each list. For the two recorded pairs of weights and charges, direct substitution gives
\begin{equation}\label{eq:check} \mathsf s\ge{\nZero},\quad\mathsf B\mathsf s=\mathsf b,\quad \mathsf B^\top\vec\eta\le\mathsf d,\quad \mathsf d^\top\mathsf s=\mathsf b^\top\vec\eta . \end{equation} The full list weights on
unity are zero. Lemma~\ref{lem:dual} and Theorem~\ref{thm:cover} prove the assertion.
We evaluated the prefix sums and the certificate inequalities in fractions.
\end{proof}

Among the drawn pairs with at least three levels above cost, \nRandomFull{} of \nRandomHigh{} require every date and \nRandomThree{} save three. Of the \nAboveFour{} pairs with more than four such levels, \nByThird{} attain the bound by the third date. In all, \nReviewDateJD{} pairs need four dates and \nReviewDateJE{} need five.

\paragraph{Charges and histories for the remaining draws.}
We include each interior peak even when it lies below cost and use the levels and masses in \eqref{eq:draw}. Different optimal charges can certify the same date. Transfers as in Table~\ref{tab:moves} also give a short way to recover a four date history for each row of Table~\ref{tab:further}. In Table~\ref{tab:transfer} number the possible rises $(d,i,j)$ from one in lexicographic order, first by date $d$ from two through four, then by $i<j$ among the $k$ levels strictly above cost. The unconditional failure mass $\lambda_{dij}$ is zero on every unlisted rise.

Start level $i$ with $w_i$ plus all its outgoing rises less all its incoming rises. At each date subtract $o_j\lambda_{dij}/o_i$ from the origin for each rise before crediting $\lambda_{dij}$ to its destination. The difference goes to cost and stays there. Number the balances from one in date order, within each date from low to high. Use the starting balances at date one and the balances after subtraction but before arrival at each later date.

\begin{table}[!t]
\caption{Four reports attain the largest product at prior $\nHalf$. For each draw and cost $t$ in Table~\ref{tab:further}, the third column lists the rises in date and level order and the last the balances set to zero. With the required reduction $H - T$ these equalities determine all the transfers.}
\label{tab:transfer}
\ordinaryrows
\begin{lrbox}{\printtablebox}\begin{tabular}{@{\extracolsep{\fill}}rrll@{}}
\toprule
Draw & $t$ & Rise indices & Zero balance indices\\
\midrule
$\nReviewVectorAAA$ & $\nReviewVectorAAB$ & $\nTransferAAR$ & $\nTransferAAB$\\
$\nReviewVectorABA$ & $\nReviewVectorABB$ & $\nTransferABR$ & $\nTransferABB$\\
$\nReviewVectorACA$ & $\nReviewVectorACB$ & $\nTransferACR$ & $\nTransferACB$\\
$\nReviewVectorAEA$ & $\nReviewVectorAEB$ & $\nTransferAER$ & $\nTransferAEB$\\
$\nReviewVectorAFA$ & $\nReviewVectorAFB$ & $\nTransferAFR$ & $\nTransferAFB$\\
$\nReviewVectorAGA$ & $\nReviewVectorAGB$ & $\nTransferAGR$ & $\nTransferAGB$\\
$\nReviewVectorAHA$ & $\nReviewVectorAHB$ & $\nTransferAHR$ & $\nTransferAHB$\\
$\nReviewVectorAIA$ & $\nReviewVectorAIB$ & $\nTransferAIR$ & $\nTransferAIB$\\
$\nReviewVectorAJA$ & $\nReviewVectorAJB$ & $\nTransferAJR$ & $\nTransferAJB$\\
$\nReviewVectorAKA$ & $\nReviewVectorAKB$ & $\nTransferAKR$ & $\nTransferAKB$\\
$\nReviewVectorALA$ & $\nReviewVectorALB$ & $\nTransferALR$ & $\nTransferALB$\\
$\nReviewVectorAMA$ & $\nReviewVectorAMB$ & $\nTransferAMR$ & $\nTransferAMB$\\
$\nReviewVectorAOA$ & $\nReviewVectorAOB$ & $\nTransferAOR$ & $\nTransferAOB$\\
$\nReviewVectorAPA$ & $\nReviewVectorAPB$ & $\nTransferAPR$ & $\nTransferAPB$\\
$\nReviewVectorAQA$ & $\nReviewVectorAQB$ & $\nTransferAQR$ & $\nTransferAQB$\\
$\nReviewVectorARA$ & $\nReviewVectorARB$ & $\nTransferARR$ & $\nTransferARB$\\
$\nReviewVectorASA$ & $\nReviewVectorASB$ & $\nTransferASR$ & $\nTransferASB$\\
$\nReviewVectorAUA$ & $\nReviewVectorAUB$ & $\nTransferAUR$ & $\nTransferAUB$\\
$\nReviewVectorAVA$ & $\nReviewVectorAVB$ & $\nTransferAVR$ & $\nTransferAVB$\\
$\nReviewVectorAWA$ & $\nReviewVectorAWB$ & $\nTransferAWR$ & $\nTransferAWB$\\
$\nReviewVectorAXA$ & $\nReviewVectorAXB$ & $\nTransferAXR$ & $\nTransferAXB$\\
$\nReviewVectorAYA$ & $\nReviewVectorAYB$ & $\nTransferAYR$ & $\nTransferAYB$\\
$\nReviewVectorAZA$ & $\nReviewVectorAZB$ & $\nTransferAZR$ & $\nTransferAZB$\\
$\nReviewVectorBAA$ & $\nReviewVectorBAB$ & $\nTransferBAR$ & $\nTransferBAB$\\
$\nReviewVectorBBA$ & $\nReviewVectorBBB$ & $\nTransferBBR$ & $\nTransferBBB$\\
$\nReviewVectorBCA$ & $\nReviewVectorBCB$ & $\nTransferBCR$ & $\nTransferBCB$\\
$\nReviewVectorBDA$ & $\nReviewVectorBDB$ & $\nTransferBDR$ & $\nTransferBDB$\\
$\nReviewVectorBEA$ & $\nReviewVectorBEB$ & $\nTransferBER$ & $\nTransferBEB$\\
$\nReviewVectorBGA$ & $\nReviewVectorBGB$ & $\nTransferBGR$ & $\nTransferBGB$\\
$\nReviewVectorBHA$ & $\nReviewVectorBHB$ & $\nTransferBHR$ & $\nTransferBHB$\\
$\nReviewVectorBJA$ & $\nReviewVectorBJB$ & $\nTransferBJR$ & $\nTransferBJB$\\
$\nReviewVectorBKA$ & $\nReviewVectorBKB$ & $\nTransferBKR$ & $\nTransferBKB$\\
$\nReviewVectorBLA$ & $\nReviewVectorBLB$ & $\nTransferBLR$ & $\nTransferBLB$\\
$\nReviewVectorBMA$ & $\nReviewVectorBMB$ & $\nTransferBMR$ & $\nTransferBMB$\\
$\nReviewVectorBOA$ & $\nReviewVectorBOB$ & $\nTransferBOR$ & $\nTransferBOB$\\
$\nReviewVectorBPA$ & $\nReviewVectorBPB$ & $\nTransferBPR$ & $\nTransferBPB$\\
$\nReviewVectorBQA$ & $\nReviewVectorBQB$ & $\nTransferBQR$ & $\nTransferBQB$\\
\bottomrule
\end{tabular}\end{lrbox}\printtablefit
\end{table}

Solve the listed zero balance equations together with $\sum_{d,i,j}(o_j-o_i)\lambda_{dij}=H - T$. For each row the system has full rank and the solution and every balance are nonnegative. Because the two moves balance in transformed coordinates, each prefix retains its mean when we split every copy in the same proportions. Exactly $w_i$ peaks at $i$ by the choice of starting masses, since the lower branch retains that peak. The starting positive moment is $H$ less the displayed reduction, hence $T$. Complete the lower levels and the residual as in \eqref{eq:restore} and invert the change of law. We checked each prefix mean, peak mass and final excess again on the resulting report paths in fractions.

\paragraph{The family of ties.}
When more than two levels tie, two reports cannot attain the bound by Theorem~\ref{thm:count}, and Table~\ref{tab:tied} gives the distance that remains. The last two columns agree for two levels, and each further tied level requires a visit of its own.

\begin{table}[!t]
\centering
\caption{At $r=t=\nHalf$, $F>T$ for $k>\nTwo$ peaks above cost. The products $(x_j-t)W_j/(\nOne-x_j)$ tie at $x_j=(\nTwo j+\nOne)/(\nTwo j+\nTwo)$ with tails $c/(\nTwo j)$ for $c=(\nTwo+\nTwo\sum_{h=\nOne}^k\nOne/h)^{-\nOne}$. One report suffices for feasibility. Paths count report sequences from \eqref{eq:insert} before settlement. $L_j$ gives minimum saving per case over $j$ dates.}
\label{tab:tied}
\ordinaryrows
\begin{lrbox}{\printtablebox}\begin{tabular}{*{4}{x{87}}}
\shline
$k$ & Paths & $T=L_k$ & $F=L_{\nTwo}$\\
\shline
\nTiedAk{} & \nTiedAclasses{} & \nTiedAT{} & \nTiedAF{} \\
\nTiedBk{} & \nTiedBclasses{} & \nTiedBT{} & \nTiedBF{} \\
\nTiedCk{} & \nTiedCclasses{} & \nTiedCT{} & \nTiedCF{} \\
\nTiedDk{} & \nTiedDclasses{} & \nTiedDT{} & \nTiedDF{} \\
\nTiedEk{} & \nTiedEclasses{} & \nTiedET{} & \nTiedEF{} \\
\nTiedFk{} & \nTiedFclasses{} & \nTiedFT{} & \nTiedFF{} \\
\nTiedGk{} & \nTiedGclasses{} & \nTiedGT{} & \nTiedGF{} \\
\shline
\end{tabular}\end{lrbox}\printtablefit
\end{table}

\FloatBarrier
\section{Recorded Peaks and Outcomes}\label{app:data}

The test of Section~\ref{sec:archives} compares two numbers, the mean excess of the last forecasts and the bound from their peaks. Here we derive both from sums over the samples, prove the signs of the gaps and identify the cases that decide them.

\subsection{The Saving in a Sample}

Take $\mathsf n\ge{\nOne}$ equally weighted cases with event share $r$, and let $\mathsf a$ last reports exceed $t$, with $s$ events and sum $f$.
\begin{lemma}[Recorded saving]\label{lem:audit}
For these cases and all $t\in[r,{\nOne}]$, excess $V$ and realized saving $\widehat V$ satisfy \begin{equation}\label{eq:observe} \begin{gathered} V=(f-t\mathsf a)/\mathsf n,\qquad \widehat V=(s-t\mathsf a)/\mathsf n,\\ |V-\widehat V|=|f-s|/\mathsf n\le \mathsf a/\mathsf n . \end{gathered} \end{equation}\end{lemma}
Both $f$ and $s$ lie between zero and $\mathsf a$, and the action cost cancels in their difference. For the proof index the cases by $\iota$, let $q_\iota$ be the last forecast, $y_\iota$ the outcome and $m_\iota$ the settled peak, and define
\begin{equation}\label{eq:audit}
 I_t=\{\iota:q_\iota>t\},\quad \mathsf a=|I_t|,\quad s=\sum_{\iota\in I_t}y_\iota,\quad f=\sum_{\iota\in I_t}q_\iota,\quad
 \widehat h(x)={\mathsf n}^{-{\nOne}}\sum_\iota\pI_{\{m_\iota=x\}} .
\end{equation}
\begin{proof}[Proof of Lemma~\ref{lem:audit}]
For each $\iota\in I_t$ in \eqref{eq:audit}, acting saves $y_\iota-t$ by the two error costs in Assumption~\ref{as:cost}. Sum it and $q_\iota-t$ over $I_t$, empty at $t={\nOne}$. Since $s,f\in[{\nZero},\mathsf a]$, \eqref{eq:observe} holds for all costs with zero error probability on the recorded units. Under \eqref{eq:cal} the expectations agree for fixed cost by conditioning on the last report.
\end{proof}

\paragraph{Tightness for the recorded units.}
In a table of $\mathsf n\ge{\nTwo}$ cases take an integer $j$ with ${\nOne}\le j\le\mathsf n/{\nTwo}$. Set $r=j/\mathsf n$, give all $j$ successes last report zero and report unity on every failure. For $t=r$, every action is wrong and \eqref{eq:observe} is tight. This is an empirical table without Assumption~\ref{as:cal}. No sampling error enters the comparison on the recorded units.

At each cost both numbers follow from a few sums (Table~\ref{tab:sums}). For rain at cost $\nCostA$ the probabilities on the $\nRainAactions$ actions sum to $\nRainAtotal$ and $\nRainAwins$ of these days are wet, which gives the excess and the realized saving
\begin{equation}\label{eq:rainact}
 \frac{\nRainAtotal-\nRainAactions/\nTwo}{{\nWBGGG}}=\frac{{\nWDJCD}}{{\nWDDDCA}},
 \qquad
 \frac{\nRainAwins-\nRainAactions/\nTwo}{{\nWBGGG}}=\frac{{\nWBDJ}}{{\nWDDDC}}.
\end{equation} Replacing forecasts by outcomes leaves the actions fixed and changes the saving by the average signed error on those cases times their share. At cost $\nCostA$ the first product, from the \nWAcount{} days at $\nWAwitness$, is $\nWAcount\cdot\nWEJ/\text{\nWCases}$. No lower level gives more, and this product exceeds the excess by $\nWDJBH/\nWDDDCA$ per station day. A dry day for which rain was forecast with certainty enters the denominator but no interior tail, and Table~\ref{tab:rainpeaks} omits it.

\begin{table}[!t]
\caption{The realized saving is below the mean excess $V$ at every cost in both samples. For $\mathsf n$ cases, $\mathsf a$ actions above $t$ on the last report with $s$ events and forecast sum $f$ give $V=(f-t\mathsf a)/\mathsf n$ and saving $(s-t\mathsf a)/\mathsf n$. $T$ is the maximum of $(x-t)\Pr(x\le M<\nOne)/(\nOne-x)$ for settled peak $M$ and $t<x<\nOne$. Here $\mathsf n$ is \nMCases{} questions, with probabilities at \nPrecision{} decimals, or \nWCases{} days.}
\label{tab:sums}
\centering
\ordinaryrows
\begin{lrbox}{\printtablebox}\begin{tabular}{@{\extracolsep{\fill}}x{40}x{16}x{18}x{18}x{80}x{62}x{62}x{62}@{}}
\shline
Source & $t$ & $\mathsf a$ & $s$ & $f$ & $V$ & $T$ & Saving\\
\shline
Manifold & \nCostA{} & $\nMarketAactions{}$ & $\nMarketAwins{}$ & $\nMarketAtotal{}$ & $\nMarketAexcess{}$ & $\nMarketAbound{}$ & $\phantom{-}\nActualmarketA{}$ \\
Rain & \nCostA{} & $\nRainAactions{}$ & $\nRainAwins{}$ & $\nRainAtotal{}\phantom{\nZero{}\nZero{}\nZero{}\nZero{}\nZero{}\nZero{}\nZero{}\nZero{}\nZero{}\nZero{}}$ & $\nRainAexcess{}$ & $\nRainAbound{}$ & $\phantom{-}\nActualrainA{}$ \\
Manifold & \nCostB{} & $\nMarketBactions{}$ & $\nMarketBwins{}$ & $\nMarketBtotal{}$ & $\nMarketBexcess{}$ & $\nMarketBbound{}$ & $\phantom{-}\nActualmarketB{}$ \\
Rain & \nCostB{} & $\nRainBactions{}$ & $\nRainBwins{}$ & $\nRainBtotal{}\phantom{\nZero{}\nZero{}\nZero{}\nZero{}\nZero{}\nZero{}\nZero{}\nZero{}\nZero{}\nZero{}}$ & $\nRainBexcess{}$ & $\nRainBbound{}$ & $\phantom{-}\nActualrainB{}$ \\
Manifold & \nCostC{} & $\nMarketCactions{}$ & $\nMarketCwins{}$ & $\nMarketCtotal{}$ & $\nMarketCexcess{}$ & $\nMarketCbound{}$ & $\phantom{-}\nActualmarketC{}$ \\
Rain & \nCostC{} & $\nRainCactions{}$ & $\nRainCwins{}$ & $\nRainCtotal{}\phantom{\nZero{}\nZero{}\nZero{}\nZero{}\nZero{}\nZero{}\nZero{}\nZero{}\nZero{}\nZero{}}$ & $\nRainCexcess{}$ & $\nRainCbound{}$ & $\nActualrainC{}$ \\
Manifold & \nCostD{} & $\nMarketDactions{}$ & $\nMarketDwins{}$ & $\nMarketDtotal{}$ & $\nMarketDexcess{}$ & $\nMarketDbound{}$ & $\phantom{-}\nActualmarketD{}$ \\
Rain & \nCostD{} & $\nRainDactions{}$ & $\nRainDwins{}$ & $\nRainDtotal{}\phantom{\nZero{}\nZero{}\nZero{}\nZero{}\nZero{}\nZero{}\nZero{}\nZero{}\nZero{}\nZero{}}$ & $\nRainDexcess{}$ & $\nRainDbound{}$ & $\nActualrainD{}$ \\
Manifold & \nCostE{} & $\nMarketEactions{}$ & $\nMarketEwins{}$ & $\nMarketEtotal{}$ & $\nMarketEexcess{}$ & $\nMarketEbound{}$ & $\phantom{-}\nActualmarketE{}$ \\
Rain & \nCostE{} & $\nRainEactions{}$ & $\nRainEwins{}$ & $\nRainEtotal{}\phantom{\nZero{}\nZero{}\nZero{}\nZero{}\nZero{}\nZero{}\nZero{}\nZero{}\nZero{}\nZero{}}$ & $\nRainEexcess{}$ & $\nRainEbound{}$ & $\nActualrainE{}$ \\
\shline
\end{tabular}\end{lrbox}\printtablefit
\end{table}

\begin{table}[!t]\noindent For the bound we read the histogram of the dry days from the highest peak down, summing the counts at or above each peak between cost and unity, dividing by $\text{\nWCases}$ and multiplying by $o(x)$.\par\medskip
\caption{Dry days peak at every hundredth between the prior $\nRainevents/\text{\nWCases}$ and unity. Each count gives the dry days at one peak among \nWCases{} station days with reports four, three, two and one day ahead. Dry peaks at unity are excluded.}
\label{tab:rainpeaks}
\centering
\ordinaryrows

\begin{lrbox}{\printtablebox}\begin{tabular}{@{\extracolsep{\fill}}*{6}{x{65}}@{}}
\shline
Peak & Count & Peak & Count & Peak & Count\\
\shline
\nRainHistAALevel{} & \nRainHistAACount{} & \nRainHistABLevel{} & \nRainHistABCount{} & \nRainHistACLevel{} & \nRainHistACCount{}\\
\nRainHistADLevel{} & \nRainHistADCount{} & \nRainHistAELevel{} & \nRainHistAECount{} & \nRainHistAFLevel{} & \nRainHistAFCount{}\\
\nRainHistAGLevel{} & \nRainHistAGCount{} & \nRainHistAHLevel{} & \nRainHistAHCount{} & \nRainHistAILevel{} & \nRainHistAICount{}\\
\nRainHistAJLevel{} & \nRainHistAJCount{} & \nRainHistAKLevel{} & \nRainHistAKCount{} & \nRainHistALLevel{} & \nRainHistALCount{}\\
\nRainHistAMLevel{} & \nRainHistAMCount{} & \nRainHistANLevel{} & \nRainHistANCount{} & \nRainHistAOLevel{} & \nRainHistAOCount{}\\
\nRainHistAPLevel{} & \nRainHistAPCount{} & \nRainHistAQLevel{} & \nRainHistAQCount{} & \nRainHistARLevel{} & \nRainHistARCount{}\\
\nRainHistASLevel{} & \nRainHistASCount{} & \nRainHistATLevel{} & \nRainHistATCount{} & \nRainHistAULevel{} & \nRainHistAUCount{}\\
\nRainHistAVLevel{} & \nRainHistAVCount{} & \nRainHistAWLevel{} & \nRainHistAWCount{} & \nRainHistAXLevel{} & \nRainHistAXCount{}\\
\nRainHistAYLevel{} & \nRainHistAYCount{} & \nRainHistAZLevel{} & \nRainHistAZCount{} & \nRainHistBALevel{} & \nRainHistBACount{}\\
\nRainHistBBLevel{} & \nRainHistBBCount{} & \nRainHistBCLevel{} & \nRainHistBCCount{} & \nRainHistBDLevel{} & \nRainHistBDCount{}\\
\nRainHistBELevel{} & \nRainHistBECount{} & \nRainHistBFLevel{} & \nRainHistBFCount{} & \nRainHistBGLevel{} & \nRainHistBGCount{}\\
\nRainHistBHLevel{} & \nRainHistBHCount{} & \nRainHistBILevel{} & \nRainHistBICount{} & \nRainHistBJLevel{} & \nRainHistBJCount{}\\
\nRainHistBKLevel{} & \nRainHistBKCount{} & \nRainHistBLLevel{} & \nRainHistBLCount{} & \nRainHistBMLevel{} & \nRainHistBMCount{}\\
\nRainHistBNLevel{} & \nRainHistBNCount{} & \nRainHistBOLevel{} & \nRainHistBOCount{} & \nRainHistBPLevel{} & \nRainHistBPCount{}\\
\nRainHistBQLevel{} & \nRainHistBQCount{} & \nRainHistBRLevel{} & \nRainHistBRCount{} & \nRainHistBSLevel{} & \nRainHistBSCount{}\\
\nRainHistBTLevel{} & \nRainHistBTCount{} & \nRainHistBULevel{} & \nRainHistBUCount{} & \nRainHistBVLevel{} & \nRainHistBVCount{}\\
\nRainHistBWLevel{} & \nRainHistBWCount{} & \nRainHistBXLevel{} & \nRainHistBXCount{} & \nRainHistBYLevel{} & \nRainHistBYCount{}\\
\nRainHistBZLevel{} & \nRainHistBZCount{} & \nRainHistCALevel{} & \nRainHistCACount{} & \nRainHistCBLevel{} & \nRainHistCBCount{}\\
\nRainHistCCLevel{} & \nRainHistCCCount{} & \nRainHistCDLevel{} & \nRainHistCDCount{} & \nRainHistCELevel{} & \nRainHistCECount{}\\
\nRainHistCFLevel{} & \nRainHistCFCount{} & \nRainHistCGLevel{} & \nRainHistCGCount{} & \nRainHistCHLevel{} & \nRainHistCHCount{}\\
\nRainHistCILevel{} & \nRainHistCICount{} & \nRainHistCJLevel{} & \nRainHistCJCount{} & \nRainHistCKLevel{} & \nRainHistCKCount{}\\
\nRainHistCLLevel{} & \nRainHistCLCount{} & \nRainHistCMLevel{} & \nRainHistCMCount{} & \nRainHistCNLevel{} & \nRainHistCNCount{}\\
\nRainHistCOLevel{} & \nRainHistCOCount{} & \nRainHistCPLevel{} & \nRainHistCPCount{} & \nRainHistCQLevel{} & \nRainHistCQCount{}\\
\nRainHistCRLevel{} & \nRainHistCRCount{} & \nRainHistCSLevel{} & \nRainHistCSCount{} & \nRainHistCTLevel{} & \nRainHistCTCount{}\\
\nRainHistCULevel{} & \nRainHistCUCount{} & \nRainHistCVLevel{} & \nRainHistCVCount{} & \nRainHistCWLevel{} & \nRainHistCWCount{}\\
\shline
\end{tabular}\end{lrbox}\printtablefit
\end{table}

\subsection{Bias at Each Date}

Calibration requires the mean forecast to equal the event rate at each date, and this needs only the marginal law. We set the signed gap between the two over all cases of a sample beside the mean absolute error across \nBins{} equal bins of forecast probability (Table~\ref{tab:calibration}). A forecast at an interior bin edge counts in the bin to its right, with the edges at exact tenths for rain and at \nWBB{} equally spaced double precision points for Manifold. The mean gap for rain is largest at the second forecast (\nWBGap{} percentage points) and narrows to \nWDGap{} points by the last forecast, yet the bin error rises to \nWDError{} points because errors of opposite sign can cancel in the mean.

\suppressfloats[t]
\begin{table}[!t]
\caption{The mean forecast exceeds the event rate at every date in both samples. Date counts the thirds for \nMCases{} questions and the reports from four days ahead to one for \nWCases{} days. Bias averages forecasts less outcomes and Error the absolute bin biases by frequency, both in percentage points.}
\label{tab:calibration}
\ordinaryrows
\begin{lrbox}{\printtablebox}\begin{tabular}{l*{3}{x{58}}}
\shline
Source & Date & Bias & Error\\
\shline
Manifold & \nMADate{} & \nMAGap{} & \nMAError{} \\
Manifold & \nMBDate{} & \nMBGap{} & \nMBError{} \\
Rain & \nWADate{} & \nWAGap{} & \nWAError{} \\
Rain & \nWBDate{} & \nWBGap{} & \nWBError{} \\
Rain & \nWCDate{} & \nWCGap{} & \nWCError{} \\
Rain & \nWDDate{} & \nWDGap{} & \nWDError{} \\
\shline
\end{tabular}\end{lrbox}\printtablefit
\end{table}

\subsection{The Gaps and Their Signs}

\begin{proposition}[Recorded gaps]\label{r:data}
Among the five costs in Table~\ref{tab:costs}, $D(t)>{\nZero}$ at all five for rain and just the highest three for markets. Only rain has $T>r({\nOne}-t)$ throughout. Both samples have $J>Nr$ and positive bias at every date.
\end{proposition}
\begin{proof}[Proof of Proposition~\ref{r:data}]
Apply Lemma~\ref{lem:audit} to the same cases at all costs, using the inclusive tail in \eqref{eq:scan} for $T$ and its witness. Questions and stations were sampled without replacement. Station days stay grouped. No independence is needed. A failure at unity already contradicts Lemma~\ref{r:history}. The tail test in \eqref{eq:gap} uses only interior peaks.

In bin $b$ let $f_b$ be the forecast sum and $e_b$ the number of events. The signed error in percentage points and its absolute bound are
\begin{equation}\label{eq:bin} B_{\rm mean}=\frac{\nScale}{\mathsf n}\sum_b(f_b-e_b),\qquad |B_{\rm mean}|\le\frac{\nScale}{\mathsf n}\sum_b|f_b-e_b| \end{equation} by the triangle inequality. For the first reports the signed errors are approximately \({\nWFKCI}\)
and \({\nWHKGG}\) points. By \eqref{eq:visits} summing the visit requirements on the interior
histograms gives \({\nWAKHADEJF}>{\nWAKGIFDDD}\) and \({\nWBKHCEDJI}>{\nWAKJJGDJJ}\)
to six places. The allowances are \({\nWC}({\nWFBE}/{\nWBFAA})\) and \({\nWE}({\nWEBF}/{\nWBGGG})\).

For $x\in(t,{\nOne})$, the levels from $x$ up to but excluding unity have total mass
\begin{equation}\label{eq:scan} W(x)=\sum_{x\le v<{\nOne}}\widehat h(v)={\mathsf n}^{-{\nOne}}\#\{\iota:x\le m_\iota<{\nOne}\} \end{equation} by \eqref{eq:audit}. If no such level occurs, $T$ is zero and has no witness. Thus \eqref{eq:odds} and \eqref{eq:gap} use the entire denominator.
For each histogram discard both endpoints. For each level \(x>t\)
multiply the descending cumulative count by \((x-t)/({\nWB}-x)\) and divide
by \(n\). This enumerates exactly the defining products. Take the
lowest maximizer in a tie. For the grouped market data in Table~\ref{tab:costs} the five pairs \((T,V)\)
rounded after comparison are
\begin{equation}\label{eq:pairs}
 ({\nWAKAGHJ},{\nWAKAIEJ}),\ ({\nWAKAFDJ},{\nWAKAFFG}),\ ({\nWAKADJJ},{\nWAKADDB}),\
 ({\nWAKACFJ},{\nWAKABFF}),\ ({\nWAKABCA},{\nWAKAAEA}).
\end{equation} All five bounds are below \({\nWFBE}({\nWB}-t)/{\nWBFAA}\).
Repeating the sums on the original market decimals keeps every sign.
For rain the top eight interior observations at \({\nWAKJJ}\) win at each
cost. The {\nWCG} dry days at unity contribute to no interior tail.
The bounds are \(({\nWDJC},{\nWDBC},{\nWCDC},{\nWBFC},{\nWHC})/{\nWBGGG}\).
The observed excesses are approximately
\(({\nWAKBBHH},{\nWAKAIHA},{\nWAKAFJA},{\nWAKADEE},{\nWAKABEA})\).
Each bound exceeds both the observed excess and \({\nWEBF}({\nWB}-t)/{\nWBGGG}\).
At a half, \(a={\nWFCJ},s={\nWDDE},f={\nWJCBD}/{\nWCA}\), giving excess \({\nWDJCD}/{\nWDDDCA}\),
realized saving \({\nWBDJ}/{\nWDDDC}\) and gap \({\nWDJBH}/{\nWDDDCA}\).
All comparisons use the stated empirical distributions.
\end{proof}

Equal signs of the bin differences give equality in \eqref{eq:bin}. For rain the \nWAcount{} dry days at $\nWAwitness$ set the bound at every cost, and for Manifold \nMAcount{} failures do up to cost $\nCostD$ and \nMEcount{} at $\nCostE$\post{}. Under calibration the realized saving has expectation $V$, yet for rain it is negative at cost $\nCostC$ although the last forecast exceeds cost on some days. We rounded the market probabilities to \nPrecision{} decimal places for the grouped comparison\post{}. At the original precision no bound changes by more than $\nRawAchange$ trillionths per question, and all five signs persist.

\subsection{The Cases That Decide the Signs}

Few failures set the bounds, and at cost $\nHalf$ they are eight dry days and three questions, whose forecasts Table~\ref{tab:matches} lists. Every one of them has an outcome of zero, and on several the last forecast is no longer near the peak, which is the information that a comparison at one date misses.

\suppressfloats[t]
\begin{table}[!t]
\caption{At cost $\nHalf$ the bound comes from \nWAcount{} dry days that peaked at $\nWAwitness$ and the \nMCcount{} Manifold questions with the highest peaks below certainty. The left part gives forecasts by days ahead of the date, and the right part probabilities at one and two thirds of the time to the listed close. $Y$ is the outcome.}
\label{tab:matches}
\centering
\ordinaryrows
\begin{lrbox}{\printtablebox}\begin{tabular}[t]{@{}llllc@{}}
\toprule
\multicolumn{5}{c}{Dry days by lead in days}\\
Four & Three & Two & One & $Y$\\
\midrule
\nJoinRainA\\
\nJoinRainB\\
\nJoinRainC\\
\nJoinRainD\\
\nJoinRainE\\
\nJoinRainF\\
\nJoinRainG\\
\nJoinRainH\\
\bottomrule
\end{tabular}\end{lrbox}\printtablefit\qquad
\begin{lrbox}{\printtablebox}\begin{tabular}[t]{@{}llc@{}}
\toprule
\multicolumn{3}{c}{Manifold questions}\\
First & Last & $Y$\\
\midrule
\nJoinMarketA\\
\nJoinMarketB\\
\nJoinMarketC\\
\bottomrule
\end{tabular}\end{lrbox}\printtablefit
\end{table}

\begin{table}[!t]\noindent Removing the highest peaks on failures in Table~\ref{tab:remove} changes the excess as well as the bound, since the last report on a failure may itself exceed cost. It also changes the denominator, and when we recompute the event rate on the remaining sample, all listed costs still exceed it.\par\medskip
\caption{Without the \nWAcount{} dry days at $\nWAwitness$ every rain gap stays positive, and without the \nMCcount{} highest interior failures every Manifold gap is negative\post{}. Before and After sum the excesses of the last forecasts. Product is $m_t(x-t)/(\nOne-x)$ for maximizing peak $x$ and interior tail count $m_t$. Gap divides Product less After by the \nJoinRainKept{} days or \nJoinMarketKept{} questions that remain.}
\label{tab:remove}
\ordinaryrows
\begin{lrbox}{\printtablebox}\begin{tabular}{@{\extracolsep{\fill}}lrrrrrrr@{}}
\toprule
Sample & $t$ & Before & After & Product & $x$ & $m_t$ & Gap\\
\midrule
Manifold & \nCostA & $\nReviewDropMarketABefore$ & $\nReviewDropMarketAAfter$ & $\phantom{\nZero{}}\nReviewDropMarketATotal$ & $\nMarketHistLOLevel$ & $\nReviewDropMarketATail$ & $\nReviewDropMarketAGap$\\
Manifold & \nCostB & $\phantom{\nZero{}}\nReviewDropMarketBBefore$ & $\phantom{\nZero{}}\nReviewDropMarketBAfter$ & $\phantom{\nZero{}}\nReviewDropMarketBTotal$ & $\nMarketHistMDLevel$ & $\nReviewDropMarketBTail$ & $\nReviewDropMarketBGap$\\
Manifold & \nCostC & $\phantom{\nZero{}}\nReviewDropMarketCBefore$ & $\phantom{\nZero{}}\nReviewDropMarketCAfter$ & $\phantom{\nZero{}}\nReviewDropMarketCTotal$ & $\nMarketHistMSLevel$ & $\nReviewDropMarketCTail$ & $\nReviewDropMarketCGap$\\
Manifold & \nCostD & $\phantom{\nZero{}}\nReviewDropMarketDBefore$ & $\phantom{\nZero{}}\nReviewDropMarketDAfter$ & $\phantom{\nZero{}}\nReviewDropMarketDTotal$ & $\nMarketHistMSLevel$ & $\nReviewDropMarketDTail$ & $\nReviewDropMarketDGap$\\
Manifold & \nCostE & $\phantom{\nZero{}\nZero{}}\nReviewDropMarketEBefore$ & $\phantom{\nZero{}\nZero{}}\nReviewDropMarketEAfter$ & $\phantom{\nZero{}\nZero{}}\nReviewDropMarketETotal$ & $\nMarketHistNCLevel$ & $\nReviewDropMarketETail$ & $\nReviewDropMarketEGap$\\
Rain & \nCostA & $\nReviewDropRainABefore$ & $\nReviewDropRainAAfter$ & $\nReviewDropRainATotal$ & $\nReviewDropRainAThreshold\phantom{\nZero{}\nZero{}\nZero{}\nZero{}\nZero{}\nZero{}}$ & $\nReviewDropRainATail$ & $\phantom{-}\nReviewDropRainAGap$\\
Rain & \nCostB & $\nReviewDropRainBBefore$ & $\nReviewDropRainBAfter$ & $\nReviewDropRainBTotal$ & $\nReviewDropRainBThreshold\phantom{\nZero{}\nZero{}\nZero{}\nZero{}\nZero{}\nZero{}}$ & $\nReviewDropRainBTail$ & $\phantom{-}\nReviewDropRainBGap$\\
Rain & \nCostC & $\phantom{\nZero{}}\nReviewDropRainCBefore$ & $\phantom{\nZero{}}\nReviewDropRainCAfter$ & $\nReviewDropRainCTotal$ & $\nReviewDropRainCThreshold\phantom{\nZero{}\nZero{}\nZero{}\nZero{}\nZero{}\nZero{}}$ & $\nReviewDropRainCTail$ & $\phantom{-}\nReviewDropRainCGap$\\
Rain & \nCostD & $\phantom{\nZero{}}\nReviewDropRainDBefore$ & $\phantom{\nZero{}}\nReviewDropRainDAfter$ & $\nReviewDropRainDTotal$ & $\nReviewDropRainDThreshold\phantom{\nZero{}\nZero{}\nZero{}\nZero{}\nZero{}\nZero{}}$ & $\nReviewDropRainDTail$ & $\phantom{-}\nReviewDropRainDGap$\\
Rain & \nCostE & $\phantom{\nZero{}}\nReviewDropRainEBefore$ & $\phantom{\nZero{}}\nReviewDropRainEAfter$ & $\phantom{\nZero{}}\nReviewDropRainETotal$ & $\nReviewDropRainEThreshold\phantom{\nZero{}\nZero{}\nZero{}\nZero{}\nZero{}\nZero{}}$ & $\nReviewDropRainETail$ & $\phantom{-}\nReviewDropRainEGap$\\
\bottomrule
\end{tabular}\end{lrbox}\printtablefit
\end{table}

For rain the tail starting at $\nRainHistCRLevel$ beats even the original excess sum after the deletion, whereas for the market each new product falls below the original sum less three times one minus cost. The signs thus also follow without the final reports on the removed failures.

After removing the $\nWAcount$ days at $\nWAwitness$, the tail at $\nRainHistCRLevel$ has $\nReviewDropRainATail$ days, including the $\nRainHistCRCount$ at the threshold itself. At cost $\nCostE$ the shorter tail at $\nRainHistCTLevel$ wins with only $\nReviewDropRainETail$ days because the multiplier $o(x)$ increases more than the count decreases. 

\FloatBarrier
\section{Implementation}\label{app:implementation}

The computations use constructed peak laws for the counts in Section~\ref{sec:reports} and two public samples for the tests in Section~\ref{sec:archives}.

\subsection{Peak Laws}

\paragraph{Fixed laws.}
At prior $\nHalf$ we enumerate all \nReviewSets{} multisets of eight reports with mean $\nHalf$ drawn from $\{\nZero,\nLowerScale,\nHalf,\nFiveEighths,\nThreeQuarters,\nSevenEighths,\nOne\}$, giving equal weight to each occurrence. Converting report masses to interior failure masses leaves \nReviewDistinct{} distinct lists, including the singleton of mass $\nWBNBG$ at $\nThreeQuarters$.
For each sign we take the levels $(\nTiedGclasses+i)/\nGridDen$ for $i=\nZero,\ldots,\nMinDays$ with report masses $(\nGroupEA\pm d_i)/\nSupportAVIndex$ for $d=(-\nOne,\nMinDays,-\nMinDays,\nOne)$ and put the balance at zero. We also take $x=\nOne-\nTwo^{-j}$ for $j\in\{\nGroupEA,\nTopK,\nPrecision,\nSupportAUIndex\}$ with report mass $r/x$ and the balance at zero, and these \nReviewAdded{} further lists complete the design. We order these lists lexicographically by ascending pairs of peak and failure mass and test each at every sixteenth from $\nHalf$ through $\nTopLevel$.

\paragraph{Random draws\post{}.}
Using the default NumPy generator with seed $\nRandomSeed$ for \nDraws{} draws, we chose the number of levels uniformly from the integers $\nMinDays$ through $\nTopK$, sampled that many multiples of ${\nOne}/\nLevelGrid$ uniformly without replacement strictly between the prior and unity, and sorted them. We drew a vector from the uniform Dirichlet law and rounded each coordinate to the nearest multiple of ${\nOne}/\nWeightGrid$, keeping at least one such unit, and we call the resulting coordinates $q_x$.
We then drew the scale uniformly between $\nLowerScale$ and $\min\{r/\sum_x xq_x,{\nOne}/\sum_xq_x\}$, rounding down to the nearest multiple of ${\nOne}/\nScaleGrid$. For the rounded scale $a$, \eqref{eq:resid} gives
\begin{equation}\label{eq:draw} \mu_x=({\nOne}-x)aq_x,\quad S=r-a\sum_x xq_x\ge{\nZero},\qquad R={\nOne}-a\sum_x q_x\ge{\nZero}. \end{equation} We used costs $\nHalf,\nFiveEighths,\nThreeQuarters$ and indices that start at zero, and we drew each law once and reused it at every cost.

\subsection{Solving for First Dates}

For each pair we test one date by \eqref{eq:resid} and \eqref{eq:value} and two by Theorem~\ref{r:pair}. At longer horizons we look for a history with price $T$ on the grid of Proposition~\ref{r:envelope} and for charges that exclude the preceding date.

\paragraph{Attainment.}
We enumerated the paths in Theorem~\ref{thm:many} for every pair, at most \nPaths{} for one law. To check them we expressed every mass and level as a fraction, grouped paths by their full forecast prefix and verified that the next increments in each group sum to zero when weighted by path mass. Each path whose maximum before settlement is $x>r$ contributes its mass times ${\nOne}-P_N$ at $x$, which recovers the interior masses.

For shorter horizons we minimize the expected excess over weights on forecast sequences that satisfy \eqref{eq:flow} and match the failure mass at each possible interior peak, including zero masses. For the third date we added the levels of the law to grids of multiples of ${\nOne}/\nGridDen$ and ${\nOne}/\nLevelGrid$, using the finer grid for random draws when the coarser one gave a value above $T$, and obtained \nThird{} histories for $k\ge\nMinDays$. For the remaining \nHard{} pairs we chose the fourth date search\post{} after these comparisons and used eighths with the levels and the cost added. We selected a support by numerical linear programming, solved on that support in rational arithmetic and checked feasibility. Only equality with a proven lower bound establishes unrestricted optimality.

\paragraph{Software.}
We used Python \nVersionpython{}, NumPy \nVersionnumpy{} and the HiGHS method of the linear solver in SciPy \nVersionscipy{} with default tolerances, and took the first feasible rational solution or reverted to the full program. The released code gives the order in which it tries supports and pivots. Starting with the solutions for the preceding exclusions, a replay of the six exclusions, two shorter histories and aggregate comparisons took \nRunSeconds{} seconds of elapsed time on a laptop processor.

\subsection{The Manifold Sample}

We give all times in Coordinated Universal Time. We used Manifold's public market listings and bet histories, retrieving listings from newest to oldest by creation time in groups of \nPageSize{} until we crossed the start of the sampling window. We required a binary constant product market with the play money token or no stated token, a definite \textsc{yes} or \textsc{no} resolution, at least \nBettors{} distinct bettors and at least \nMinDays{} days from creation to close, and \nEligible{} of the \nListed{} listings met our conditions. In this time standard the window runs from January through June of \nYear{}. Counting a listing only under the first condition it failed, we excluded \nLostA{} for outcome type, \nLostB{} for mechanism, \nLostC{} for currency, \nLostD{} for resolution, \nLostE{} for participation, \nLostF{} for missing dates, \nLostG{} for the creation window and \nLostH{} for duration.

The participation rule excludes thin markets and the duration rule leaves at least a day between observations. We excluded known currencies other than play money, but requiring a stated token would also have excluded \expandafter\groupcount\nReviewMarketEligibleabsent\endcount{} listings that met the other conditions and whose currency we cannot establish. Using the default NumPy generator with seed $\nMarketSeed$, we sampled without replacement from the qualifying identifiers sorted in ascending order.

We set the cutoffs at one and two thirds of the interval from creation to the close in the retrieved listing, rounding each down to whole milliseconds. At each cutoff we used the probability after the last bet through that time, taking simultaneous bets in the order the service supplied. When the response was empty (three times at the first cutoff and once at the second), we used the probability immediately before the first bet and thus retained every sampled question. On every selected listing both cutoffs preceded the recorded resolution time. Listings without a stated token (\nUnmarked{} in the sample) account for \nNoTokenA{} of the \nMAcount{} questions in the maximizing tail at cost $\nCostA$ and \nNoTokenE{} of the \nMEcount{} at $\nCostE$.

\paragraph{Retrospective market timing.}
If news or trading led to a change in the listed close after creation, both observation times could depend on later information and calibration might fail at those dates. We cannot tell whether any close changed. We select active markets of sufficient duration, and sampling at random within the window still leaves selection by eventual resolution.

\subsection{The Rain Sample}

\paragraph{Stations.}
The observations come from the Global Historical Climatology Network. We restricted its station list to identifiers beginning with \texttt{USW} in the closed rectangle from $\nSouth$ to $\nNorth$ degrees north and $\nEast$ to $\nWest$ degrees west, a region in the eastern and central United States that we chose before sampling. Requiring a code of the World Meteorological Organization excluded \nNoCode{} of \nRegional{} stations. We sorted the \nPool{} qualifying stations by identifier and drew \nStations{} without replacement using the default NumPy generator with seed $\nStationSeed$. We required one precipitation row in \nYear{} with an empty quality flag, and all \nDropped{} excluded stations lacked a precipitation row that year, while every one of the \expandafter\groupcount\nReviewStationAnnual\endcount{} rows passed the flag test. We used the reported value of zero for trace amounts.

Beginning on January \nFirstDayPlain{}, we sampled every fifth day to spread \nDays{} candidate dates over the year and separate their four daily forecast runs. Among the dates we excluded at the retained stations, \nObsmissing{} of \nMissing{} lacked a precipitation entry and \nObsflag{} had only a flagged entry, leaving $(\nStations-\nDropped)\times\nDays-\nMissing=\text{\nWCases}$ station days.

\paragraph{Forecasts.}
We obtained the probability of at least \nMillimetre{} millimetre over \nHours{} hours from the open ensemble product of the European Centre for Medium-Range Weather Forecasts. For the field \texttt{tpg\nMillimetre} on a $\nGrid$ degree grid we used the first nearest point returned by ecCodes \nCodes{}, with no additional rule for ties. For the accumulation ending at midnight after the target date, we took the midnight runs issued from four days to one day before that date. We divided the percentages by \nScale{} and rounded to hundredths. The Google replica supplied the forecasts for every requested day, and the centre distributes the data under Creative Commons Attribution \nLicence{} and its terms of use.

The accumulation ran from midnight to midnight in universal time for all \nReviewStationFields{} forecast fields, and none of the nearest grid points coincided with the observing station. Among the observations, \nTimeReported{} of \nWCases{} give an end time of \nClockEnd{} without a time zone and \nTimeMissing{} omit the time, so agreement on the date cannot tell us whether the measurements cover the forecast interval.

\subsection{Retrieval and Matching}

We obtained the observations from \nWindowMarketStart{} to \nWindowMarketEnd{} on \nWindowMarketDate{} for markets, from \nWindowStationStart{} to \nWindowStationEnd{} on \nWindowStationDate{} for stations and from \nWindowEnsembleStart{} to \nWindowEnsembleEnd{} on \nWindowEnsembleDate{} for ensembles. We fixed the event definition, observation times and costs before comparing the corresponding forecasts and outcomes, whereas the price diagnostic\post{} reuses those observations. 

For each sampled market we compared the resolution and both cutoff times with the original listing and checked each probability against the first bet in the corresponding response, ordered newest first. For rain we joined each station identifier and observation date to the daily amount, counted at least ten tenths of a millimetre as wet and compared the four probabilities in decreasing order of lead with the nearest grid values. We found no difference for any of the \nJoinMarketPairs{} probabilities or \nMCases{} outcomes, nor in \nJoinRainPairs{} comparisons with the nearest ensemble point or \nWCases{} comparisons with the observed outcome.

\FloatBarrier
\section{Further Related Work}\label{sec:related}

These works fix a different object or ask a different question about the same objects, and we group them by what they take as given. Each group closes on the point where our problem departs from it, since we prescribe the law of the settled peak and leave open when each path reaches it.

\paragraph{Scores, decisions and warnings.}
A link function can change how a binary probability is reported~\citep{composite}, a consistent score rewards a specified point forecast~\citep{point}, and elicitation restricts the distributions for which the same answer can be correct~\citep{properties}. Scores also allow comparisons over a sequence of binary events~\citep{evaluation}, while other work assesses regret for an unknown decision maker, rewards honesty or seeks a predictor for many proper losses~\citep{ucal,truth,proper}. Studies of floods ask how people use a forecast probability~\citep{flood}, how a financing rule can release funds before the event~\citep{rule} and how the value of a warning depends on its lead time and on the available actions~\citep{cost,decision}. A sequence of river forecasts can guide a warning rule and measure forecast skill~\citep{early,second}, and a precipitation study can choose a threshold by the quality of the resulting warnings~\citep{precip}. Our buyer takes the probability as given and faces one cost on one date, and the range of prices reflects only the different histories that fit the same peaks.

\paragraph{Maximal inequalities and marginal laws.}
\citet{pathwise} use pathwise inequalities at intermediate dates to bound functions of a running maximum. \citet{maxmax} obtain sharp bounds on the maximum under several prescribed marginals and attain them with an iterated embedding, which constructs a martingale with specified distributional properties. For a fixed terminal marginal, \citet{lysenko} studies payoffs that depend on both the terminal value and the maximum. Other work compares an expected maximum with a stopping value~\citep{stoprule}, allows a random time in embedding a terminal law~\citep{survey}, obtains moment bounds from pathwise proofs of maximal inequalities~\citep{trajectorial} or prescribes a sequence or a full family of marginals~\citep{iterated,full}. We fix the law of the maximum including settlement. Additional dates may change the distribution of the last forecast but must preserve the mass at each peak.

\paragraph{Stopped walks and continuous paths.}
\citet{walk} characterize the joint laws of the extrema and final value of a stopped simple random walk, including the order of the extrema, and state the criterion for continuous martingales that relates the final value on a crossing event to the level crossed. A continuous path must hit each barrier it crosses, a property used to price claims on two barriers and to bound joint exits~\citep{double,joint}. \citet{blown} study the highest win probability assigned to the eventual loser, deriving its law under continuous reporting and bounding it under discrete reporting. A forecast on a few dates may skip a level, and at our fixed horizon equality in Lemma~\ref{lem:bound} requires exact hits only at the levels that determine the price.

\paragraph{Couplings under prescribed marginals.}
In martingale optimal transport one optimizes an expected payoff over joint distributions with prescribed marginals and the martingale property, and an intermediate marginal can leave the optimum unchanged if an optimal coupling can pass through it~\citep{sester}. With two marginals, monotonicity can select a coupling and may itself follow from a restriction on the cost~\citep{curtain,monotone}, and stability results allow the marginals to vary~\citep{stability}. A change of numeraire can turn one martingale coupling into another~\citep{numeraire}, and quantization can preserve the convex order~\citep{quantize}, which compares the spread of two marginal laws~\citep{integrated}. If we fixed only the marginal law of the first forecast, repeating that forecast would attain the lower bound given by the conditional Jensen inequality. A peak law, however, restricts which paths may rise and which must fall together without necessarily fixing even the first marginal.

\paragraph{Bounds over paths.}
Backward concave envelopes give bounds at a fixed horizon~\citep{det}, and martingale factors can assess path events relative to a reference law~\citep{trajectories}. A hedging problem on continuous paths can prescribe a terminal law or a set of option prices~\citep{continuous,prediction} and may let the controller choose a stopping time~\citep{stop}. Our buyer acts at the stipulated last report, and we construct a single history that reproduces all the prescribed peak masses.

\paragraph{Measures of calibration.}
Calibration guarantees can use bins of comparable size~\citep{binning}, moment checks restrict which functions are tested within a group~\citep{lowdegree}, and calibration itself can depend on the property that is forecast~\citep{scope}. Distance to calibration measures how far the reports must move~\citep{distance}, while decision criteria raise questions about incentives and the use of intervals for testing~\citep{agent,action}. Tail calibration concerns extreme outcomes~\citep{tails}, calibration in markets can vary with topic and time~\citep{crowd}, and a coarse prior can raise the risk of a test~\citep{prior}. Our test uses a known prior and counts high forecasts of an event that did not occur. A positive gap shows that no calibrated history fits, and it does not measure the smallest change in reports that would restore calibration.

\end{document}